%% file: main.tex
\documentclass{article}

\input{preamble}

\title{Learning interpretable Schur forms \\ of recurrent weight matrices}

\author{%
  Alexander Lanine \\
  Program in Applied and \\
  Computational Mathematics \\
  Princeton University
  \And
  Liana Akobian \\
  Group for Neural Theory \\
  Département D'Études Cognitives \\
  École Normale Supérieure, PSL
  \And
  N Alex Cayco Gajic \\
  Group for Neural Theory \\
  Département D'Études Cognitives \\
  École Normale Supérieure, PSL
}

\begin{document}

\maketitle

\begin{abstract}
  Recurrent neural networks are widely used in neuroscience and machine learning, but their weight matrices often appear dense and unstructured, defying clean interpretation. The Schur decomposition expresses any recurrent weight matrix in quasi-triangular form, allowing network dynamics to be interpreted as a latent circuit of \emph{functionally feedforward} interactions between orthogonal modes. However, its application for interpreting recurrent weight matrices has been limited due to its well-known combinatorial non-uniqueness. We introduce SchurMO (Schur Manifold Optimization), a method for \rd{hypothesis-driven identification of} structured Schur forms via Riemannian \rd{optimization} over orthogonal similarity transformations, enabling recovery of target motifs. Compared to a greedy baseline, SchurMO more reliably and more efficiently recovers ground-truth latent motifs (chain, banded, and modular structure) from noisy weight matrices. Applying SchurMO to nonlinear recurrent networks enables recovery of latent chain-like structure, providing a link between connectivity and the underlying dynamics of sequence production. Our results highlight SchurMO as a scalable, computationally efficient approach to discovering latent structure in the Schur forms of recurrent weights.
\end{abstract}

\section{Introduction}
\input{sections/1-introduction}

\section{Preliminaries}
\input{sections/3-preliminaries}

\section{Method}
\input{sections/4-model}

\section{Numerical experiments}
\input{sections/5-experiments}

\section{Applications}
\input{sections/7-applications}

\section{Related work}
\input{sections/2-related-work}

\section{Discussion}
\input{sections/6-discussion}

\printbibliography

\newpage
\appendix

\counterwithin{figure}{section}
\counterwithin{table}{section}

\renewcommand{\thefigure}{\thesection\arabic{figure}}
\renewcommand{\thetable}{\thesection\arabic{table}}

\onecolumn

\begin{refsection}
\input{sections/A1-Invariances} 
\input{sections/A3-SchurMOAlgorithm} 
\input{sections/A2-GreedyAlgorithm}

\input{sections/A4-Numerics} 
\input{sections/A6-RNN}
\input{sections/A7-connectomics}
\input{sections/A5-Complexity_of_Schur_Ordering} \newpage
\input{sections/A9-connection_to_low_rank}
\input{sections/A10_why_so_n} 
\input{sections/A8-sparsity} 
\input{sections/A11_Stability}

\newpage 

\printbibliography

\end{refsection}

\end{document}

%% file: preamble.tex
  \usepackage[main, final, nonatbib]{neurips_2026}

\usepackage[utf8]{inputenc} 
\usepackage[T1]{fontenc}    
\usepackage{url}            
\usepackage{booktabs}       
\usepackage{amsfonts}       
\usepackage{nicefrac}       
\usepackage{microtype}      
\usepackage{xcolor}         

 \usepackage{graphicx}
 \usepackage{amsmath, amssymb, amsthm} 
  \usepackage{wrapfig}

\usepackage{amsmath}
\usepackage{amssymb}
\usepackage{mathtools}
\usepackage{amsthm}

\newcommand{\rd}[1]{\textcolor{black}{#1}}

\usepackage[colorlinks=true, linkcolor=blue, citecolor=blue, urlcolor=black]{hyperref}
\usepackage{dsfont}
\usepackage{tikz}
\usetikzlibrary{arrows.meta}
\definecolor{schurBlue}{RGB}{18, 48, 115}
\definecolor{motifBlue}{RGB}{45, 100, 185}
\usepackage{float}
\usepackage[normalem]{ulem}
\usepackage{wrapfig}
\usepackage{sidecap}
\usepackage[export]{adjustbox}

\newtheorem{theorem}{Theorem}[section]
\newtheorem{lemma}[theorem]{Lemma}
\newtheorem{proposition}[theorem]{Proposition}
\newtheorem{corollary}[theorem]{Corollary}
\newtheorem{usefulfact}[theorem]{Useful Fact}
\newtheorem{conjecture}[theorem]{Conjecture}

\newtheorem{definition}[theorem]{Definition}
\newtheorem{example}[theorem]{Example}
\newtheorem{remark}[theorem]{Remark}

\usepackage{algcompatible}
\usepackage{algorithm}

\usepackage[capitalize,noabbrev]{cleveref}
\usepackage{tcolorbox}
\DeclareMathOperator{\diag}{diag}
\DeclareMathOperator{\am}{argmin}

\newcommand{\R}{\mathbb{R}}
\newcommand{\N}{\mathbb{N}}
\newcommand{\eps}{\varepsilon}

\newcommand{\tpe}{T_\pi(\varepsilon)}
\newcommand{\aep}{A(\varepsilon)}

\newcommand{\C}{\mathbb{C}}

\usepackage{chngcntr}

\usepackage[
backend=biber,
style=numeric-comp, 
sorting=none,
giveninits=true,
maxnames=1,
doi=false,
isbn=false,
url=false
]{biblatex}

%% file: sections/1-introduction.tex
A fundamental challenge in building and analyzing recurrent neural networks (RNNs) is understanding how the structure of their weights affects their dynamics. %
When the Jacobian is normal, the dynamics can be locally characterized using the spectral decomposition into non-interacting, orthogonal eigenmodes. In general, however, eigenvalues alone do not provide an accurate description of the system's behavior due to nontrivial interactions between eigenmodes. This presents a challenge for the wide range of scientific domains where highly non-normal dynamics arise, ranging from complex systems \cite{baggio2020efficient,asllani2018structure,fruchart2021non,poggialini2025non} to fluid mechanics \cite{chomaz2005global,waleffe1995transition,keylock2018schur} and neuroscience \cite{goldman2009memory,murphy2009balanced,hennequin2012non,vincent2012extracting,bondanelli2020coding,stroud2024computational,poggialini2025non}.

A common approach to investigating non-normal dynamics is to use the Schur decomposition, an extension of the spectral decomposition which produces an orthogonal basis of Schur modes, each corresponding to a distinct eigenvalue. The Schur decomposition preserves the geometry and dynamics of the original system under an orthogonal change of basis, while making interactions between modes explicit. Crucially, these interactions are strictly feedforward: earlier modes influence later modes, without recurrent feedback. As a result, the Schur decomposition provides a natural framework for representing ``functionally feedforward'' dynamics within recurrent systems. In neuroscience, the Schur decomposition has been widely used to model working memory \cite{goldman2009memory, ganguli2008memory,ritter2025efficient}, transient amplification \cite{murphy2009balanced,daie2023feedforward,pereira2025neural,vincent2012extracting,hennequin2012non,christodoulou2022regimes} and context-specific sequential dynamics \cite{pellegrino2024dimensionality,brown2026neural}. In machine learning, Schur parameterizations have been leveraged to construct expressive architectures with improved long-term memory and trainability \cite{orhanimproved,kerg2019non}. 

In this work, we address the inverse problem: given a weight matrix, can we interpret its dynamics through its Schur form? A key difficulty is that the Schur decomposition is highly non-unique: the eigenvalues may be ordered arbitrarily, and these different orderings induce strikingly different representations of the underlying feedforward structure. Ideally, one would like to search over these equivalent decompositions to find a good match to a pre-defined motif of interest, for example, chains or modularity. However, this leads to an intractable combinatorial optimization in a space of admissible decompositions that grows factorially with $n$.

To address this, we propose \textbf{SchurMO} (Schur-form Manifold Optimization), a method for identifying interpretable structure in Schur form representations. Our approach replaces the discrete optimization over eigenvalue permutations with a continuous optimization over the orthogonal group $O(n)$, which can be solved efficiently using Riemannian optimization. This enables the recovery of structured motifs in Schur representations, including chains, bandedness, and modularity. 

Our key contributions are:
\begin{itemize}
\item We introduce a continuous relaxation of the Schur ordering problem, transforming a combinatorial search over eigenvalue permutations into an optimization over $O(n)$.
\item We develop SchurMO, a Riemannian optimization method for identifying structured Schur forms, and show that it outperforms a greedy baseline in both reliability and scalability.
\item We show that SchurMO uncovers meaningful dynamical motifs from the weight matrices of task-trained sequence-generating RNNs.
\item We illustrate how the same optimization framework can be extended beyond Schur forms to recover a banded ordering of neuron indices in connectomics data.
\end{itemize}

%% file: sections/3-preliminaries.tex
\subsection{Schur forms as functionally feedforward dynamics}

A real\footnote{We exclusively consider the real Schur decomposition. For brevity, we often drop the term ``real''.} Schur decomposition of matrix $A\in\mathbb{R}^{n \times n}$ is a factorization of the form:
\[A=QTQ^\top\]
where $Q\in O(n)$ is an orthogonal matrix and $T\in\mathbb{R}^{n \times n}$ is a quasi-lower triangular matrix with $1 \times 1$ and $2\times 2$ blocks along its diagonal (corresponding to the real and complex-conjugate eigenvalues of $A$). We will refer to $T$ as a \emph{Schur form} of $A$ and the columns of $Q$ as \emph{Schur modes}. 

The Schur decomposition provides an alternate interpretation of RNN dynamics by expressing the system in an orthonormal basis where the connectivity is feedforward. %
In particular, a linear system\footnote{A similar argument can be made locally for the linearized dynamics of a nonlinear system.} with dynamics matrix $A$, state $\mathbf{x} \in \mathbb{R}^n$,  and inputs $\mathbf{u}(t)\in \mathbb{R}^n$ can be written equivalently as:
\[
\mathbf{\dot x} = A \mathbf{x} + \mathbf{u}(t) \quad \Longleftrightarrow \quad \mathbf{\dot y} = T \mathbf{y} + Q^\top \mathbf{u}(t)
\]
following a change of variables $\mathbf{x} = Q\mathbf{y}$. Importantly, because $Q$ is orthogonal, this transformation preserves the geometry of the original system (Appendix \ref{sec:gln}) -- corresponding to a rotation of the state space to a new basis defined by the Schur modes, in which the effective dynamics, now given by $T$, are meaningfully feedforward. 

The Schur decomposition can be thought of as an extension of the spectral decomposition to non-normal matrices. Specifically, a matrix $A$ with real eigenvalues is normal iff $T$ is diagonal, in which case the Schur modes coincide with the eigenvectors. In this case, the rotated dynamics $\mathbf{y}(t)$ reduce to an uncoupled system. In contrast to the spectral decomposition, however, \emph{every} real square matrix admits a real Schur decomposition \cite{golub2013matrix}. Thus the Schur decomposition provides a general framework to characterize arbitrary RNN dynamics in a local orthonormal basis where the original recurrent dynamics reduce to a feedforward system in the Schur basis.

\subsection{Non-uniqueness of the Schur decomposition} \label{sec:non-uniqueness}
\begin{wrapfigure}{r}{0.4\textwidth}
  \centering
  \includegraphics[width=0.28\textwidth]{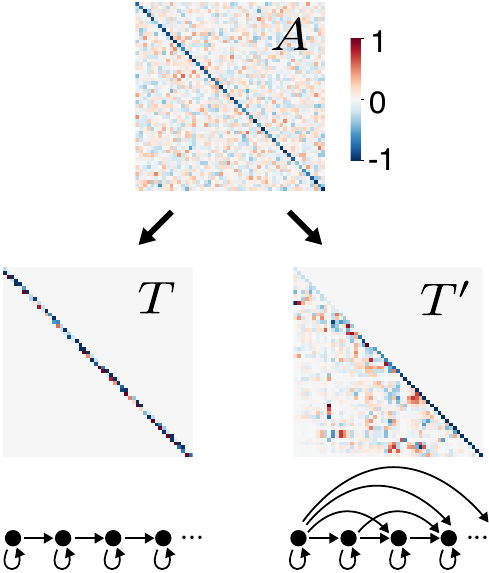}
  \caption{Two equivalent Schur forms from the same weight matrix, but with different interpreted functionally feedforward dynamics. All three matrices are orthogonally similar to each other.}
  \vspace{-10pt}
  \label{fig:non-uniqueness}
\end{wrapfigure}

One of the major challenges of working with the Schur decomposition is its well-known non-uniqueness. Interpreting any particular Schur form is complicated by the existence of a multitude of equivalent decompositions, which may have strikingly different structure, and hence different interpretations of latent circuitry (Figure \ref{fig:non-uniqueness}). Here, we give an intuitive characterization of the set $\mathcal{T}_A$ of admissible real Schur forms of matrix $A$ (see Appendix \ref{sec:appendix-invariances} for mathematical details).

\textbf{Real eigenvalues.}
We first consider the simplest case, in which $A$ has a full set of $n$ distinct, real eigenvalues $\lambda_1,\dots,\lambda_n$. Note that we can split any Schur form $T$ into two parts: $T=N+D$, where $D = \diag(\lambda_1,\dots,\lambda_n)$ and $N$ is a strictly lower triangular matrix whose nonzero entries represent feedforward interactions between Schur modes stemming from non-orthogonality between the eigenvectors. 
Importantly, $\lambda_i$ can be chosen to appear in \emph{any} order along the diagonal of $D$ by appropriately choosing $Q$, resulting in at least $n!$ equivalent decompositions. 

How do these different eigenvalue orderings affect the resulting decomposition? 
By the unitary invariance of the Frobenius norm, it can be shown that $\|N\|^2_F =  \|A\|^2_F -  \sum_i |\lambda_i|^2$. In particular, this implies that $\|N\|_F^2$ is invariant over $\mathcal{T}_A$. 
On the other hand, the precise values of the entries of $N$ will depend on the choice of eigenvalue ordering. Translated to the latent circuit view, this means that all Schur forms have the same total magnitude of feedforward interactions, but they may be structured in very different ways.

In practice, this non-uniqueness greatly complicates any interpretation of the Schur decomposition of recurrent weight matrices. Two Schur forms may be mathematically equivalent yet imply seemingly different functionally feedforward  networks (Figure \ref{fig:non-uniqueness}). Structured patterns, including modularity or chained mode-to-mode interactions, may be prominent in one decomposition but obscured in another. Worse yet, searching for a particular structured pattern is computationally intractable, as it requires a combinatorial optimization over a space that grows factorially with $n$.

\textbf{Complex eigenvalues.} In the case of distinct, real eigenvalues, the Schur form is unique up to permutations of the eigenvalues and sign flips of the Schur modes (see Appendix \ref{sec:appendix-invariances}). In general, however, $\mathcal{T}_A$  permits continuous orthogonal transformations that rotate the Schur basis while preserving the quasi-triangular structure of $T$. 
For example, the two-dimensional subspace associated with a complex conjugate eigenvalue pair can be rotated continuously while remaining a valid Schur form (Appendix \ref{sec:appendix-invariances}).
Such a rotation will not affect the eigenvalue ordering, but will generally change the off-diagonal terms corresponding to the feedforward interactions between modes.\footnote{A similar phenomenon occurs for repeated eigenvalues. Because we are interested in data applications, where the chance that any two eigenvalues will coincide exactly is vanishing, we generally assume that $A$ has a full set of distinct eigenvalues.} 
As a result, the Schur decomposition admits both discrete invariances (eigenvalue ordering) and continuous invariances (due to rotations). 
Consequently, a naive search strategy for structured Schur forms will generally require both combinatorial and continuous optimization over $\mathcal{T}_A$.

%% file: sections/4-model.tex
\subsection{Schur ordering problem} 
\label{sec:main-sop}
We consider the problem of identifying the Schur form of matrix $A\in\mathbb{R}^{n\times n}$ that best matches a prescribed target motif (for example, $\beta$-banded structure). A natural formulation of this problem is to introduce a cost function that penalizes deviations from the target motif. Specifically, we design a non-negative mask $M \in \mathbb{R}^{n\times n}_{\geq 0}$ that is used to suppress unwanted structure in the lower-triangular elements of $T$, resulting in the following combinatorial optimization problem:
\[ \min\limits_{T\in \mathcal{T}_A}  \underbrace{\Vert M \odot T \Vert_F^2 }_{\mathcal{L}_M(T)} \]
where $\mathcal{T}_A$ is the set of real Schur forms of $A$. We refer to this as the \emph{Schur ordering problem}.

For small $n$, it is possible to search over all of $\mathcal{T}_A$. However, an exhaustive search quickly becomes intractable as the search space grows factorially. Furthermore, if any complex eigenvalues are present, an additional inner optimization over rotations of their Schur modes would be necessary (Section \ref{sec:non-uniqueness}). Crucially, this would need to be performed for \emph{every} candidate ordering, requiring a nested algorithm where a non-convex continuous optimization would need to be solved for every discrete ordering. Finally, the general case of the Schur ordering problem is conjectured to be NP-hard (Appendix \ref{sec:appendix-NPhard}). 
Together, these considerations suggest that a combinatorial approach to the Schur ordering problem is computationally prohibitive. 

An alternative approach is to find a continuous relaxation that bypasses the need for discrete permutations, thereby enabling efficient optimization with scalable gradient-based methods. To this end, we first note that the Schur ordering problem can be expressed as:
\[ \min\limits_{Q\in \mathcal{O}_A} \mathcal{L}_{M}(Q^\top AQ) \]
where $\mathcal{O}_A =\{Q\in O(n) | Q^\top AQ \in \mathcal{T}_A \}$, i.e., the set of valid Schur bases. Searching over $\mathcal{O}_A$ still constitutes a combinatorial problem, but it suggests a natural extension to optimize over the full group of orthogonal matrices $O(n)$, where manifold optimization tools may be leveraged. 

\subsection{Schur-form Manifold Optimization (SchurMO)}
\label{sec:schurmo}
We introduce a continuous relaxation to the Schur ordering problem by optimizing over orthogonal similarity transforms to identify approximate Schur forms that best match a desired target motif. Building on this relaxation, we propose SchurMO, which solves the resulting optimization using Riemannian 
conjugate gradient
\cite{JMLR:v17:16-177}. We define the following objective: 
\[
\mathcal{L}(Q) = \lambda \underbrace{\|\mathrm{upper}(Q^\top AQ)\|^2}_{\mathcal{L}_\mathrm{Schur}}  + (1-\lambda) \underbrace{\|M\odot (Q^\top AQ)\|_F^2}_{\mathcal{L}_{M}},
\]
where $\mathrm{upper}(B) \in \R^{n(n-1)/2}$ denotes the vector of strictly upper-triangular entries of $B$.
The second term is identical to the loss defined for the Schur ordering problem, and penalizes deviations from the target motif encoded in $M$. The first term instead penalizes the upper triangular terms of $Q^\top A Q$, encouraging the identification of a valid Schur form.
We use $\lambda=0.5$ throughout.

In the case of all real eigenvalues, $\|\cdot \|^2$ is the squared $\ell_2$ norm. 
For complex eigenvalues, the squared $\ell_2$ penalty is applied only from the second superdiagonal onward, and an additional $\ell_1$ penalty is placed on the first superdiagonal to encourage sparsity. 

\begin{wrapfigure}{r}{0.55\textwidth}
  \centering
  \includegraphics[width=0.45\textwidth]{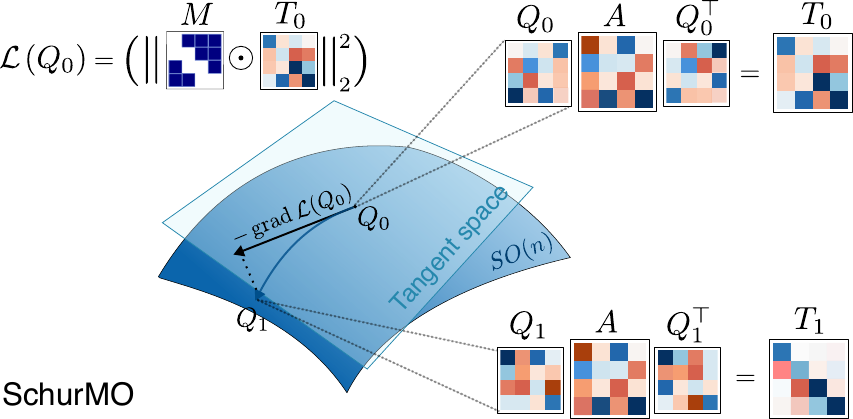}
  \caption{SchurMO uses manifold optimization over $SO(n)$ to find approximate Schur forms that best match a target motif. 
  Here, for visualization, the penalization of non-triangular structure in $\mathcal{L}_\mathrm{Schur}$ is absorbed into the mask $M$; in practice, these are separate loss terms.} 
  \vspace{-10pt}
  \label{fig:schurmo-schematic}
\end{wrapfigure}

SchurMO then optimizes: \[ \min\limits_{Q\in SO(n)} \mathcal{L}(Q) \]
where $SO(n)$ is the special orthogonal group (the set of orthogonal matrices such that $\det Q= 1$).\footnote{We may restrict optimization to $SO(n)$ without loss of generality. If there exists $Q \in O(n) \backslash SO(n)$ that optimizes $\mathcal{L}(Q)$, then let $Q'= QJ$ where $J = \left[ \begin{smallmatrix} -1 & 0 \\ 0 & \mathbb{I}_{n-1} \end{smallmatrix} \right]$. Then $Q'\in SO(n)$ and $\mathcal{L}(Q')=\mathcal{L}(Q)$.} 
This relaxation transforms the Schur ordering problem into a smooth optimization over orthogonal similarity transforms, where gradient-based Riemannian optimization tools can be leveraged (Figure \ref{fig:schurmo-schematic}).
The masked objective is also a natural choice for a loss function: 
In the next section, we will demonstrate how SchurMO can be applied to different target motifs by appropriately choosing $M$. 

\begin{figure}[t]
\begin{center}
    \includegraphics[width=.9\linewidth]{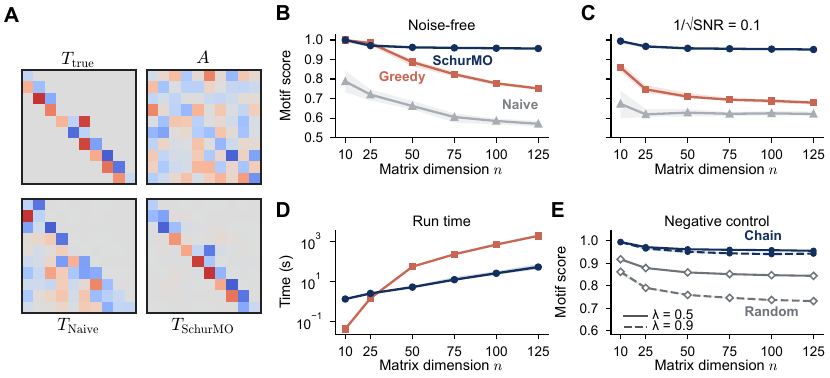}
\end{center}
\caption{
\textbf{A}. 
Chain structure. Top left: Ground-truth Schur form with chain structure. Top right: Dense weight matrix $A$ after rotation. Bottom left: Naive Schur decomposition of $A$. Bottom right: Solution found using chain SchurMO recovers the ground truth motif exactly (remaining differences are due to sign-flip invariances, see Appendix \ref{sec:appendix-invariances}).
\textbf{B}.
Motif score for SchurMO, Greedy algorithm, and naive decomposition as $n$ increases (real chains, noise-free). 
\textbf{C}.
As in B, at $1/\sqrt{\mathrm{SNR}}=0.1$. 
\textbf{D}.
Run time (total over 10 restarts) vs. $n$, noise-free.
\emph{B-D} report mean over 50 matrices per $n$, bands show interquartile range; each method keeps the lowest loss of $10$ restarts. 
For large $n$, SchurMO more reliably identifies the target motif and is much faster.
\textbf{E}. 
Motif score for SchurMO applied to matrices with and without planted chain structure as a function of $n,$ noise-free. Solid lines: $\lambda=0.5$; dashed: $\lambda=0.9$. Lines show the mean per $n$; shaded bands show $\pm$ SEM.
}
\label{fig:chain_results}
\end{figure}

%% file: sections/5-experiments.tex
We tested SchurMO on dense weight matrices generated from Schur forms with specific latent motifs (chain, banded, or modular). In each case, we construct a ground truth Schur form $T_\mathrm{true}$. Depending on the latent motif, only certain lower triangular entries of $T_\mathrm{true}$ are permitted to be nonzero. These values, as well as the $1\times1$ and $2\times2$ blocks corresponding to the eigenvalues, are randomly sampled from pre-specified distributions (Appendix~\ref{sec:numerics}). We generate the dense weight matrix as: 
\[ A = Q T_\mathrm{true} Q^\top + E\text{, } \qquad E_{ij} \overset{\mathrm{i.i.d.}}{\sim} \mathcal{N}(0,\sigma^2)\]
where $Q$ is a random orthogonal matrix. 
For each motif, we systematically vary the signal-to-noise ratio, defined as the ratio between the variance in ground-truth weights to noise variance: $\mathrm{SNR}={\mathrm{Var}(A^{(0)}_{ij})}/{\sigma^2}$, where $A^{(0)} = Q T_\mathrm{true} Q^\top$.
Applying SchurMO to $A$ returns an optimized basis $\hat Q$, producing approximate Schur form $\hat T = \hat Q^\top A \hat Q$. %
We assess performance via the \emph{motif score}:
\[
\mathrm{MS}(\hat T,T_\mathrm{true}) = \frac{\|\mathbf{1}[T_\mathrm{true}]\odot \hat T_0 \|^2_F}{\| \hat T_0 \|^2_F} \in [0,1], \quad 
\hat T_0 = \hat Q^\top A_0 \hat Q, 
\]

where $\mathbf{1}[T_\mathrm{true}]$ is the binary support mask of the ground truth Schur form.%
The motif score quantifies how well $\hat T_0$ matches the ground truth motif structure of $T_\mathrm{true}$. 

To our knowledge, the Schur ordering problem has not previously been formulated, so no established external baselines exist. 
We compare SchurMO against two natural alternatives: 
\begin{enumerate}
    \item \emph{Naive}: the default Schur decomposition from \texttt{scipy.linalg} (based on LAPACK \cite{anderson1999lapack}), without additional optimization, serving as a baseline reference.
    \item \emph{Greedy}: We developed a novel combinatorial algorithm that minimizes $\mathcal{L}_M$ by iteratively permuting the eigenvalue blocks (Appendix~\ref{sec:appendix-greedy}).
    For a given ordering, the greedy algorithm searches for the best ordering in its neighborhood (defined as all orderings consisting of swapping a pair of eigenvalue blocks).
    \footnote{In the complex case, a continuous optimization over rotations of the Schur modes for each conjugate pair is added.}
\end{enumerate}

\textbf{Chain structure.} 
A chain motif with positive off-diagonal elements can reveal a direct mechanism for sequence production: activating the first Schur mode causes an ordered cascade of activity in the Schur basis.
We first considered pure feedforward chains with no skip connections ($(T_\mathrm{true})_{ij} = 0$ for all $j<i-1$; Figure \ref{fig:chain_results}A) with real eigenvalues (complex chains\footnote{Importantly, the motif score equals 1 only if the $2\times2$ blocks corresponding to the complex eigenvalue pairs are correctly positioned: in that sense, it is a stricter metric than $\mathcal{L}_M$, which is agnostic to block placement.} shown in Appendix \ref{sec:numerics-chain}), varying $n$ and the noise level $1/\sqrt{\mathrm{SNR}}$.
Noise-free, SchurMO recovered the chain motif with motif scores $\geq 0.95$ at every $n$; the greedy algorithm matched it for $n \leq 25$ but degraded with $n$, and under noise fell to the level of the naive decomposition (Figure \ref{fig:chain_results}B, C), while also being considerably slower at large $n$ (Figure \ref{fig:chain_results}D).
As a negative control, we applied chain SchurMO to random Gaussian matrices with no planted Schur structure.
SchurMO assigned higher motif scores to matrices containing the ground-truth motif than to random matrices at every $n$, and increasing $\lambda$ widened this separation with only a modest decrease in performance on true chains (Figure \ref{fig:chain_results}E).
Together, these results show that continuous optimization over orthogonal similarity transforms is more scalable and reliable than a greedy search over the discrete space of orderings.

\begin{figure}[h]
  \centering
  \includegraphics[width=.9\linewidth]{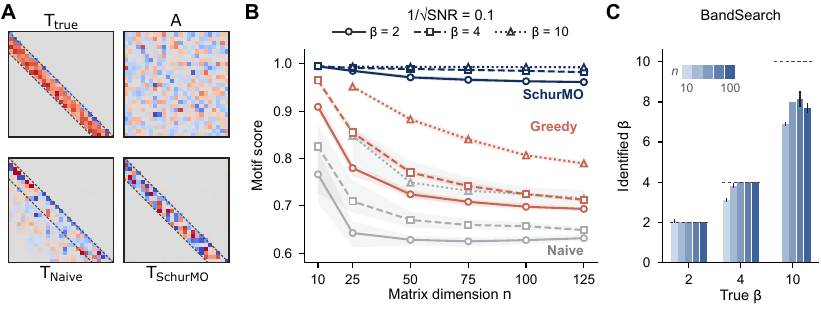}
  \caption{\textbf{Bandedness.}
  \textbf{A}. Example of ground-truth Schur form with banded structure ($\beta_\mathrm{true}=4)$. SchurMO recovers the banded structure.
  \textbf{B}. Median motif score for SchurMO, Greedy algorithm and the naive algorithm for varying $n$ and $\beta$ (0\% complex eigenvalues, $1/\sqrt{\mathrm{SNR}}=0.1$, true $\beta$ given). Error bands indicate IQR (Q1-Q3). \textbf{C}. SchurMO-identified bandwidth plotted against true bandwidth. Color gradient represents different $n$. 
  }
    \label{fig:banded_results}
\end{figure}

\textbf{Bandedness.} Chain SchurMO straightforwardly extends to banded structure by modifying the mask used to define the target motif. Specifically, we  define $\beta$ to be the bandwidth of the strictly lower triangular part of $T$, so that $\beta=1$ corresponds to the chain motif. We can then design a mask $M_\beta$ that penalizes entries below the $\beta$th subdiagonal, i.e., the $(i,j)$ entries where $j<i-\beta$. In the latent circuit view, this corresponds to the maximum distance of a skip connection (Figure \ref{fig:banded_results}A). Because $\beta$ is not known \textit{a priori}, \texttt{BandSearch} (Appendix~\ref{sec:band_search}) identifies the smallest $\beta$ for which a given matrix admits an approximately $\beta$-banded Schur form, using a bisection-method-based search.
We applied banded SchurMO to matrices with varying values of the latent ground truth bandwidth, $\beta_\mathrm{true}$. When given $\beta_\mathrm{true}$, SchurMO performed substantially better than the greedy algorithm and naive baseline over a range of tested $n$ and $\beta_\mathrm{true}$ (median motif score $\geq 0.96$ at $1/\sqrt{\mathrm{SNR}} = 0.1$, versus $0.69$--$0.79$ for the greedy algorithm at $n = 125$; Figure \ref{fig:banded_results}B).
Beyond motif score, when $\beta_\mathrm{true}$ was not given, SchurMO consistently recovered bandwidths satisfying $\hat \beta \leq \beta_{\mathrm{true}}$ (Figure \ref{fig:banded_results}C).
When $\hat \beta < \beta_\mathrm{true}$, 
this can reflect a feature of Schur non-uniqueness rather than a failure of \texttt{BandSearch}: the ground-truth construction only provides an upper bound on the admissible bandwidth, and the same matrix could potentially admit a narrower banded Schur form in an alternative orthogonal basis (Supplementary Figure \ref{fig:banded_examples}). Together these results demonstrate how SchurMO can be adjusted to find different target motifs by modifying $M$.

\begin{figure}[t]
    \centering
    \includegraphics[width=.9\linewidth]{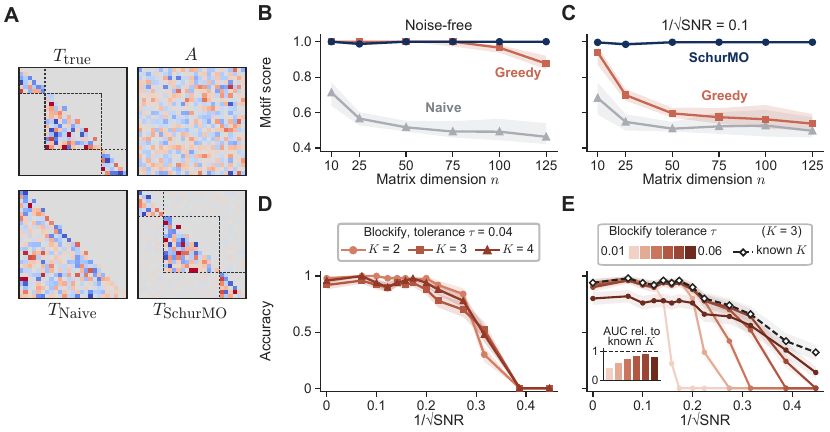}
    \caption{\textbf{Modularity. }
    \textbf{A}. Example of ground-truth Schur form consisting of three non-interacting blocks. SchurMO finds the right number and size of blocks ($n = 25$, $1/\sqrt{\mathrm{SNR}} = 0.17$).
    \textbf{B, C}. Median motif score for SchurMO, the greedy algorithm, and the naive decomposition with the block structure fixed ($K = 3$), noise-free (\emph{B}) and at $1/\sqrt{\mathrm{SNR}} = 0.1$ (\emph{C}). Error bands indicate IQR.
    \textbf{D}. Average block size accuracy as a function of the noise level $1/\sqrt{\mathrm{SNR}}$ for $K = 2, 3, 4$ ($\tau = 0.04$). Block size accuracy is $1$ if the number and size of \emph{all} blocks are correctly identified, and $0$ otherwise. Error bands indicate standard error of the mean (SEM).
    \textbf{E}. As in D for $K = 3$ and varying $\tau$; dashed: known $K$. Inset: area under each curve relative to known $K$.
    }
    \label{fig:mod_results}
    \vspace{-10pt}
\end{figure}

\textbf{Modularity.} 
We next asked whether SchurMO could be extended to detect modular structure: a partitioning of modes into non-interacting modules, with functionally feedforward interactions only occurring within a module. Such modularity corresponds to a block diagonal structure in the lower triangular part of the Schur form (Figure \ref{fig:mod_results}A). 
Given the ground-truth motif, SchurMO recovers this structure (median motif score $> 0.98$ at every $n$), whereas the greedy algorithm degraded as $n$ grew, particularly under noise (Figure \ref{fig:mod_results}B, C).
In practice, however, the number of blocks $K$ and their sizes $n_1,\dots,n_K$ are not known \textit{a priori}.
We therefore developed a recursive, hypothesis-free procedure, \texttt{Blockify}, which repeatedly splits each module into submodules (Appendix~\ref{sec:modular}).
At each node of the recursion, a subroutine \texttt{BestSplit} sweeps over candidate split indices and uses SchurMO to find the one that best partitions the current module into two. 
A split is accepted only if the motif score against the corresponding block-diagonal mask is within a specified tolerance $\tau$ of 1; otherwise, recursion halts at that node.
This procedure allows modular SchurMO to find candidate modules of varying sizes without specifying $K$ or $\{n_i\}$ in advance. 

We tested modular SchurMO with \texttt{Blockify} on matrices whose ground-truth Schur forms had blocks of varying sizes, across a range of noise levels (Appendix~\ref{sec:numerics-modular}).
Modular SchurMO maintained high block size accuracy up to a critical noise level, beyond which the accuracy fell to zero (Figure \ref{fig:mod_results}D). 
Below this threshold, SchurMO recovered the correct number and sizes of %
blocks in most trials (accuracy $\geq 0.88$ up to $1/\sqrt{\mathrm{SNR}} = 0.2$).
With a suitable tolerance ($\tau = 0.04$--$0.06$), \texttt{Blockify} approached the accuracy obtained when $K$ is known ($82$--$91\,\%$ of its area under the curve) without requiring $K$ as input (Figure \ref{fig:mod_results}E).
These results demonstrate that SchurMO can decompose dense, noisy weight matrices into their underlying non-interacting modules.

We note that modular SchurMO only partitions the eigenvalues into distinct modules
but does not specify their order within each module. 
The within-module ordering can be optimized independently, since orthogonal transformations applied to one module do not affect the rest of the block structure. 
As a result, modular SchurMO can serve as a first step to identify modules before searching for targeted motifs (e.g., by applying banded SchurMO) within each separately. 
This highlights how the SchurMO framework provides a hierarchical and computationally efficient approach to discovering latent structure in Schur forms.

%% file: sections/7-applications.tex
\begin{figure*}[t]
\begin{center}
    \includegraphics[width=.9\linewidth]{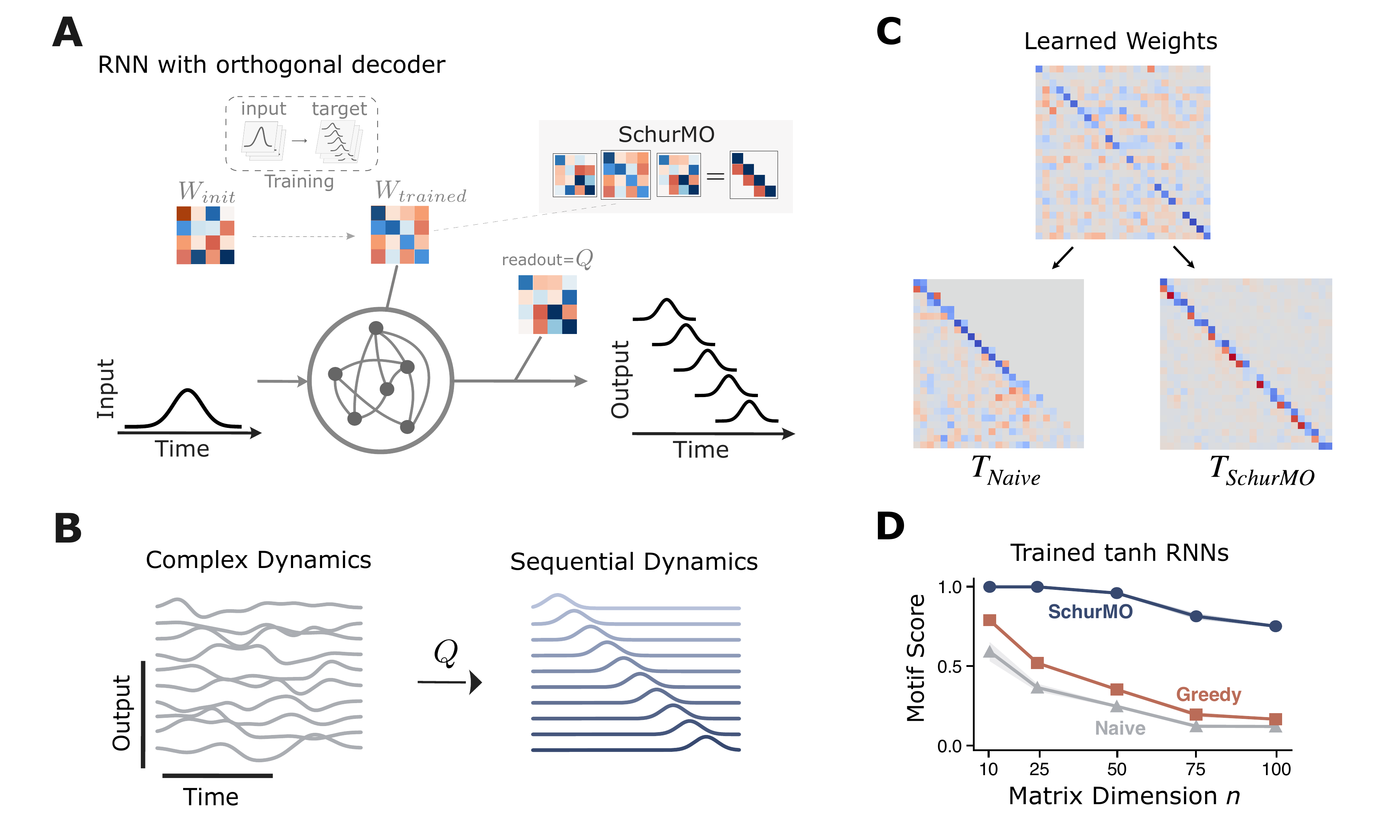}
  \caption{\textbf{SchurMO reveals hidden structure in sequence-producing RNNs.}
  \textbf{A}. Recurrent neural networks were trained to produce sequential output in the hidden layer, with a fixed orthogonal decoder $Q$. Applied to the trained recurrent weights of the network, SchurMO discovers a chain connectivity motif.
  \textbf{B}. Network hidden units (left) and readout activations (right).
  \textbf{C}. Example learned weights, with Schur forms found by the naive decomposition vs. SchurMO.
  \textbf{D}. Average motif score for chain SchurMO, Greedy and Naive applied to the trained network weights. Color coding indicates method and error bands show the mean $\pm$ SEM.
  }
  \label{fig:rnn-dynamics-2}
  \end{center}
  \vspace{-1em}
\end{figure*}

\subsection{Inferring chain structure in sequence-producing RNNs}\label{rnn-results}

So far we have focused on validating SchurMO in ground truth weight motifs, without explicitly considering dynamics. We therefore next tested whether SchurMO could recover functionally feedforward structure in RNNs trained to generate sequential activity. We trained a discrete-time RNN, with dynamics defined as:
\begin{align*}
    \text{hidden units:}& \qquad 
  \mathbf{h}_{t+1} = (1-\alpha)\,\mathbf{h}_t + \alpha\,\phi\bigl(W_\mathrm{rec}\mathbf{h}_t + a\,W_\mathrm{in}x_t\bigr),
  \qquad \mathbf{h}_0 = 0,\\
\text{readout:}& \qquad \mathbf{y}_{t} \;=\; W_\mathrm{out}\mathbf{h}_t.
\end{align*}

We trained recurrent weights $W_\mathrm{rec}$ such that the RNN output $\mathbf{y}_t$ matched a target sequence in response to a transient input pulse in $x_t$, while setting the readout weights to a random orthogonal matrix: $W_\mathrm{out}=Q\in O(n)$ (Figure \ref{fig:rnn-dynamics-2}A; Appendix \ref{sec:app-rnn}). By fixing the readout weights to a rotation, the RNN was required to realize sequential hidden activity in a rotated basis before being decoded, producing temporally complex activity in the hidden units that only revealed the latent sequential structure after rotation (Figure \ref{fig:rnn-dynamics-2}B). After training, the learned weights $W_\mathrm{rec}$ therefore typically appeared dense and unstructured (Figure \ref{fig:rnn-dynamics-2}C). However, when we applied chain SchurMO to the learned $W_\mathrm{rec}$, we were able to recover underlying chain motifs (Figure \ref{fig:rnn-dynamics-2}C). Chain SchurMO attained good performance across $n$ (Figure \ref{fig:rnn-dynamics-2}D). In contrast, the greedy algorithm performed significantly worse, performing at the same level as the naive baseline (Figure \ref{fig:rnn-dynamics-2}D). These results suggest that SchurMO can identify structure in the recurrent weights of dynamical systems models, offering a promising direction for post-hoc mechanistic interpretability of RNNs.

\begin{figure}[t]
\centering

\begin{minipage}[t]{0.33\linewidth}\vspace{0pt}
  \setlength{\abovecaptionskip}{0pt}
  \setlength{\belowcaptionskip}{0pt}
  \caption{
  \textbf{Extension to connectomics.}
  We applied manifold optimization to \textit{Drosophila} ellipsoid body neurons with known banded structure. Starting from a  scrambled weight matrix $A$, we used an extension of SchurMO to find an orthogonal similarity transform revealing a banded motif, then approximated it with a permutation matrix $P_Q$. The resulting permutation successfully recovered the original structure.
  }
  \label{fig:connectomics}

\end{minipage}
\hfill
\begin{minipage}[t]{0.65\linewidth}\vspace{0pt}
    \vspace{-5pt}
  \centering
  \includegraphics[width=\linewidth]{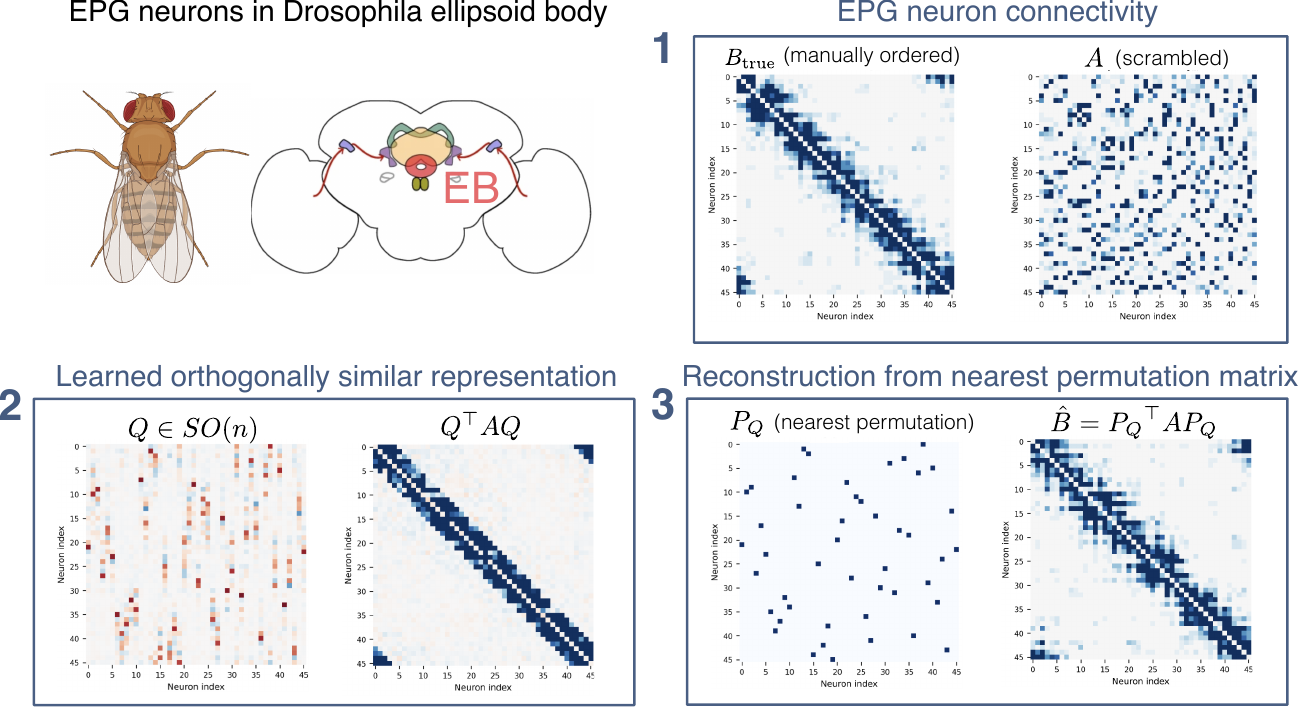}
  \vspace{-10pt}
\end{minipage}

\end{figure}

\subsection{Extension to connectomics data}
\label{sec:connectomics}

A promising application area for SchurMO is connectomics data. However, direct validation in this setting is challenging, as the ground-truth Schur structure is not known a priori. Importantly, the core idea underlying SchurMO -- replacing combinatorial optimization over weight matrices with Riemannian gradient descent over orthogonal similarity transformations -- is not specific to the Schur decomposition, and can be applied more broadly to identify other forms of structure. In this section, we isolate and validate this underlying framework in a connectomics setting where a ground-truth motif is available, using a modified, non-Schur-specific loss function.

We applied our framework to the EPG neurons of the \textit{Drosophila} ellipsoid body \cite{scheffer2020connectome}, which form a reciprocally connected network whose connectivity has been shown (via manual sorting) to approximate a banded circulant matrix \cite{beiran2025prediction}. We refer to this matrix as the ground-truth $B_\mathrm{true}$. We then shuffle the identities of the neurons using a random permutation matrix $P$, resulting in scrambled connectivity matrix $A$ (Figure \ref{fig:connectomics}, step 1). This is equivalent to an orthogonal similarity transformation:
\[
A = P B_\mathrm{true} P^\top, \quad P \in O(n)
\]
We ask whether we can recover the original banded structure using the same underlying approach as in SchurMO. To this end, we define the following loss
\[
\mathcal{L}(Q) =
\underbrace{\|M_{\mathrm{band}} \odot (Q^\top A Q)\|_F^2}_{\text{off-band penalty}}
+ \lambda_{\mathrm{neg}} \underbrace{\|\min(  Q^\top A Q,\, 0)\|_F^2}_{\text{negativity penalty}}
+ \lambda_{\mathrm{sparse}} \underbrace{\|Q\|_1}_{\text{sparse } Q}
\]
The first term is the same as $\mathcal{L}_M$ used in SchurMO, and penalizes deviations from the target motif encoded in the mask $M_\mathrm{band}$, which is designed to identify banded structure.\footnote{Specifically, $(M_\textrm{band})_{ij}=1$ iff $\min(|i-j|, n-|i-j|)>\beta$. This is a symmetric (non-triangular) variant of $M_\beta$ in banded SchurMO.} 
The negativity penalty is added since we know \textit{a priori} that $B_\text{true}$ is non-negative. The sparsity term encourages $Q$ to be ``close'' to a permutation matrix. We optimize $\mathcal{L}(Q)$ over $Q\in SO(n)$ using the same procedure as for SchurMO, revealing the desired structure (Figure \ref{fig:connectomics}, step 2).

As a final step, we test whether the learned $Q$ can be used to recover an explicit permutation of the neuron indices that reveals the ground-truth banded structure. For this, we approximate $Q$ by a permutation matrix $P_Q \approx Q$ (Appendix~\ref{sec:connectomics-appendix}), and use it to order the scrambled connectivity matrix $A$. This yields a banded structure closely matching the original ground-truth motif (Figure \ref{fig:connectomics}, step 3). Together these results demonstrate that the continuous optimization framework underlying SchurMO can recover ground-truth structure in connectivity matrices, highlighting its potential for application in connectomics.

%% file: sections/2-related-work.tex
\textbf{Non-normal neural networks}. 
The Schur decomposition has been widely used to parametrize neural network models in theoretical neuroscience \cite{goldman2009memory,ganguli2008memory,murphy2009balanced,hennequin2012non,christodoulou2022regimes,pellegrino2024dimensionality} and in machine learning \cite{kerg2019non,orhanimproved,kiani2022projunn}.
Many of these works construct or analyze networks whose recurrent weights take a specified Schur form.
The inverse problem of identifying an admissible Schur form with prescribed structure has received less attention. 
Existing analyses typically rely on the default decomposition returned by standard linear algebra routines \cite{o2022direct,pereira2025neural},
which is not in general informative about latent motifs (Section~\ref{sec:non-uniqueness}).
SchurMO addresses this gap by searching over admissible Schur forms via Riemannian optimization, recovering structure that a naive decomposition would otherwise miss.

\textbf{Eigenvalue reordering}. The Schur decomposition is heavily utilized for numerically stable eigenvalue computations in dense matrices, with widespread applications in control theory and dynamical systems~\cite{laub1979schur,safonov1989schur}. In these settings, eigenvalue reordering is commonly used. The ordering of Schur eigenvalues is a well-studied problem in numerical linear algebra, with efficient algorithms based on orthogonal similarity transforms ~\cite{kressner2006block,granat2009parallel}. However, these methods typically target predefined spectral partitions, such as separating stable from unstable eigenvalues. In contrast, our work aims to learn an ordering that minimizes a loss defined on the Schur representation.

\textbf{Identifying latent structure in weight matrices}. Several methods aim to extract embedded sequences from high-dimensional time series via matrix or tensor factorizations~\cite{mackevicius2019unsupervised, pellegrino2024dimensionality}. SchurMO seeks evidence of sequence-producing dynamics directly in weight matrices, and is thus appropriate when such weights are available, without needing to fit a latent variable model. Because sequential activity induced by chains are high-dimensional, they cannot be captured by commonly used low-rank decompositions or RNN models  (Figure~\ref{fig:lowrank}) \cite{pellegrino2024dimensionality,mastrogiuseppe2018linking, pellegrino2023low}. Furthermore, we demonstrate that the SchurMO objective contains the Eckart-Young theorem as a special case (Appendix~\ref{sec:generic-motifs}), placing chain motifs producing high-dimensional sequences and low-rank structure underlying low-dimensional dynamics within a common framework. Our objective is related to Procrustes-type formulations of the form $\| Q^\top AQ - B \|_F^2$ (e.g., used in \cite{ostrow2023beyond}), but differs in that it does not require a fixed target matrix $B$, instead optimizing a task-specific loss $\mathcal{L}_M$. Our work is also related to methods that identify latent circuit motifs in orthogonal bases \cite{langdon2025latent,pereira2025neural}, though these typically seek low-dimensional latent circuits. More broadly, continuous relaxations of combinatorial optimization problems are well studied \cite{fogel2013convex, mena2018learning, guo2024ot4p}, yet have not previously been proposed for the Schur ordering problem.

%% file: sections/6-discussion.tex
A persistent challenge in the analysis of trained recurrent networks in machine learning and neuroscience is the lack of interpretable structure within dense weight matrices. In this work, we introduced a method to systematically identify target motifs in the Schur representations of recurrent weight matrices by optimizing over the orthogonal group. This has direct applications in neuroscience, where Schur forms are visualized to interpret underlying non-normal dynamics \cite{o2022direct,pereira2025neural} or to test computational hypothesis against empirical data \cite{daie2023feedforward,goldman2009memory}. Within machine learning, future work could explore the utility of SchurMO for mechanistic interpretability of trained dynamical systems models for sequential data, such as structured-state space models \cite{gu2021efficiently}.
While we focused primarily on Schur forms, the underlying theoretical framework we present is broadly applicable.
For example, in Appendix ~\ref{sec:generic-motifs}, we show that low-rank approximation can be seen as a special case of the SchurMO loss, adapted to a different manifold.
Our approach could be generalized to find any orthogonal similarity transform of the weights that minimizes a desired structural loss, rather than strictly lower-triangular forms, as we demonstrated in an application to connectomics data.
Finally, to bridge the gap between continuous optimization and discrete ordering, future work could explore annealing the continuous relaxation directly to strict permutation matrices \cite{guo2024ot4p,mena2018learning}, ensuring that the final transform recovers a clean reordering of neurons. This could provide a principled approach to identifying interpretable connectivity motifs in empirical recurrent circuits, particularly from connectomics data.

\textbf{Limitations}. We provide a continuous relaxation of the Schur ordering problem, but the resulting optimization remains highly non-convex. The solution is not fully identifiable, as invariances (e.g., sign flips and rotations) persist, so the method recovers structure only up to equivalence classes. Second, SchurMO also requires specifying a target motif a priori and is not designed for fully unguided discovery. In principle, SchurMO could be modified to use an $\ell_1$ loss to encourage hypothesis-free discovery of sparse motifs. However, validation on synthetic data is challenging, as the existence of Schur forms sparser than the ground-truth Schur form one cannot be ruled out (Appendix~\ref{sec:sparse}). Nevertheless, users seeking sparse representations could adopt this approach, using the energy above the diagonal to assess whether the resulting sparse Schur form is valid. Third, the Schur decomposition captures only partial dynamical information and does not account for transient amplification, for which pseudospectral analysis may be more appropriate \cite{Trefethen1999}. Finally, we assume access to trained or given weight matrices; extending the approach to partially observed time-series data (e.g., neural recordings) remains challenging.

\textbf{Impact statement}. This work contributes to the field of mechanistic interpretability and theoretical neuroscience by providing tools to deconstruct the ``black box'' recurrent neural networks. By identifying latent, structured motifs embedded in weight matrices, our work helps to enable a deeper understanding of how high-dimensional dynamics emerge from connectivity structure. While the method is primarily intended for basic research, improved model interpretability is a critical step toward ensuring the safety and reliability of complex autonomous systems.

\clearpage
\vfill 

\section*{Acknowledgments}
A.L. was supported by a Natural Sciences and Engineering Research Council of Canada (NSERC) Postgraduate Scholarship – Doctoral (PGS D). L.A. was supported by a doctoral fellowship from the Doctoral School of Cognitive Sciences (ED 662, EDSC) of Université PSL. This project was supported by the Agence National de la Recherche (ANR-17-910-EURE-0017, ANR-23-IACL-0008), European Research Council (Grant Agreement No. 101170541), and INSERM. This work was performed using HPC resources from GENCI-IDRIS (Grant 2026-AD011017114) and Della (Princeton Cluster). The authors declare no competing interests
.

%% file: sections/A1-Invariances.tex
\section{Characterization of the Space of Admissible Schur Decompositions}
\label{sec:appendix-invariances}

In this section, we give a characterization of the space of admissible real Schur decompositions of a matrix $A \in \R^{n \times n}$ with $n$ distinct eigenvalues.

The non-uniqueness of the real Schur decomposition has two sources.
The first is a \textit{combinatorial} freedom: the eigenvalue blocks may be set in any order down the diagonal of $T$.
The orthogonal similarity transform that swaps adjacent blocks can be characterized by a Sylvester equation \cite{bai1993swapping}.
The second source is a residual freedom in the Schur basis $Q$ once the eigenvalue ordering has been fixed; this freedom has both a \textit{discrete} and \textit{continuous} component, which we characterize here. 
In particular, we show that for fixed ordering, the remaining freedom in the Schur basis $Q$ consists of $O(1)$ sign flips in the modes corresponding to real $1 \times 1$ blocks and $O(2)$ rotations/reflections in the modes corresponding to the $2 \times 2$ complex-conjugate pair blocks (Theorem~\ref{thm:schur_invar}).

We do not claim the results in this section to be original (indeed, they are in part entailed by an exercise in \cite[$\S$ 2.4, p.114]{hornMatrixAnalysis2012}). 
However, we could find no source that gives an explicit and complete characterization of the space of real Schur decompositions for a given matrix.
Given that we rely on this characterization throughout the present work, we reproduce our own argument here. 

\emph{Convention:}
We follow the upper-triangular convention for $T$ throughout this appendix, which is standard in the numerical linear algebra literature. 
The main text uses the lower-triangular convention, as is common in the computational neuroscience literature.
We elect to follow the former convention here since it improves the readability of the proof, but we note that every step can be straightforwardly translated to the lower-triangular case. 

\subsection*{Preliminaries}

The proof of the main theorem relies on three standard facts about polynomials of matrices, all of which follow from \cite[Thm.~1.13]{highamFunctionsMatrices2008}.
Throughout, $\Lambda(A)$ denotes the set of eigenvalues of $A \in \R^{n \times n}$.

\begin{usefulfact}~\cite[Thm.~1.13 (f)]{highamFunctionsMatrices2008}
\label{uf:polyblock}
    Suppose $A \in \mathbb{R}^{n \times n}$ is a block upper-triangular matrix, by which we mean that $A$ can be expressed as 
    $$
    A = 
    \begin{bmatrix}
        B_{1,1} & \ast   & \cdots & \ast\\
        0       & B_{2,2}& \ddots & \vdots\\
        \vdots  & \ddots & \ddots & \ast\\
        0       & \cdots & 0      & B_{m,m}
    \end{bmatrix}
    $$
    where each $B_{i,i}$ is an arbitrary $k_i \times k_i$ block with $\sum_i k_i = n$.
    If $f$ is any polynomial, then 
    $$
    f(A) = 
    \begin{bmatrix}
        f(B_{1,1}) & \ast   & \cdots & \ast\\
        0       & f(B_{2,2})& \ddots & \vdots\\
        \vdots  & \ddots & \ddots & \ast\\
        0       & \cdots & 0      & f(B_{m,m})
    \end{bmatrix}. 
    $$

\end{usefulfact} 

\begin{usefulfact}~\cite[Thm.~1.13 (c)]{highamFunctionsMatrices2008}
    \label{uf:polyfactor}
    If $A \in \mathbb{R}^{n \times n}$ and $P \in \R^{n \times n}$ is invertible, then
    $f(PAP^{-1}) = Pf(A)P^{-1}$
    for any polynomial $f$.
\end{usefulfact}                                
  
\begin{usefulfact}
    \label{uf:invertible_poly}
    Let $B \in \mathbb{R}^{n \times n}$. 
    If $f$ is any polynomial such that $f(\lambda) \neq 0$ for any $\lambda \in \Lambda(B)$, then 
    $f(B)$ is an invertible matrix.  
\end{usefulfact}
\vspace{-1.25em} 
\begin{proof}
    By \cite[Thm.~1.13 (d)]{highamFunctionsMatrices2008}, 
    $\Lambda(f(B)) = \{ f(\lambda) \: | \: \lambda \in \Lambda(B)\}$.
    By assumption, $0 \notin \Lambda(f(B))$, so $f(B)$ is invertible.
\end{proof}

\subsection*{Proof of Characterization}

Suppose $A \in \mathbb{R}^{n \times n}$ has $n$ distinct eigenvalues. 
Let $\mathcal{T}(A)$ denote the set of admissible real Schur forms of a matrix $A \in \R^{n \times n}$.
We define the equivalence relation $\sim$ on $\mathcal{T}(A)$ such that $T \sim \tilde T$ if $T, \tilde T \in \mathcal{T}(A)$ share the same ordering of eigenvalue blocks on their diagonals.

\begin{theorem}
    \label{thm:schur_invar}
    Let $A \in \R^{n \times n}$ have $n$ distinct eigenvalues.
    Then $T \sim \tilde T$ if and only if 
    $T = Q \tilde T Q^\top,$ 
    where $Q \in O(n)$ is block diagonal, 
    $Q = \mathrm{diag}(D_{1}, \dots, D_{m}),$
    with each $D_{i} \in O(k_i)$, where $k_i \in \{1,2\}$ is the size of the $i^{\mathrm{th}}$ eigenvalue block of $T$.
\end{theorem}

\begin{proof}
    The backward implication is straightforward. 
    We proceed with the forward implication by induction. 
    The $n=1$ case follows trivially. Next, suppose that the claim holds up to $n-1$ for some arbitrary $n >1$. %
    Let $A \in \R^{n \times n}$, and consider two Schur forms $T,\tilde T \in\mathcal{T}(A)$. Then there exists $Q\in O(n)$ such that $T = Q \tilde T Q^\top$. 
    We let $B_{1}, \dots, B_{m}$ and $\tilde B_{1}, \dots, \tilde B_{m}$ respectively denote the diagonal blocks of $T$ and $\tilde T$. Since $T \sim \tilde T$, $B_{i}$ and $ \tilde B_{i}$ have the same size $k_i \in \{1,2\}$. It remains to show that $Q = \diag(D_{1},\dots,D_{m})$ where $D_{i} \in O(k_i)$. 
    We will consider the $k_1=1$ and $k_1=2$ cases in turn.
    
    \textit{Case 1:}
    If $k_1=1$ then $B_{1} = \tilde B_{1} = [\lambda]$ for some real eigenvalue $\lambda \in \Lambda(A)$. 
    That is, $T$ and $\tilde T$ can be expressed as
    $$
    T = 
    \begin{bmatrix}
        \lambda & x^\top \\
        0 & T' 
    \end{bmatrix} 
    \quad \text{and} \quad
    \: \: \:
    \tilde T = 
    \begin{bmatrix}
        \lambda & \tilde x^\top \\
        0 & \tilde T' 
    \end{bmatrix},
    $$
    where $x, \tilde x \in \R^{n-1}$ and $T', \tilde T' \in \R^{(n-1) \times (n-1)}$. 
    Let $e_j$ denote the $j^{th}$ canonical basis vector of $\R^n$, and let $q_j$ denote the $j^{th}$ column of $Q$.
    Since $T Q = Q \tilde T$ by supposition, we can write $TQ e_1 = Q \tilde T e_1$, which reduces to: 
    \begin{align*}
        Tq_1 &= Q \lambda e_1  \\ 
             &= \lambda q_1.
    \end{align*}
    That is, $q_1$ is a right eigenvector of $T$ corresponding to $\lambda$. 
    By the distinctness assumption, the corresponding eigenspace is one-dimensional, and so $q_1 =c e_1$, with $c =\pm 1$ by orthogonality. 
    Thus $Q$ has diagonal block structure given by 
    $$
    Q = 
    \begin{bmatrix}
        \pm 1 & 0  \\ 
        0 & Q' 
    \end{bmatrix}, 
    $$
    where $Q' \in O(n-1)$. 
    Note that the top-right block is zero by orthogonality. 
    Finally, expanding the similarity transform 
    $T = Q \tilde T Q^\top$ reveals that 
    \begin{align*}
        \begin{bmatrix}
            \lambda & x^\top \\ 
            0 & T' 
        \end{bmatrix}
        &= 
        \begin{bmatrix}
            \pm 1 & 0 \\ 
            0 & Q' 
        \end{bmatrix}
        \begin{bmatrix}
            \lambda & \tilde x^\top \\ 
            0 & \tilde T' 
        \end{bmatrix}
        \begin{bmatrix}
            \pm 1 & 0 \\ 
            0 & Q'^\top 
        \end{bmatrix} \\
        &= 
        \begin{bmatrix}
            \lambda & \pm \tilde x^\top Q'^\top \\ 
            0 & Q' \tilde T' Q'^\top
        \end{bmatrix}.\\
    \end{align*}
    Since $T', \tilde T' \in \mathcal{T}(T')$ and $T' \sim \tilde T'$, the desired result follows from induction. 

    \textit{Case 2:} If $k_1=2$, then $B_{1},\tilde B_{1} \in \R^{2\times 2}$, and we will denote their eigenvalues as $\Lambda(B_{1})=\Lambda(\tilde B_{1})=\{a \pm i b\}$, where $b > 0$.
    Moreover, for any $M \in \R^{n\times n}$, we denote its kernel as 
    $\mathrm{ker}M = \{ y \in \R^n \: | \: My = 0 \}.$
    For subspace $S \subseteq \R^n$, we further define $M(S) = \{Ms \: | \: s \in S\}$.
    Finally, let $E = \mathrm{span}(\{e_1, e_2\})$ and $f(t) = (t-a)^2 + b^2$.
    The following claims will prove useful. 
    
    \begin{enumerate}
        \item \emph{Claim:} 
        $\mathrm{ker} f(T) = \mathrm{ker}f(\tilde T) = E$.
        To see this, first note that $f(t)$ is the characteristic polynomial of $B_{1,1}$. Then,
        \begin{align*}
            f(T) 
            &= 
            \begin{bmatrix}
                f(B_{1,1}) & * \\
                0 & f(T')
            \end{bmatrix}
            && \text{(By Useful Fact \ref{uf:polyblock})}
            \\ 
            &= 
            \begin{bmatrix}
                0 & * \\ 
                0 & f(T')
            \end{bmatrix}
            && \text{(By Cayley Hamilton)}.
        \end{align*}
    Since $A$ has $n$ distinct eigenvalues, $f(B_{i})$ is invertible for all $i>1$ by Useful Fact \ref{uf:invertible_poly} (thus $0 \notin\Lambda(f(B_{i})))$. Moreover, since $f(T')$ is block triangular (from Useful Fact \ref{uf:polyblock}), its eigenvalues are precisely the eigenvalues of the blocks $f(B_{i})$. 
    As such, $f(T')$ must be invertible 
    and, therefore, $\mathrm{ker}f(T) = E$.
    The same argument shows that $\mathrm{ker}f(\tilde T)=E.$
    
    \item 
    \emph{Claim:} 
    $\mathrm{ker}f(T) = Q (\mathrm{ker}f(\tilde T))$. 
    To see this, first if $x \in  \mathrm{ker}f(T),$ then 
    \begin{align*}
        0 = f(T) x 
        &= Q f(\tilde T) Q^\top x 
        && (\text{By Useful Fact \ref{uf:polyfactor}}) \\
        &\Rightarrow Q^\top x \in \mathrm{ker}f(\tilde T) 
        && \left(\text{Since $Q$ is injective}\right) \\ 
        &\Rightarrow QQ^\top x \in Q \left( \mathrm{ker} f(\tilde T)\right) \\ 
        &\Rightarrow  x \in Q \left(\mathrm{ker}f(\tilde T)\right).
    \end{align*}
    This shows that $\mathrm{ker}f(T) \subseteq Q \left( \mathrm{ker}f(T) \right).$ 
    Next, assume $x \in Q(\mathrm{ker}f(\tilde T)$.
    If we let $y =Q^\top x$, then $y \in \mathrm{ker}f(\tilde T)$. 
    Following a similar argument from above, it follows that $y \in Q^\top \left(\mathrm{ker}f(T)\right)$. 
    Thus $x = Qy \in \mathrm{ker}f(T)$, concluding the argument. 
    \end{enumerate}
    
    Together, from the two claims above, it follows that
    $$
    Q(E) = Q(\mathrm{ker}f(\tilde T)) = \mathrm{ker}f(T) = E.
    $$
    In other words, $E$ is an invariant subspace of $Q$.
    In particular, this demonstrates that 
    $$
    Q = 
    \begin{bmatrix}
        D_{1} & Q_{1,2} \\
        0 & Q'
    \end{bmatrix}
    $$
    where $D_{1} \in \R^{2 \times 2}$, $Q_{1,2} \in \R^{2 \times (n-2)}$, and $Q' \in \R^{(n-2) \times (n-2)}$. 
    Since $Q \in O(n)$, it must be the case that $D_{1} \in O(2)$, $Q_{1,2} = 0$ and $Q' \in O(n-2)$. 
    As in \textit{Case 1}, we may now use the induction hypothesis and the fact that $T = Q\tilde T Q^\top$ to complete the proof.
\end{proof}

\subsection*{Repeated Eigenvalues}

When $A \in \mathbb{R}^{n \times n}$ has repeated eigenvalues, the structure of $\mathcal{T}(A)$ can be considerably more difficult to characterize for two reasons: \textit{non-semisimplicity} and \textit{non-contiguity}. 
This case is non-generic in the data-driven settings of interest, but for completeness we sketch the simplest extension.
Recall that $A \in \R^{n \times n}$ is \textit{semisimple} if it is diagonalizable over $\mathbb{C}$; that is, it has no degenerate eigenvalues. The second source of difficulty is introduced if the eigenvalue blocks corresponding to repeated eigenvalues do not appear contiguously down the diagonal of $T$.
Controlling for this, we can state the following theorem. 

\begin{theorem}
    Let $A \in \R^{n \times n}$ be semisimple, and let $T, \tilde T \in \mathcal{T}(A)$ both have contiguous eigenvalue orderings. 
    Then $T \sim \tilde T$ if and only if $T = Q\tilde T Q^\top$, where
    $Q \in O(n)$ is block diagonal,$Q=\mathrm{diag}(D_1, \dots, D_m)$, with $D_i \in O(k_i)$.
    Here, $k_i$ is the dimension of the $i^{th}$ contiguous block. 
    If the $i^{th}$ block corresponds to a real eigenvalue $\lambda$, then $k_i$ is the algebraic multiplicity of $\lambda$; if the block instead corresponds to a complex-conjugate pair, then it is twice the algebraic multiplicity. 
\end{theorem}

\emph{Proof sketch.} The proof is nearly identical to the proof of Theorem~\ref{thm:schur_invar}, except now the leading block is forced to have dimension $k_1$, rather than only $1$ or $2$. 
Replace accordingly $E =  \mathrm{span}\{e_1\}$ or $E = \mathrm{span}\{e_1, e_2\}$ with $E=  \mathrm{span}\{ e_1, \dots, e_k\}$, and use $f = t-\lambda$ as the annihilating polynomial in the real case. 
Semisimplicity and contiguity entail that $\mathrm{ker}f(T) = \mathrm{ker}f(\tilde T)=E$. 
As before, this yields $Q(E) = E$, and the block-diagonal conclusion then follows from induction. 

%% file: sections/A3-SchurMOAlgorithm.tex
\newpage 
\section{SchurMO Algorithm}
\label{sec:schurmo-algorithm}

SchurMO minimizes the combined loss
$\mathcal{L}(Q) = \lambda\,\mathcal{L}_\mathrm{Schur}(Q) + (1-\lambda)\,\mathcal{L}_M(Q)$
over $Q \in SO(n)$, where $\mathcal{L}_M(Q) = \|M \odot (Q^\top AQ)\|_F^2$ and the motif mask $M$ encodes the target structure to be recovered.
We optimize via Riemannian conjugate gradient descent, as implemented in \texttt{PyManopt}~\cite{JMLR:v17:16-177}, with gradients computed via automatic differentiation.
Since $\mathcal{L}$ is non-convex, multiple independent restarts are run in practice, each initialized with $Q_0$ drawn uniformly from $SO(n)$ (Haar measure; ~\cite{mezzadri2007generate}). 
The restart achieving the lowest final loss is retained.

\subsection{Band Search}
\label{sec:band_search}

We next consider the problem of identifying banded feedforward structure in a Schur form of an
input matrix $A \in \R^{n \times n}$.
We will say that a $\beta$-banded Schur form is one in which the support of the Schur form is
confined to the first $\beta \in \N$ subdiagonals.
Note that the pure chain structure, discussed at length in the main text, is the special case
of $\beta$-banded structure with $\beta = 1$.

\begin{minipage}{.57\textwidth}
The goal of \textit{band search} is to find the smallest $\beta$ for which $A$ admits a
$\beta$-banded Schur representation.
For $\beta \in \{1, \dots, n-1\}$, define a mask $M_\beta \in \R_{\geq 0}^{n \times n}$ by
$$
(M_\beta)_{ij} =
\begin{cases}
    1 & \text{if } i > j + \beta, \\
    0 & \text{otherwise,}
\end{cases}
$$
so that $\mathcal{L}_{M_\beta}(Q) = \| M_\beta \odot (Q^\top AQ) \|_F^2$ penalizes
below-band entries.
The banded objective follows the general form of Section~\ref{sec:schurmo}
$$
\mathcal{L}^\beta(Q) = \lambda\,\mathcal{L}_\mathrm{Schur}(Q)
+ (1-\lambda)\,\mathcal{L}_{M_\beta}(Q).
$$
We then seek the minimum admissible bandwidth
$$
\hat \beta = \min\bigl\{ \beta \;\big|\; \exists\, Q \in SO(n),\;
\mathcal{L}^\beta(Q) \leq \texttt{tol} \bigr\}.
$$
\end{minipage}%
\begin{minipage}{.40\textwidth}
\centering
\begin{figure}[H]
\centering
\begin{tikzpicture}
\pgfmathsetmacro{\nn}{8}
\pgfmathsetmacro{\bbw}{2}
\pgfmathsetmacro{\sz}{3.95/\nn}
\begin{scope}[scale=\sz]
    \fill[white] (0,0) rectangle (\nn,\nn);
    \foreach \r in {1,...,\nn} {
        \foreach \c in {1,...,\nn} {
            \pgfmathtruncatemacro{\x}{\c-1}
            \pgfmathtruncatemacro{\y}{\nn-\r}
            \pgfmathparse{\r < \c ? 1 : 0}
            \ifnum\pgfmathresult=1
                \fill[schurBlue, opacity=0.75] (\x,\y) rectangle (\x+1,\y+1);
            \else
                \pgfmathparse{\r - \c > \bbw ? 1 : 0}
                \ifnum\pgfmathresult=1
                    \fill[motifBlue, opacity=0.80] (\x,\y) rectangle (\x+1,\y+1);
                \fi
            \fi
        }
    }
    \foreach \i in {0,...,\nn} {
        \draw[black!18, line width=0.35pt] (0,\i) -- (\nn,\i);
        \draw[black!18, line width=0.35pt] (\i,0) -- (\i,\nn);
    }
    \foreach \k in {1,...,\nn} {
        \pgfmathtruncatemacro{\xk}{\k-1}
        \pgfmathtruncatemacro{\yk}{\nn-\k}
        \draw[black, line width=1.2pt]
            (\xk,\yk+1) -- (\xk+1,\yk+1) -- (\xk+1,\yk);
    }
    \foreach \k in {1,...,\nn} {
        \pgfmathtruncatemacro{\xk}{\k-1}
        \pgfmathtruncatemacro{\yk}{\nn-\k-1}
        \pgfmathparse{\yk >= 0 ? 1 : 0}
        \ifnum\pgfmathresult=1
            \draw[black!55, line width=0.6pt, dashed]
                (\xk,\yk+1) -- (\xk+1,\yk+1) -- (\xk+1,\yk);
        \fi
    }
    \foreach \k in {1,...,\nn} {
        \pgfmathtruncatemacro{\xk}{\k-1}
        \pgfmathtruncatemacro{\yk}{\nn-\k-\bbw-1}
        \pgfmathparse{\yk >= 0 ? 1 : 0}
        \ifnum\pgfmathresult=1
            \draw[black, line width=1.0pt]
                (\xk,\yk+1) -- (\xk+1,\yk+1) -- (\xk+1,\yk);
        \fi
    }
    \draw[black, line width=0.7pt] (0,0) rectangle (\nn,\nn);
    \node[white, font=\footnotesize] at (6.0, 6.5) {$\mathcal{L}_\mathrm{Schur}$};
    \node[white, font=\footnotesize] at (2.0, 1.5) {$\mathcal{L}_{M_\beta}$};
    \pgfmathsetmacro{\arryhi}{\nn-1}
    \pgfmathsetmacro{\arrylo}{\nn-1-\bbw}
    \draw[black!50, line width=0.4pt] (0,\arryhi) -- (-0.5,\arryhi);
    \draw[black!50, line width=0.4pt] (0,\arrylo) -- (-0.5,\arrylo);
    \draw[{Stealth[length=3pt,width=2.5pt]}-{Stealth[length=3pt,width=2.5pt]},
          black!65, line width=0.5pt]
        (-0.5,\arrylo) -- (-0.5,\arryhi)
        node[midway, left, font=\scriptsize] {$\beta$};
\end{scope}
\end{tikzpicture}
\caption{Visualization of the banded loss objective $\mathcal{L}^\beta(Q)$.}
\label{fig:band-mask}
\end{figure}
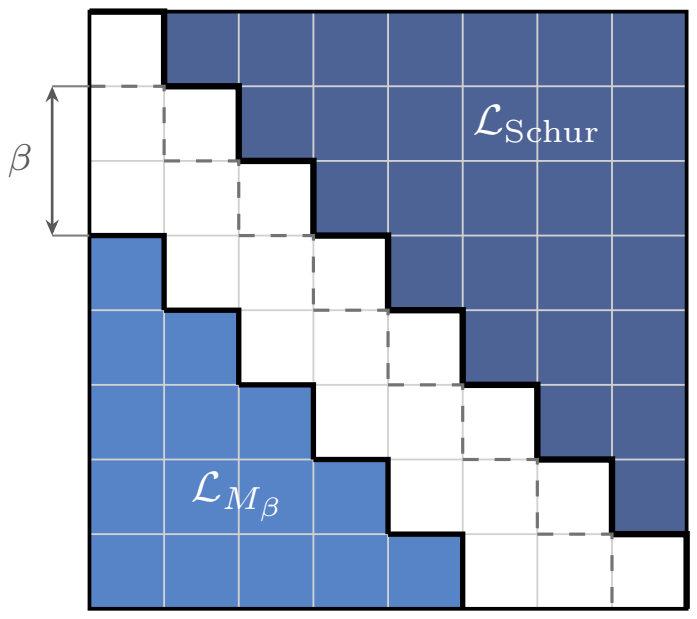
\end{minipage}
\vspace{0.5em}

Due to the non-convexity of the optimization objective, we allow multiple restarts with different
random initializations for each tested $\beta$.
We say width $\beta$ is \emph{successful} if at least $\texttt{Require\_Successes}$ restarts
achieve $\mathcal{L}^\beta(Q) \leq \texttt{tol}$.
The subroutine $\texttt{EvaluateWidth}$ runs $\texttt{Num\_Restarts}$ restarts of SchurMO at a fixed
$\beta$ and returns a tuple $(\texttt{works}, T^\star, Q^\star, \texttt{loss}^\star)$, where
$\texttt{works}$ indicates whether $\beta$ is successful and $(T^\star, Q^\star, \texttt{loss}^\star)$
is the lowest-loss restart.
To avoid exhaustively testing each $\beta \in \{1, \dots, n-1\}$, we instead use the bisection method on the interval $[\beta_{\min}, \beta_{\max}]$ (user-specified; $[1, \lfloor n/2 \rfloor]$ in our experiments), with an exponential warm-up for faster convergence (Algorithm~\ref{alg:bandsearch}).
\newpage
\begin{algorithm}[h]
\caption{Minimal Banded Width Search ($\texttt{BandSearch}$)}
\label{alg:bandsearch}
\begin{algorithmic}
    \REQUIRE
    $A \in \R^{n \times n}, \:
    \beta_{\min}, \beta_{\max} \in \{1, \dots, n-1\}, \:
    \texttt{Num\_Restarts} \in \N,
    \texttt{tol} \in \R^+, \:
    \texttt{Require\_Successes} \in \N$.

    \vspace{0.5em}
    \STATE \textit{\# exponential warm-up}
    \STATE $\beta \gets \beta_{\min}$, \: $\beta_{\mathrm{lo}} \gets 0$, \: $\beta_{\mathrm{hi}} \gets \texttt{None}$
    \WHILE{$\beta \leq \beta_{\max}$}
        \STATE
        $\texttt{works}, T^\star, Q^\star, \texttt{loss}^\star \gets
        \texttt{EvaluateWidth}(A, \mathcal{L}^\beta, \texttt{Num\_Restarts}, \texttt{tol}, \texttt{Require\_Successes})$
        \IF{$\texttt{works}$}
            \STATE $\beta_{\mathrm{hi}} \gets \beta$, \:
            $(T', Q', \texttt{loss}) \gets (T^\star, Q^\star, \texttt{loss}^\star)$
            \STATE \textbf{break}
        \ELSE
            \STATE $\beta_{\mathrm{lo}} \gets \beta$, \: $\beta \gets 2 \beta$
        \ENDIF
    \ENDWHILE

    \IF{$\beta_{\mathrm{hi}} = \texttt{None}$}
        \STATE \textbf{Return} $\texttt{failure}$
    \ENDIF

    \vspace{0.5em}
    \STATE \textit{\# bisection method}
    \WHILE{$\beta_{\mathrm{hi}} - \beta_{\mathrm{lo}} > 1$}
        \STATE $\beta \gets \lfloor (\beta_{\mathrm{hi}} + \beta_{\mathrm{lo}})/2 \rfloor$
        \STATE
        $\texttt{works}, T^\star, Q^\star, \texttt{loss}^\star \gets
        \texttt{EvaluateWidth}(A, \mathcal{L}^\beta, \texttt{Num\_Restarts}, \texttt{tol}, \texttt{Require\_Successes})$
        \IF{$\texttt{works}$}
            \STATE $\beta_{\mathrm{hi}} \gets \beta$, \:
            $(T', Q', \texttt{loss}) \gets (T^\star, Q^\star, \texttt{loss}^\star)$
        \ELSE
            \STATE $\beta_{\mathrm{lo}} \gets \beta$
        \ENDIF
    \ENDWHILE

    \vspace{0.5em}
    \STATE \textbf{Return} $T', \: Q', \: \beta_{\mathrm{hi}}, \: \texttt{loss}$
\end{algorithmic}
\end{algorithm}

\subsection{Modular Search}
\label{sec:modular}

\begin{minipage}{.5\textwidth}
Next, we describe the modular search pipeline, which applies the optimization framework to the discovery of modular structure in an input matrix $A \in \R^{n\times n}$.
For a split index $1 < k < n$, define the modular mask $M_k^{\mathrm{mod}} \in \R_{\geq 0}^{n\times n}$ and the modular loss
$$
    \mathcal{L}_{M_k^{\mathrm{mod}}}(Q) =
    \| M_k^{\mathrm{mod}} \odot (Q^\top AQ) \|_F^2
$$
where $M_k^{\mathrm{mod}}$ satisfies
\begin{align*}
     &M_k^{\mathrm{mod}}[:k, :k] = \mathbf{0}^{k \times k}, \quad
     M_k^{\mathrm{mod}}[:k, k:] = \mathbf{1}^{k \times (n-k)}, \\
     &M_k^{\mathrm{mod}}[k:,:k] = \mathbf{1}^{(n-k) \times k}, \quad
     M_k^{\mathrm{mod}}[k:, k:] = \mathbf{0}^{(n-k) \times (n-k)}.
\end{align*}
\end{minipage}
\begin{minipage}{.5\textwidth}
\centering
\begin{figure}[H]
\centering
\begin{tikzpicture}
\pgfmathsetmacro{\nn}{8}
\pgfmathsetmacro{\kk}{3}
\pgfmathsetmacro{\sz}{4.0/\nn}
\pgfmathsetmacro{\nk}{\nn-\kk}
\begin{scope}[scale=\sz]
    \fill[black!5] (0,0) rectangle (\nn,\nn);
    \foreach \r in {1,...,\nn} {
        \foreach \c in {1,...,\nn} {
            \pgfmathtruncatemacro{\x}{\c-1}
            \pgfmathtruncatemacro{\y}{\nn-\r}
            \pgfmathparse{\r <= \kk ? 1 : 0}
            \ifnum\pgfmathresult=1
                \pgfmathparse{\c > \kk ? 1 : 0}
                \ifnum\pgfmathresult=1
                    \fill[motifBlue, opacity=0.80] (\x,\y) rectangle (\x+1,\y+1);
                \else
                    \fill[white] (\x,\y) rectangle (\x+1,\y+1);
                \fi
            \else
                \pgfmathparse{\c <= \kk ? 1 : 0}
                \ifnum\pgfmathresult=1
                    \fill[motifBlue, opacity=0.80] (\x,\y) rectangle (\x+1,\y+1);
                \else
                    \fill[white] (\x,\y) rectangle (\x+1,\y+1);
                \fi
            \fi
        }
    }
    \foreach \i in {0,...,\nn} {
        \draw[black!18, line width=0.35pt] (0,\i) -- (\nn,\i);
        \draw[black!18, line width=0.35pt] (\i,0) -- (\i,\nn);
    }
    \draw[black, line width=1.3pt] (\kk,0) -- (\kk,\nn);
    \draw[black, line width=1.3pt] (0,\nn-\kk) -- (\nn,\nn-\kk);
    \draw[black, line width=0.8pt] (0,0) rectangle (\nn,\nn);
    \node[font=\scriptsize, anchor=north] at (\kk/2,-0.2) {$k$};
    \node[font=\scriptsize, anchor=north] at (\kk+\nk/2,-0.2) {$n{-}k$};
    \node[font=\scriptsize, anchor=east]  at (-0.2,\nn-\kk/2) {$k$};
    \node[font=\scriptsize, anchor=east]  at (-0.2,\nk/2) {$n{-}k$};
\end{scope}
\end{tikzpicture}
    \caption{Modular mask $M_k^{\mathrm{mod}}$.}
\label{fig:Walpha}
\end{figure}
\end{minipage}

The \texttt{BestSplit} algorithm (Algorithm \ref{alg:bs}) searches over $k \in \{\texttt{Min\_Block\_Size}, \dots, n - \texttt{Min\_Block\_Size}\}$, where $\texttt{Min\_Block\_Size}$ is a hyperparameter preventing trivially small modules.
For each candidate $k$, SchurMO is applied with mask $M_k^{\mathrm{mod}}$ to find $Q \in SO(n)$ minimizing $\mathcal{L}_{M_k^{\mathrm{mod}}}(Q)$.
Since the objective is non-convex, multiple restarts are run per candidate.
The subroutine $\texttt{EvaluateSplit}$ runs $\texttt{Num\_Restarts}$ restarts at a fixed $k$ and returns the lowest-loss result $(Q^\star, B^\star, \texttt{loss}^\star)$, where
$$
\texttt{loss}^\star =
\frac{n^2}{2k(n-k)}
\frac{\|M_k^{\mathrm{mod}} \odot B^\star\|_F^2}{\|B^\star\|_F^2}
$$
is the size-normalized relative off-block loss.

\begin{algorithm}[h]
\caption{Best Split Algorithm ($\texttt{BestSplit}$)}
\label{alg:bs}
\begin{algorithmic}
    \REQUIRE
    $A \in \R^{n \times n}, \:
    \texttt{Min\_Block\_Size} \in \N, \:
    \texttt{Num\_Restarts} \in \N$.

    \STATE $\texttt{best\_loss} \gets \infty$, \: $k^\star \gets \texttt{None}$,
    \: $Q' \gets \texttt{None}$, \: $B' \gets \texttt{None}$

    \FOR{$k \in \{\texttt{Min\_Block\_Size},\: \dots,\: n - \texttt{Min\_Block\_Size}\}$}
        \STATE $Q^\star, B^\star, \texttt{loss}^\star \gets
        \texttt{EvaluateSplit}(A,\: \mathcal{L}_{M_k^{\mathrm{mod}}},\: \texttt{Num\_Restarts})$
        \IF{$\texttt{loss}^\star < \texttt{best\_loss}$}
            \STATE $\texttt{best\_loss} \gets \texttt{loss}^\star$, \:
            $k^\star \gets k$, \:
            $Q' \gets Q^\star$, \: $B' \gets B^\star$
        \ENDIF
    \ENDFOR
    \STATE \textbf{Return} $B',\: Q',\: k^\star,\: \texttt{best\_loss}$
\end{algorithmic}
\end{algorithm}

To recover arbitrarily many modules, $\texttt{Blockify}$ (Algorithm~\ref{alg:block}) recursively applies $\texttt{BestSplit}$ to each discovered block.

\begin{algorithm}[h]
\caption{$\texttt{Blockify}$}
\label{alg:block}
\begin{algorithmic}
    \REQUIRE
    $A \in \R^{m \times m}, \:
    \texttt{Min\_Block\_Size} \in \N, \:
    \texttt{Num\_Restarts} \in \N, \:
    \texttt{Depth} \in \N, \:
    \texttt{Max\_Depth} \in \N, \:
    \texttt{tol} \in \R^+$

    \vspace{0.5em}
    \STATE \textit{\# ensure appropriate depth}

    \IF{$\texttt{Depth} \geq \texttt{Max\_Depth}$ \textbf{or} $m < 2\cdot\texttt{Min\_Block\_Size}$}
        \STATE \textbf{Return} $A,\: I_m,\: [\:]$
    \ENDIF

    \vspace{0.5em}
    \STATE \textit{\# find optimal split}
    \STATE $B,\: Q_B,\: k^\star,\: \texttt{loss} \gets
    \texttt{BestSplit}(A,\: \texttt{Min\_Block\_Size},\: \texttt{Num\_Restarts})$

    \vspace{0.5em}
    \STATE \textit{\# ensure sufficiently low normalized loss}
    \IF{$\texttt{loss} \geq \texttt{tol}$}
        \STATE \textbf{Return} $A,\: I_m,\: [\:]$
    \ENDIF

    \vspace{0.5em}
    \STATE \textit{\# define sub-blocks}
    \STATE $B_1 \gets B[:k^\star,:k^\star]$, \quad
    $B_2 \gets B[k^\star:,k^\star:]$

    \vspace{0.5em}
    \STATE \textit{\# recursively split sub-blocks}
    \STATE $B_1',\: Q_{B_1},\: \texttt{block\_indices}_{B_1} \gets
        \texttt{Blockify}(B_1,\: \texttt{Min\_Block\_Size},\: \texttt{Num\_Restarts},$
    \STATE \hspace{3.5em}$\texttt{Depth}+1,\: \texttt{Max\_Depth},\: \texttt{tol})$
    \STATE $B_2',\: Q_{B_2},\: \texttt{block\_indices}_{B_2} \gets
        \texttt{Blockify}(B_2,\: \texttt{Min\_Block\_Size},\: \texttt{Num\_Restarts},$
    \STATE \hspace{3.5em}$\texttt{Depth}+1,\: \texttt{Max\_Depth},\: \texttt{tol})$

    \vspace{0.5em}
    \STATE \textit{\# construct final rotation and transformed matrix}
    \STATE $Q_2 \gets \mathrm{diag}(Q_{B_1}, Q_{B_2})$
    \STATE $Q_{\mathrm{total}} \gets Q_B\, Q_2$
    \STATE $B_{\mathrm{total}} \gets Q_{\mathrm{total}}^\top A\, Q_{\mathrm{total}}$

    \vspace{0.5em}
    \STATE \textit{\# adjust block indices}
    \STATE \textbf{for each} $b \in \texttt{block\_indices}_{B_2}$\textbf{:} \; $b \gets b + k^\star$
    \STATE $\texttt{block\_indices} \gets
    \texttt{block\_indices}_{B_1} + [k^\star] + \texttt{block\_indices}_{B_2}$

    \vspace{0.5em}
    \STATE \textbf{Return} $B_{\mathrm{total}},\: Q_{\mathrm{total}},\: \texttt{block\_indices}$
\end{algorithmic}
\end{algorithm}
As a final step, a Schur decomposition is applied independently to each recovered block of $B_{\mathrm{total}}$. This yields orthogonal $Q_1, \dots, Q_K$ and quasi-triangular factors $T_1, \dots, T_K$.
The total transformation is then
$$
Q_{\mathrm{final}} = Q_{\mathrm{total}}\, \mathrm{diag}(Q_1, \dots, Q_K),
\quad
T = Q_{\mathrm{final}}^\top A\, Q_{\mathrm{final}} \approx \mathrm{diag}(T_1, \dots, T_K),
$$
giving an approximately block-diagonal representation of $A$ with $K$ feedforward modules, each in Schur form.

%% file: sections/A2-GreedyAlgorithm.tex
\newpage
\section{Greedy Combinatorial Algorithm}
\label{sec:appendix-greedy}
To the best of the authors' collective knowledge, the \textit{Schur ordering problem} presented in Section~\ref{sec:main-sop} is novel to both the combinatorial and manifold optimization literature. 
As such, there are no known existing benchmarks against which we can compare the proposed optimization procedure. 
Here, we propose benchmarking the SchurMO algorithm against the combinatorial greedy algorithm, which we specify below. 

The greedy algorithm is a combinatorial algorithm that iteratively swaps the eigenvalue blocks of a Schur form to minimize $\mathcal{L}_M(T) = \| M \odot T\|_F^2$ for $M \in \mathbb{R}^{n \times n}_{\geq 0}$.
Re-orderings are implemented using LAPACK's \texttt{dtrexc} routine~\cite{anderson1999lapack}.

\paragraph{Real Spectrum.}
Let $\lambda_1, \dots , \lambda_n$ be any fixed ordering of the eigenvalues of $A$.
For a permutation $\pi \in S_n$, let $T_\pi$ denote a real Schur form with 
$\mathrm{diag}(T_\pi) = (\lambda_{\pi(1)}, \dots , \lambda_{\pi(n)})$, and let $Q_\pi$ be the corresponding orthogonal factor in $T_\pi = Q_\pi^\top A Q_\pi$.

We define the neighborhood of $\pi$ as the set of permutations $\mathcal{N}(\pi) \subset S_n$ that differ from $\pi$ by a transposition (swap of two elements).
For example, if $\pi = (2,4,1,3)$, then $(2,3,1,4) \in \mathcal{N}(\pi)$ but $(1,2,3,4) \notin \mathcal{N}(\pi)$.

The subroutine $\texttt{OrdSchur}(T_\pi, Q_\pi, \pi')$ takes the current Schur form and orthogonal factor together with a neighbor $\pi' \in \mathcal{N}(\pi)$, and returns $(T_{\pi'}, Q_{\pi'})$ via 
two
\texttt{dtrexc} 
calls. 

\begin{algorithm}[h]
\caption{Greedy Schur Reordering (Real Spectrum)}
\begin{algorithmic}
    \REQUIRE $A \in \R^{n \times n}, \: M \in \R_{\geq 0}^{n \times n}$

    \STATE Select $\pi \in S_n$ at random; construct $T_\pi, Q_\pi$ via \texttt{scipy.linalg.schur} and \texttt{dtrexc}

    \STATE $\texttt{updated} \gets \texttt{true}$
    \WHILE{$\texttt{updated} = \texttt{true}$}
        \STATE $\texttt{updated} \gets \texttt{false}$
        \STATE $T_{\mathrm{best}} \gets T_\pi$, \: $Q_{\mathrm{best}} \gets Q_\pi$, \: $\pi_{\mathrm{best}} \gets \pi$
        \FOR{$\pi' \in \mathcal{N}(\pi)$}
            \STATE $T_{\pi'}, Q_{\pi'} \gets \texttt{OrdSchur}(T_\pi,\: Q_\pi,\: \pi')$
            \IF{$\mathcal{L}_M(T_{\pi'}) < \mathcal{L}_M(T_{\mathrm{best}})$}
                \STATE $T_{\mathrm{best}} \gets T_{\pi'}$,\: $Q_{\mathrm{best}} \gets Q_{\pi'}$, \: $\pi_{\mathrm{best}} \gets \pi'$
                \STATE $\texttt{updated} \gets \texttt{true}$
            \ENDIF
        \ENDFOR
        \STATE $T_\pi \gets T_{\mathrm{best}}$,\: $Q_\pi \gets Q_{\mathrm{best}}$, \: $\pi \gets \pi_{\mathrm{best}}$
    \ENDWHILE
    \STATE \textbf{Return} $T_\pi,\: Q_\pi$
\end{algorithmic}
\end{algorithm}

\paragraph{Complex Spectrum.}

Let $m$ denote the total number of diagonal blocks.
$\texttt{OrdSchur}$ extends directly with $\pi \in S_m$, since \texttt{dtrexc} handles both $1 \times 1$ and $2 \times 2$ blocks.
Each $2 \times 2$ block also admits a rotational invariance (Appendix~\ref{sec:appendix-invariances}), resolved by $\texttt{OptimizeTheta}(T, Q)$ via a grid search over $\theta \in [0, \pi)$ minimizing $\mathcal{L}_M(T)$. 
\begin{algorithm}[h]
\caption{Greedy Schur Reordering (Complex Spectrum)}
\begin{algorithmic}
    \REQUIRE $A \in \R^{n \times n}, \: M \in \R_{\geq 0}^{n \times n}$

    \STATE Select $\pi \in S_m$ at random; construct $T_\pi, Q_\pi$ via \texttt{scipy.linalg.schur} and \texttt{dtrexc}
    \STATE $T_\pi, Q_\pi \gets \texttt{OptimizeTheta}(T_\pi, Q_\pi)$

    \STATE $\texttt{updated} \gets \texttt{true}$
    \WHILE{$\texttt{updated} = \texttt{true}$}
        \STATE $\texttt{updated} \gets \texttt{false}$
        \STATE $T_{\mathrm{best}} \gets T_\pi$, \: $Q_{\mathrm{best}} \gets Q_\pi$, \: $\pi_{\mathrm{best}} \gets \pi$
        \FOR{$\pi' \in \mathcal{N}(\pi)$}
            \STATE $T_{\pi'}, Q_{\pi'} \gets \texttt{OrdSchur}(T_\pi,\: Q_\pi,\: \pi')$
            \STATE $T_{\pi'}, Q_{\pi'} \gets \texttt{OptimizeTheta}(T_{\pi'}, Q_{\pi'})$
            \IF{$\mathcal{L}_M(T_{\pi'}) < \mathcal{L}_M(T_{\mathrm{best}})$}
                \STATE $T_{\mathrm{best}} \gets T_{\pi'}$, \: $Q_{\mathrm{best}} \gets Q_{\pi'}$, \: $\pi_{\mathrm{best}} \gets \pi'$
                \STATE $\texttt{updated} \gets \texttt{true}$
            \ENDIF
        \ENDFOR
        \STATE $T_\pi \gets T_{\mathrm{best}}$, \: $Q_\pi \gets Q_{\mathrm{best}}$, \: $\pi \gets \pi_{\mathrm{best}}$
    \ENDWHILE
    \STATE \textbf{Return} $T_\pi,\: Q_\pi$
\end{algorithmic}
\end{algorithm}

%% file: sections/A4-Numerics.tex
\raggedbottom 
\section{Numerical Experiments}
\label{sec:numerics}
\newcommand{\rs}{\textcolor{red}{$(\star)$}}

This appendix provides full experimental details for the numerical evaluations reported in the main text.
We organize the presentation by motif type: chain (Section~\ref{sec:numerics-chain}), banded (Section~\ref{sec:numerics-banded}), modular (Section~\ref{sec:numerics-modular}).
Additionally, we report the results of negative control experiments, confirming that SchurMO reliably distinguishes matrices containing then target motif from random matrices.
We write $\mathcal{U}(a,b)$ to denote the uniform distribution on the interval $[a,b]$.

\textit{Software.} SchurMO and all numerical experiments are written in Python and executed with Python 3.11 (PyManopt 2.2.1, SciPy 1.17.1, NumPy 2.4.6) or Python 3.12.10. All experiments optimize over $SO(n)$ using Riemannian conjugate gradient descent, as implemented in \texttt{PyManopt} \cite{JMLR:v17:16-177}, with gradients computed using the \texttt{autograd} backend. In addition, \texttt{SciPy} is used to compute the baseline Schur Decomposition.\leavevmode \\\\
\textit{Hardware.} Computations were run on CPU nodes of two types: the \texttt{BandSearch} experiments on nodes with 2 Intel Xeon Gold 6248 processors (20 cores at 2.5 GHz, 192 GB of memory per node), all other experiments on AMD EPYC 9654 nodes (with part of the banded noise robustness runs on Intel Xeon Gold 6242/6242R and Platinum 8480 nodes), one CPU core per restart. Run times are summed over restarts. \leavevmode \\\\

\subsection{Chain Motif Recovery}
\label{sec:numerics-chain}

\paragraph{Ground truth generation.}
A ground truth chain matrix $T_{\mathrm{true}} \in \R^{n \times n}$ is a quasi-lower-triangular with nonzero entries only on the diagonal and the first subdiagonal (or, in addition, the first superdiagonal when a $2 \times 2$ complex block populates the $(i ,i+1)$ entry).
Diagonal blocks are either $1 \times 1$ (corresponding to a real eigenvalue) or $2 \times 2$ (corresponding to a complex-conjugate pair), constructed as follows.
The real $1 \times 1$ eigenvalue blocks $[\lambda]$ are sampled from $\lambda \sim \mathcal{U}(-1.5, 0.5)$.
Complex $2 \times 2$ blocks are constructed according to
$$
\begin{bmatrix}
    a & - b \\
    b & a
\end{bmatrix},
\quad
a \sim \mathcal{U}(-1.5, 0.5),
\quad
b \sim \mathcal{U}(0.5, 1.5),
$$

 corresponding to the conjugate complex pair $a \pm ib$.
Between consecutive blocks, a single coupling term entry is set according to $T_{s,e} \sim \mathcal{U}(0.5, 1.5)$, where $s$ is the first row index of the downstream block, and $e$ is the last row index of the upstream block.
All other off-diagonal entries are set to zero.
The input matrix is $A = Q T_{\mathrm{true}} Q^\top + E$, where $Q$ is the orthogonal $Q$ factor of the QR decomposition of a random $n \times n$ standard Gaussian matrix, and $E_{i,j} \overset{i.i.d.}{\sim} \mathcal{N}(0, \sigma^2)$ with $\sigma^2 = \mathrm{Var}\big((A_0)_{i,j}\big)/\mathrm{SNR}$ and $A_0 = Q T_{\mathrm{true}} Q^\top$.
Noise levels are reported as $1/\sqrt{\mathrm{SNR}}$.

\paragraph{Experimental Protocol}

Table~\ref{tab:chain_hyp} summarizes the hyperparameters used in the chain motif experiments.
For each condition, 50 independent matrices are generated.
Each matrix starts with an independent ground truth, with the prescribed ratio of complex to total eigenvalues.
The real and complex eigenvalue blocks are ordered randomly down the diagonal, and entries are then populated according to the procedure described above.
Each matrix runs 10 restarts (20 in the eigenvalue complexity and $\ell_1$ weight experiments) of \texttt{SchurMO} with different random and independent initializations of $Q \in SO(n)$; the restart achieving the lowest final loss is retained.
Baselines are the naive Schur decomposition (\texttt{scipy.linalg.schur} with default ordering) and the greedy combinatorial algorithm described in Appendix~\ref{sec:appendix-greedy}.

\begin{table}[H]
    \centering
    \small
    \begin{tabular}{ll}
    \toprule
    \textbf{Parameter} & \textbf{Value} \\
    \midrule
    \multicolumn{2}{l}{\textit{Scaling and noise experiments}} \\
    Matrix sizes $n$ & $\{10,\; 25,\; 50,\; 75,\; 100,\; 125\}$ \\
    Complex eigenvalue ratio & $\{0,\; 0.25\}$ \\
    Noise levels $1/\sqrt{\mathrm{SNR}}$ & $\{0,\; 0.01,\; 0.032,\; 0.1,\; 0.22,\; 0.32,\; 0.45\}$ \\
    Matrices per $(n,\;\text{complex ratio},\;\text{noise})$ & $50$ \\
    Restarts per matrix & $10$ \\
    Max iterations per restart & $50{,}000$ \\
    \midrule
    \multicolumn{2}{l}{\textit{Eigenvalue complexity experiments}} \\
    Matrix sizes $n$ & $\{10,\; 25,\; 50,\; 75,\; 100,\; 125\}$ \\
    Complex eigenvalue ratio & $\{0,\; 0.25,\; 0.5,\; 1\}$ \\
    Noise levels $1/\sqrt{\mathrm{SNR}}$ & $0$ \\
    Matrices per $(n,\;\text{complex ratio})$ & $50$ \\
    Restarts per matrix & $20$ \\
    Max iterations per restart & $10{,}000$ \\
    \midrule
    \multicolumn{2}{l}{\textit{$\ell_1$ weight experiments}} \\
    Matrix sizes $n$ & $\{10,\; 25,\; 50,\; 75,\; 100,\; 125\}$ \\
    Complex eigenvalue ratio & $0.25$ \\
    $\ell_1$ weight & $\{0,\; 0.1,\; 0.5,\; 1\}$ \\
    Matrices per $(n,\;\ell_1\text{ weight})$ & $25$ \\
    Restarts per matrix & $20$ \\
    Max iterations per restart & $10{,}000$ \\
    \midrule
    \multicolumn{2}{l}{\textit{All experiments}} \\
    Optimizer & Riemannian conjugate gradient (CG) \\
    Gradient norm stopping threshold & $10^{-8}$ \\
    Step size stopping threshold & $10^{-10}$ \\
    $\ell_1$ weight (complex chains) & $1$ (unless varied) \\
    $\lambda$ & 0.5 \\
    \bottomrule
    \end{tabular}
    \caption{Hyperparameters for chain motif experiments. Greedy uses the same number of restarts as SchurMO.}
    \label{tab:chain_hyp}
\end{table}

\paragraph{Evaluation.}

Performance is measured by the \textit{motif score}
$$
\mathrm{MS}(T^*, T_{\mathrm{true}}) =
\frac{\| \mathbf{1}[T_{\mathrm{true}}] \odot T^*\|_F^2}{\|T^*\|_F^2} \in [0,1].
$$
where $ \mathbf{1}[T_{\mathrm{true}}]$ is the binary support mask of the ground truth matrix (entry $= 1$ \textit{iff} $|(T_{\mathrm{true}})_{i,j}| > 10^{-6}$), and $T^*$ is the learned representation.
A score of $1$ indicates that all the Frobenius weight of $T^*$ has been allocated to the support of $T_{\mathrm{true}}$, with lower scores indicating that an increasing proportion of the Frobenius weight has been allocated outside the support.
Because the Frobenius norm is invariant under orthogonal similarity transformations, $\| T^*\|_F^2 = \| A\|_F^2$, meaning the denominator of the motif score is identical for each restart.
For each trial, we report the motif score of the best restart.

\begin{figure}[H]
  \centering
  \includegraphics[width=\linewidth]{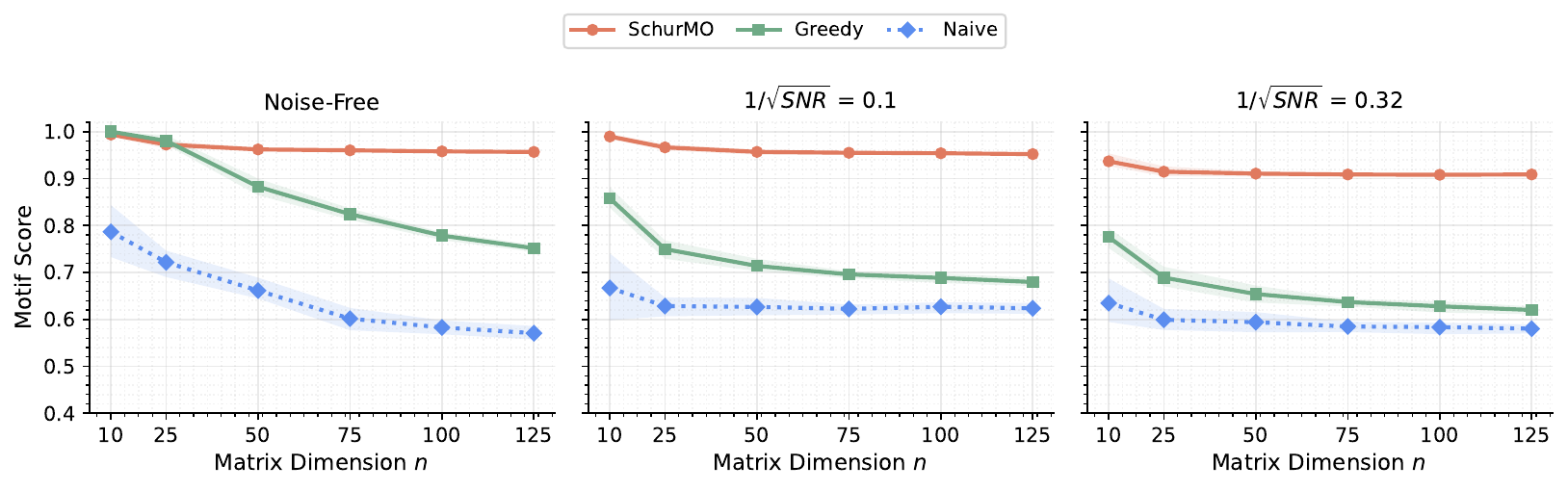}\par\medskip
  \includegraphics[width=\linewidth]{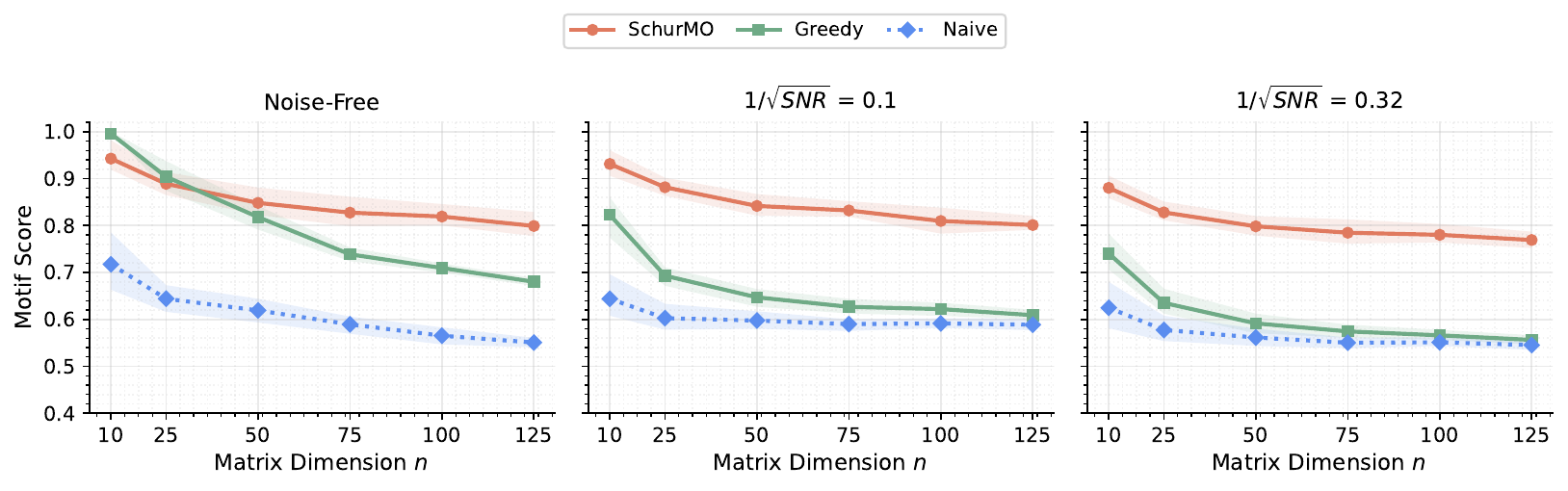}\par\medskip
  \includegraphics[width=.45\linewidth]{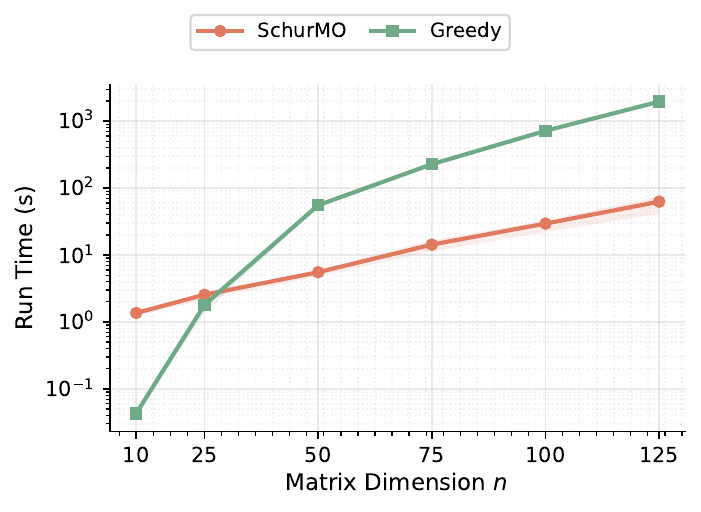}\hfill
  \includegraphics[width=.45\linewidth]{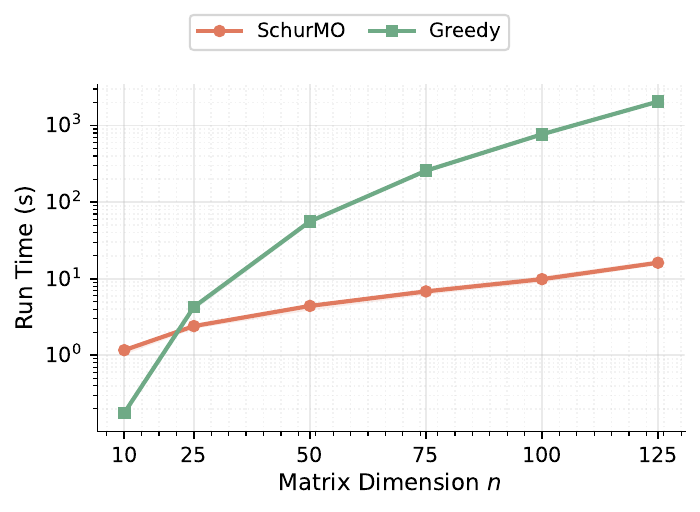}
  \caption{\textbf{Chain scaling and noise.} Motif score versus dimension $n$ at $1/\sqrt{\mathrm{SNR}} = 0$, $0.1$ and $0.32$ for real chains (top) and chains with $25\,\%$ complex eigenvalues (middle). Bottom: run time (in seconds, total over 10 restarts, noise-free) for real (left) and complex (right) chains. 50 matrices per $n$, mean $\pm$ SEM (run time: mean and IQR).}
  \label{fig:chain-fixed}
\end{figure}

\paragraph{Noise Robustness.}
To evaluate robustness to observation noise, we repeat the above experimental procedure with input matrices of the form
$$
A = Q T_{\mathrm{true}} Q^\top + E, \qquad E_{i,j} \overset{i.i.d.}{\sim} \mathcal{N}(0, \sigma^2),
$$
for $1/\sqrt{\mathrm{SNR}} \in \{0,\; 0.01,\; 0.032,\; 0.1,\; 0.22,\; 0.32,\; 0.45\}$.
SchurMO keeps a mean motif score above $0.9$ for real chains up to $n = 125$ at $1/\sqrt{\mathrm{SNR}} = 0.32$, where Greedy and the naive decomposition score $0.62$ and $0.58$ at $n = 125$ (Figure~\ref{fig:chain-fixed}).

\begin{figure}[H]
  \centering
  \includegraphics[width=1\linewidth]{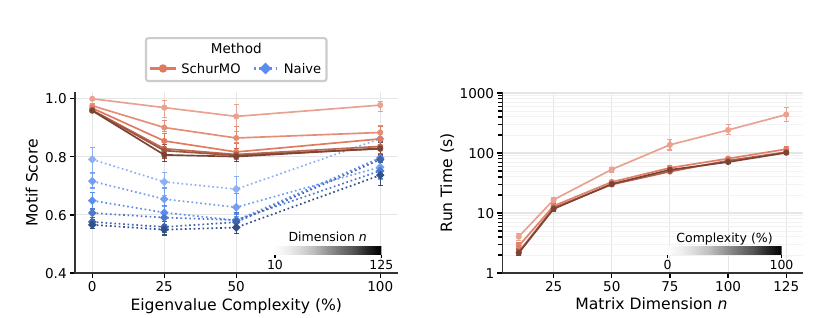}
  \caption{\textbf{Supplementary chain results.} Left: Median motif score versus eigenvalue complexity (in $\%$). Color represents method and error bars indicate the IQR. Right: Run time (in seconds, total over 20 restarts) versus dimension $n$ for SchurMO, color encodes eigenvalue complexity. Noise-free, 50 matrices per condition.}
  \label{fig:chain-scaling}
\end{figure}

\paragraph{Eigenvalue complexity.}
With complex eigenvalues, SchurMO stays above the naive decomposition at every $n$ and complexity, with median motif scores of at least $0.80$ up to $n = 125$ (Figure~\ref{fig:chain-scaling}).

\begin{figure}[H]
  \centering
  \includegraphics[width=1\linewidth]{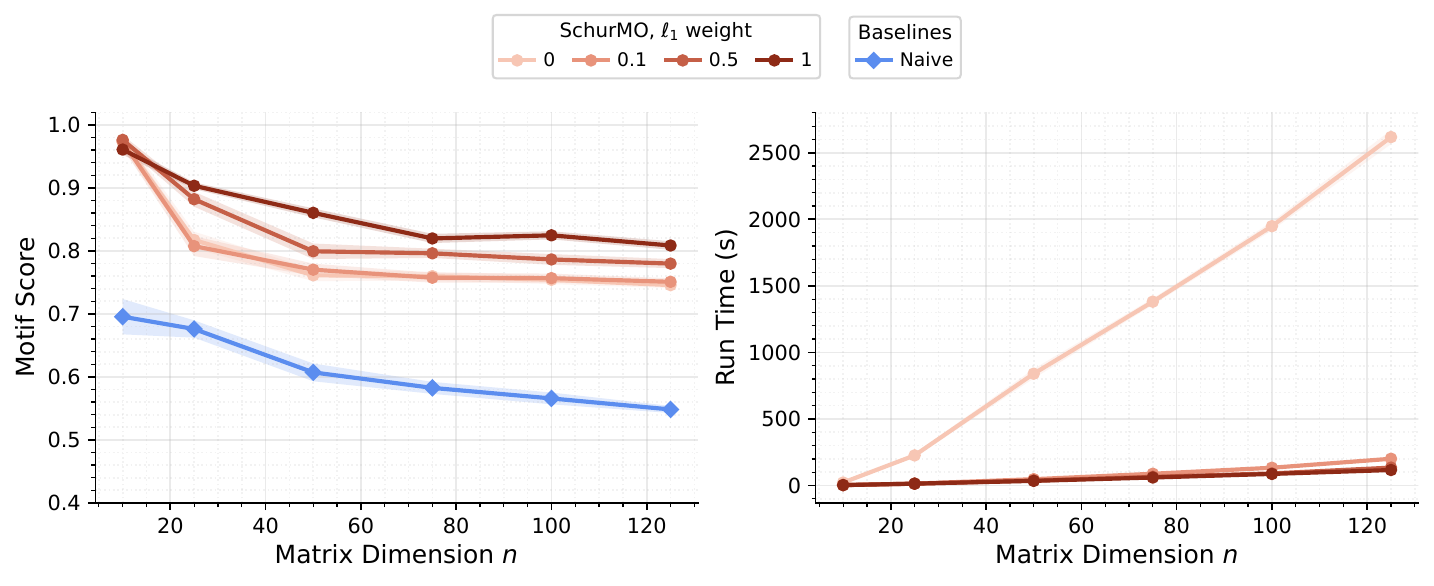}
  \caption{\textbf{$\ell_1$ weight for complex chains.} Left: motif score versus dimension $n$ for SchurMO with $\ell_1$ weight 0, 0.1, 0.5 and 1 (light to dark) and the naive decomposition. Right: SchurMO run time (in seconds, total over 20 restarts). $25\,\%$ complex eigenvalues, noise-free, 25 matrices per $n$ and weight (naive: 10 matrices per $n$), mean $\pm$ SEM.}
  \label{fig:chain-l1}
\end{figure}

\paragraph{$\ell_1$ weight.}
Without the $\ell_1$ term, complex chains are often recovered with mixed orientation.
Weight 1 gives the highest mean motif score for $n \ge 25$ ($0.83$ vs.\ $0.75$ without $\ell_1$ at $n = 100$), and any $\ell_1$ term reduces the run time more than tenfold for $n \ge 25$ ($87$ vs.\ $1{,}948$\,s at $n = 100$, Figure~\ref{fig:chain-l1}). Without $\ell_1$, most restarts reach the iteration limit.

\subsection{Banded Motif Recovery}
\label{sec:numerics-banded}

\textbf{Ground truth generation.}
A ground truth banded matrix $T_{\mathrm{true}}^\beta \in \R^{n \times n}$ is lower triangular with nonzero entries on the diagonal and first $\beta \in \{1, \dots, n-1\}$ subdiagonals.
Entries are populated according to
$$
T_{i,i}\sim \mathcal{U}(-1.5,0.5), \qquad T_{i+k, i}\sim \mathcal{U}(0.5,1.5) \text{ for } k=1,\dots, \beta,
$$
with all remaining entries set to zero.
All eigenvalues are real.
As in the chain case, the observed matrix is $A=Q T_{\mathrm{true}} Q^\top + E$, where $Q$ is generated as in the chain case and $E_{i,j}\overset{i.i.d.}{\sim}\mathcal{N}(0, \sigma^2)$.

\paragraph{Experimental Protocol}

\begin{figure}[H]
  \centering
  \includegraphics[width=1\linewidth]{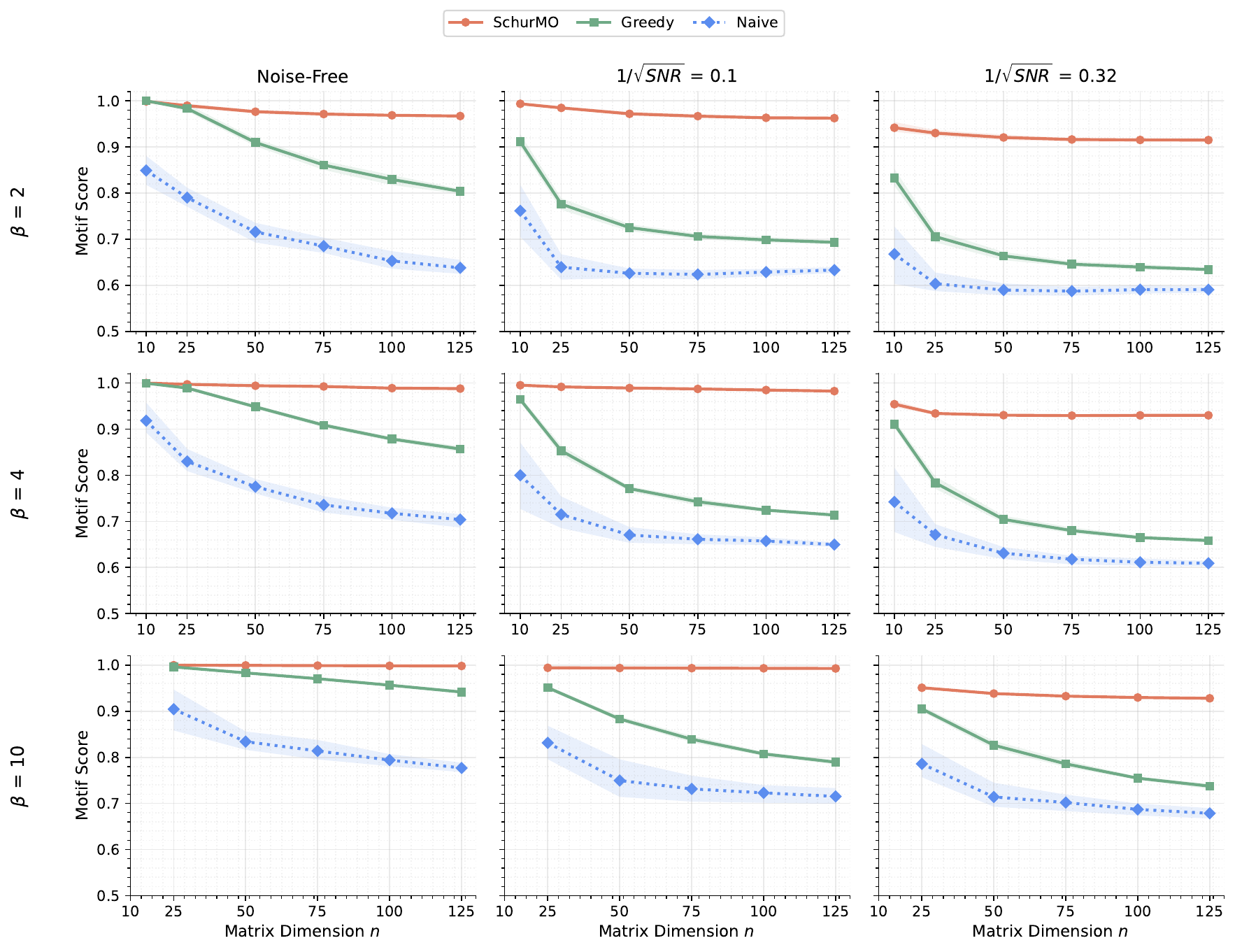}
  \caption{\textbf{Banded scaling and noise.} Motif score versus dimension $n$ for $\beta = 2, 4, 10$ (rows) at $1/\sqrt{\mathrm{SNR}} = 0$, $0.1$ and $0.32$ (columns). SchurMO and Greedy given the true $\beta$. 50 matrices per $n$ ($\beta = 10$: $n \ge 25$, 49 at $n = 50$), mean and IQR.}
  \label{fig:banded-fixed}
\end{figure}

\begin{figure}[H]
  \centering
  \includegraphics[width=1\linewidth]{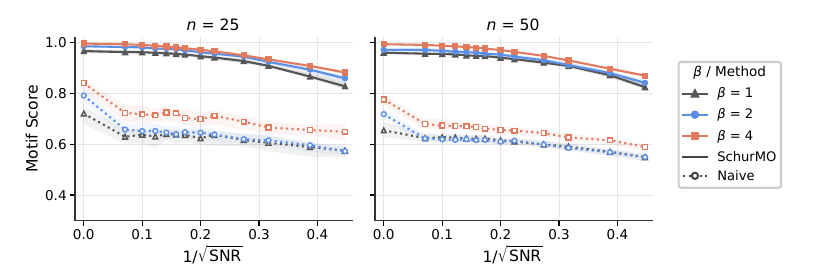}
  \caption{Motif score versus $1/\sqrt{\mathrm{SNR}}$ for $\beta = 1$ (chain), 2 and 4, at $n = 25$ (left) and $n = 50$ (right). SchurMO given the true bandwidth (solid) and the naive decomposition (dotted, hollow markers). 50 matrices per point (40 for $\beta = 1$, $n = 50$, $1/\sqrt{\mathrm{SNR}} = 0.39$), median and IQR.}
  \label{fig:banded-noise}
\end{figure}

Table \ref{tab:band_hyp} summarizes the hyperparameters used in the banded motif experiments.
In the scaling and noise experiments, SchurMO is given the true bandwidth $\beta$ and compared with Greedy and the naive decomposition on the same matrices (Figures~\ref{fig:banded-fixed} and~\ref{fig:banded-noise}).
In the width search experiments, SchurMO does not receive $\beta$ as input.
Instead, it runs \texttt{BandSearch} (Appendix \ref{sec:band_search}) to identify the smallest $\beta^*$ for which a $\beta^*$-banded Schur form can be reliably recovered.
These experiments use separately generated matrices.

\begin{table}[H]
    \centering
    \small
    \begin{tabular}{ll}
    \toprule
    \textbf{Parameter} & \textbf{Value} \\
    \midrule
    \multicolumn{2}{l}{\textit{Scaling and noise experiments (true $\beta$ given)}} \\
    Matrix sizes $n$ & $\{10,\; 25,\; 50,\; 75,\; 100,\; 125\}$ \\
    Ground-truth bandwidths $\beta$ & $\{2,\; 4,\; 10\}$ ($\beta = 10$ for $n \ge 25$) \\
    Noise levels $1/\sqrt{\mathrm{SNR}}$ & $\{0,\; 0.01,\; 0.032,\; 0.1,\; 0.22,\; 0.32,\; 0.45\}$ \\
    Matrices per $(n,\;\beta,\;\text{noise})$ & $50$ \\
    Restarts per matrix & $10$ \\
    \midrule
    \multicolumn{2}{l}{\textit{Noise robustness experiments (true $\beta$ given)}} \\
    Matrix sizes $n$ & $\{25,\; 50\}$ \\
    Ground-truth bandwidths $\beta$ & $\{1,\; 2,\; 4\}$ \\
    Noise levels $1/\sqrt{\mathrm{SNR}}$ & 13 levels in $[0,\; 0.45]$ \\
    Matrices per $(n,\;\beta,\;\text{noise})$ & $50$ \\
    Restarts per matrix & $5$ \\
    \midrule
    \multicolumn{2}{l}{\textit{Width search (\texttt{BandSearch})}} \\
    Matrix sizes $n$ & $\{10,\; 25,\; 50,\; 75,\; 100\}$ \\
    Ground-truth bandwidths $\beta$ & $\{2,\; 4,\; 10\}$ ($\beta = 10$ for $n \ge 25$) \\
    Noise levels $1/\sqrt{\mathrm{SNR}}$ & $0$ \\
    Matrices per $(n,\;\beta)$ & $25$ \\
    Restarts per candidate width & $2$ (bracketing), $5$ (bisection) \\
    Motif score threshold (success criterion) & $0.995$ \\
    Required successes per candidate width & $1$ \\
    \midrule
    \multicolumn{2}{l}{\textit{All experiments}} \\
    Optimizer & Riemannian CG \\
    Max iterations per restart & $50{,}000$ \\
    Gradient norm stopping threshold & $10^{-8}$ \\
    Step size stopping threshold & $10^{-10}$ \\
    $\lambda$ & 0.5 \\
    \bottomrule
    \end{tabular}
    \caption{Hyperparameters for banded motif experiments.}
    \label{tab:band_hyp}
\end{table}

\begin{figure}[H]
  \centering
  \includegraphics[width=\linewidth]{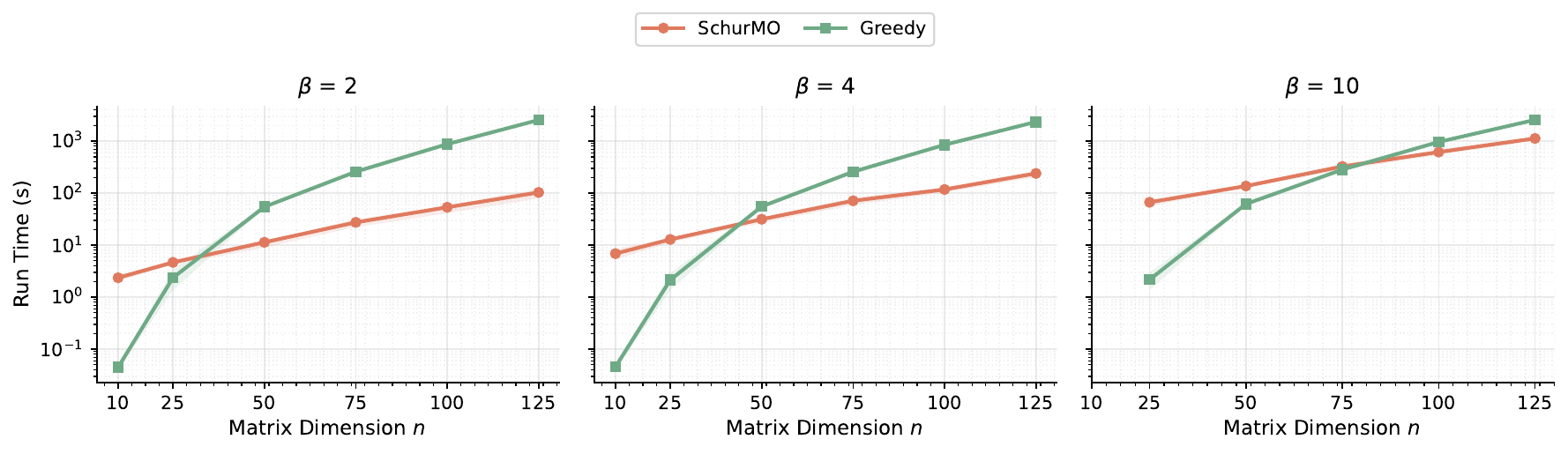}
  \caption{Run time (in seconds, total over 10 restarts) versus dimension $n$  for SchurMO and Greedy given the true bandwidth $\beta = 2, 4, 10$. Noise-free, 50 matrices per $n$, mean and IQR.}
  \label{fig:banded_runtime}
\end{figure}

\paragraph{Evaluation}
We report both the motif score and the \textit{bandwidth recovery rate}, defined as the fraction of trials in which the \texttt{BandSearch} strategy correctly identifies the ground truth bandwidth.
With the true bandwidth given, SchurMO matches or outperforms Greedy and the naive decomposition at every $n$ and noise level, and is faster than Greedy for large $n$ (Figures~\ref{fig:banded-fixed} and~\ref{fig:banded_runtime}).

\begin{figure}[H]
  \centering
  \includegraphics[width=1\linewidth]{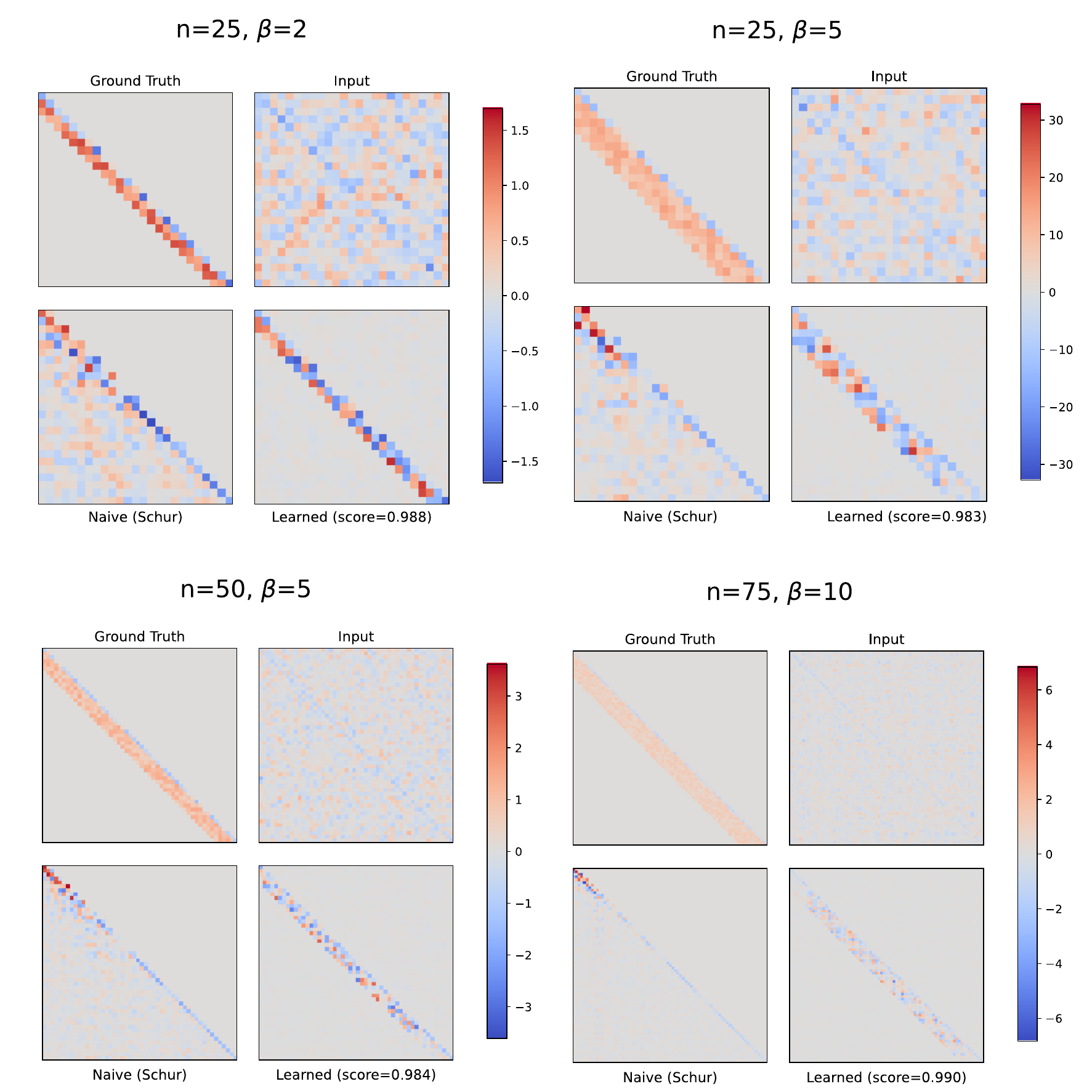}
  \caption{\textbf{Additional examples of the banded motif.} \textit{Right.} Examples of banded SchurMO finding solutions with identified bandwidth $\beta^*\ < \beta_{true}$. }
  \label{fig:banded_examples}
\end{figure}

\begin{remark}
    For larger ground-truth bandwidth \texttt{BandSearch} will frequently return
    $\beta^* < \beta_\mathrm{true}$ (Figure \ref{fig:banded_examples}).
    This does not reflect a failure of the algorithm.
    Our ground truth generation procedure does not preclude the existence of Schur-forms with smaller bandwidth.
    The matrices generated with larger bands tend to admit tighter banded Schur forms in a different orthogonal basis.
\end{remark}

\begin{figure}[H]
  \centering
  \includegraphics[width=1\linewidth]{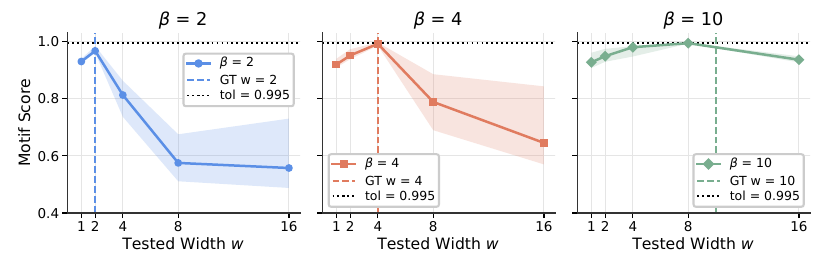}
  \caption{Motif Score versus tested bandwidth $w$  in \texttt{BandSearch}, median and IQR. Dashed: ground-truth width; dotted: success threshold $0.995$.}
  \label{fig:banded_width_search_supp}
\end{figure}

\subsection{Modular Motif Recovery}
\label{sec:numerics-modular}

\paragraph{Ground truth generation.}

A ground truth modular matrix $T_{\mathrm{true}} \in \R^{n \times n}$ is block diagonal with $K$ quasi-lower triangular blocks.
Within each modular block, the distribution of the real $1\times 1$ and complex $2 \times 2$ along the diagonal are handled as in the chain case.
The $2 \times 2$ blocks take the form $\begin{bmatrix}
    a & - b \\ b & a
\end{bmatrix}$ with $a,b \sim \mathcal{N}(0,1)$ independently.
All remaining non-zero entries are drawn independently from $\mathcal{N}(0,1)$.
The observed matrix is $A=Q T_{\mathrm{true}} Q^\top + E$, where $Q$ is generated as in the chain case and $E_{i,j}\overset{i.i.d.}{\sim}\mathcal{N}(0, \sigma^2)$.

\begin{figure}[H]
  \centering
  \includegraphics[width=.72\linewidth]{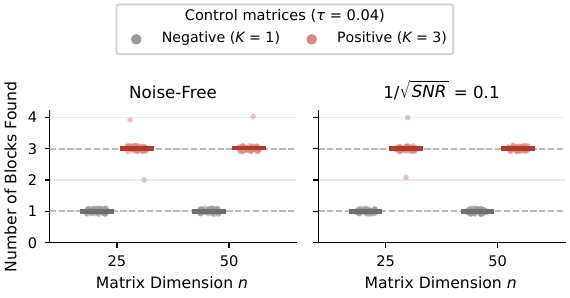}
  \caption{Negative Controls: number of blocks \texttt{Blockify} ($\tau = 0.04$) recovered from one-block matrices ($K = 1$, grey) and three-block matrices ($K = 3$, red), noise-free (left) and at $1/\sqrt{\mathrm{SNR}} = 0.1$ (right). Bars: mean, dashed: true number of blocks. 50 matrices per condition.}
  \label{fig:modular_controls}
\end{figure}

\begin{figure}[H]
  \centering
  \includegraphics[width=\linewidth]{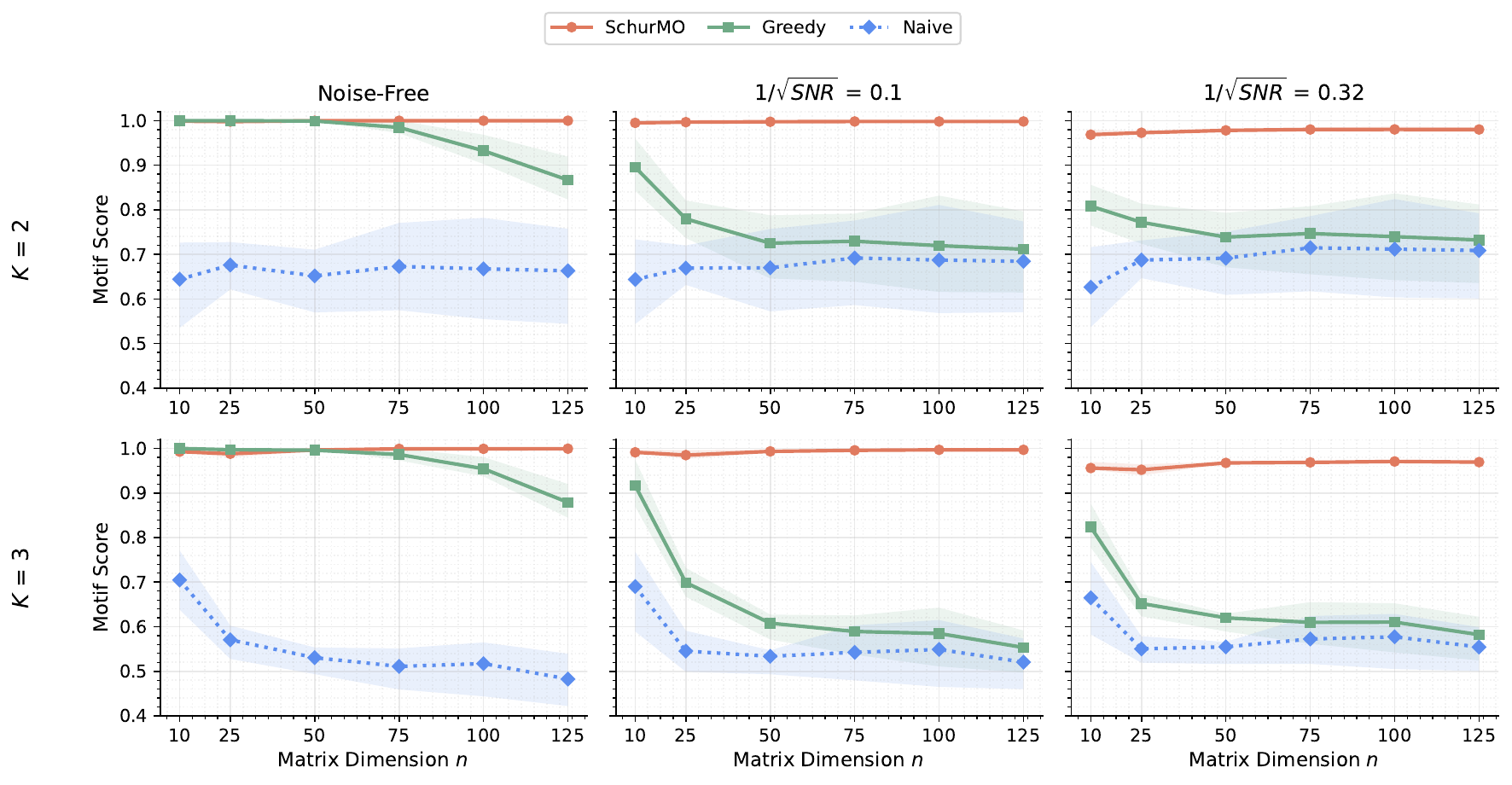}\par\medskip
  \includegraphics[width=.8\linewidth]{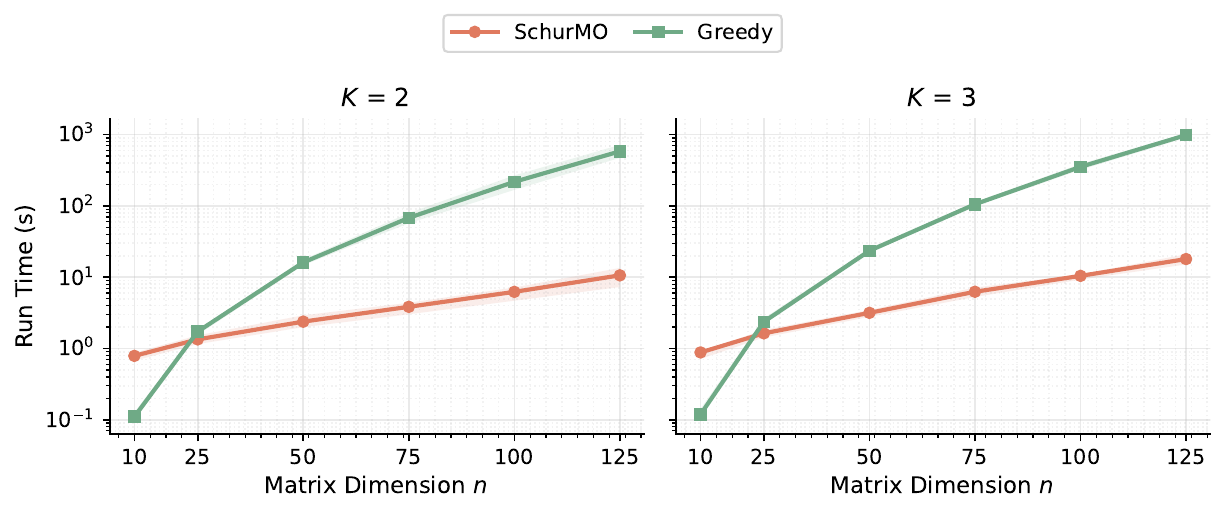}
  \caption{\textbf{Modular scaling and noise, true blocks given.} Top: motif score versus dimension $n$ for $K = 2$ and $3$ blocks (rows) at $1/\sqrt{\mathrm{SNR}} = 0$, $0.1$ and $0.32$ (columns). Bottom: run time (in seconds, total over 10 restarts, noise-free). SchurMO and Greedy given the block sizes. 50 matrices per $n$, mean and IQR.}
  \label{fig:modular-fixed}
\end{figure}

\begin{figure}[H]
  \centering
  \includegraphics[width=1\linewidth]{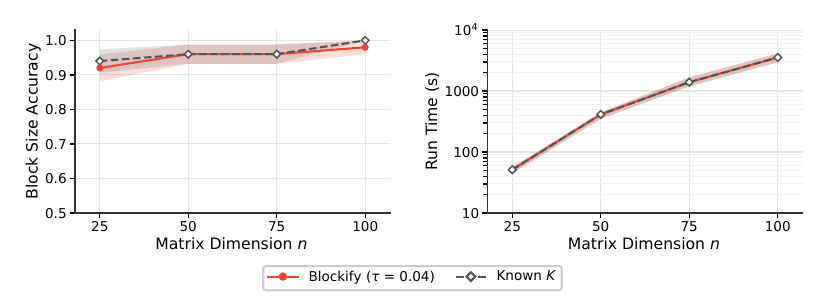}
  \caption{\textbf{\texttt{Blockify} scaling.} Block size accuracy (left, mean $\pm$ SEM) and run time (right, in seconds, median and IQR) versus dimension $n$ for \texttt{Blockify} ($\tau = 0.04$) and the same split tree cut at the true number of blocks (known $K$). $K = 3$, $1/\sqrt{\mathrm{SNR}} = 0.1$, 50 matrices per $n$.}
  \label{fig:modular-scaling}
\end{figure}

\paragraph{Experimental protocol.}
We apply the modular pipeline (Appendix \ref{sec:modular}).
The hyperparameters used in each experiment are specified in Table \ref{tab:modular-params}.
With the true blocks given, SchurMO is compared with Greedy and the naive decomposition (Figure~\ref{fig:modular-fixed}). Otherwise, \texttt{Blockify} finds the number and sizes of the blocks (Figure~\ref{fig:modular-scaling}). As a negative control, \texttt{Blockify} never split a one-block matrix ($K = 1$) at any tested noise level ($1/\sqrt{\mathrm{SNR}} \le 0.45$) (Figure~\ref{fig:modular_controls}).

\begin{table}[H]
    \centering
    \small
    \begin{tabular}{ll}
    \toprule
    \textbf{Parameter} & \textbf{Value} \\
    \midrule
    \multicolumn{2}{l}{\textit{Scaling and noise experiments (true blocks given)}} \\
    Matrix sizes $n$ & $\{10,\; 25,\; 50,\; 75,\; 100,\; 125\}$ \\
    Ground-truth number of blocks $K$ & $\{2,\; 3\}$ \\
    Noise levels $1/\sqrt{\mathrm{SNR}}$ & $\{0,\; 0.01,\; 0.032,\; 0.1,\; 0.22,\; 0.32,\; 0.45\}$ \\
    Matrices per $(n,\;K,\;\text{noise})$ & $50$ \\
    Restarts per matrix & $10$ \\
    \midrule
    \multicolumn{2}{l}{\textit{Noise robustness experiments (\texttt{Blockify})}} \\
    Matrix sizes $n$ & $\{25,\; 50\}$ \\
    Ground-truth number of blocks $K$ & $\{1,\; 2,\; 3,\; 4\}$ ($K = 1$: negative control) \\
    Noise levels $1/\sqrt{\mathrm{SNR}}$ & 13 levels in $[0,\; 0.45]$ \\
    Matrices per $(n,\;K,\;\text{noise})$ & $50$ \\
    \midrule
    \multicolumn{2}{l}{\textit{Scaling experiments (\texttt{Blockify})}} \\
    Matrix sizes $n$ & $\{25,\; 50,\; 75,\; 100\}$ \\
    Ground-truth number of blocks $K$ & $3$ \\
    Noise level $1/\sqrt{\mathrm{SNR}}$ & $0.1$ \\
    Matrices per $n$ & $50$ \\
    \midrule
    \multicolumn{2}{l}{\textit{All experiments}} \\
    Optimizer & Riemannian CG \\
    Max iterations per restart & $50{,}000$ \\
    Gradient norm stopping threshold & $10^{-8}$ \\
    Restarts per split point (\texttt{Blockify}) & $20$ \\
    Minimum block size (\texttt{Blockify}) & $5$ \\
    Maximum split depth (\texttt{Blockify}) & $10$ \\
    Off-block tolerance $\tau$ (size-normalised; \texttt{Blockify}) & $0.04$ \\
    $\lambda$ & 1.0 \\
    \bottomrule
    \end{tabular}
    \caption{Hyperparameters for modular motif experiments.}
    \label{tab:modular-params}
\end{table}

\begin{figure}[H]
  \centering
  \includegraphics[width=1\linewidth]{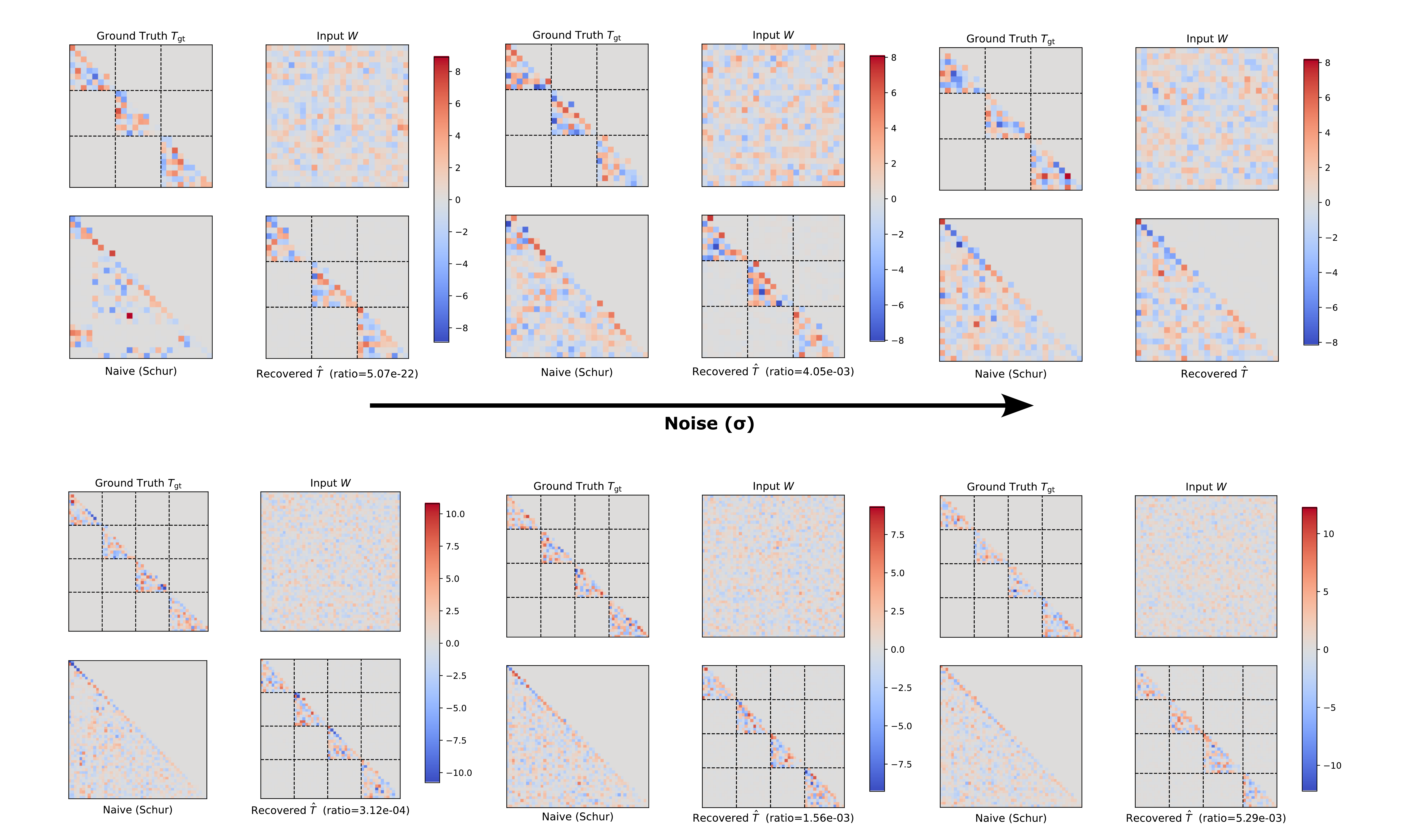}
   \caption{\textbf{Additional modular motif examples.} Top: Modular examples for matrices of $n=25$ with $K=3$ blocks, shown across increasing noise levels $\sigma$. \textit{Right.} At high noise levels SchurMO does not recover the modular structure. Bottom: As above but for $n=50$ and $K=4$.}
  \label{fig:modular_examples}
\end{figure}

\vspace{-2em}
\subsection{Sensitivity to $\lambda$}
\label{sec:numerics-lambda}
\begin{figure}[H]
  \centering
  \includegraphics[width=\linewidth]{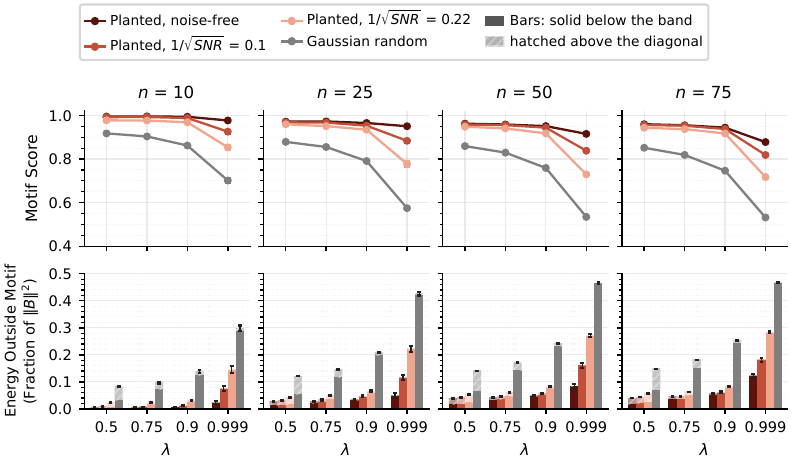}
  \caption{Chain motif score (top) and energy outside the motif (bottom, fraction of $\|B\|^2$, solid: below the band, hatched: above the diagonal) versus $\lambda$, for matrices with an embedded chain (noise-free, $1/\sqrt{\mathrm{SNR}} = 0.1$ and $0.22$) and i.i.d.\ Gaussian matrices. 25 matrices per point, mean $\pm$ SEM.}
  \label{fig:lambda-chain}
\end{figure}

We performed negative controls by applying chain SchurMO to random Gaussian matrices with no predefined Schur structure, for $\lambda \in \{0.5,\; 0.75,\; 0.9,\; 0.999\}$. At every $\lambda$ and $n$, matrices containing the ground-truth motif score higher than random matrices, and increasing $\lambda$ decreases false positives with only a modest decrease in performance for true chains (Figure~\ref{fig:lambda-chain}).

\newpage

%% file: sections/A6-RNN.tex
\newpage 
\section{RNN Experiments} \label{sec:app-rnn}

This appendix provides full experimental details for the RNN experiments carried out in Section \ref{rnn-results}.

\textit{Software.} As in Appendix~\ref{sec:numerics} with the addition of \texttt{PyTorch} \cite{paszke2019pytorchimperativestylehighperformance} for the implementation of the recurrent neural networks. For tracking, optimizing and visualizing experiments, we leveraged \texttt{Weights and Biases} \cite{wandb}.

\textit{Hardware.} 

All RNN simulations were run on two Intel Xeon Gold 6248 processors (20 cores each, 2.5\,GHz) and 192\,GB of RAM.

\textit{Execution Time and Memory.} RNN training required in total roughly 300 hours of run time and approximately 2 GB of memory.

\subsection{Implementation of RNNs}

We trained discrete-time single-layer RNNs modeled as,
\[
  \mathbf{h}_{t+1} = (1-\alpha)\,\mathbf{h}_t + \alpha\,\phi\bigl(W_\mathrm{rec}\mathbf{h}_t + a\,W_\mathrm{in}x_t\bigr),
  \qquad \mathbf{h}_0 = 0,
\]
where $W_\mathrm{rec}\in\mathbb{R}^{n\times n}$ are the recurrent weights, $W_\mathrm{in}\in\mathbb{R}^n$ the input weights, $\mathbf{h}_t\in\mathbb{R}^n$ the hidden state, $x_t\in\mathbb{R}$ the input signal, $a>0$ a learnable input gain, $\alpha\in(0,1)$ a learnable leak rate (parametrised as $\alpha=\sigma(\theta)$), and $\phi=\tanh$.
The readout is $\mathbf{y}_t = W_\mathrm{out}\mathbf{h}_t$ with $W_\mathrm{out}\in\mathbb{R}^{n\times n}$.

Note that in the continuous-time limit, the discrete-time RNN above is equivalent to:
\[
  \tau\,\frac{d\mathbf{h(t)}}{d t} = -\mathbf{h(t)} + \phi\bigl(W_\mathrm{rec}\mathbf{h(t)} + a\,W_\mathrm{in}x(t)\bigr),
\]

where $\tau = 1/\alpha$ is a time constant. With the change of variables $\tilde{\mathbf{h}} = W_\mathrm{rec}\mathbf{h} + a\,W_\mathrm{in}x$ this becomes
\[
  \tau\,\frac{d\tilde{\mathbf{h}}}{dt} = -\tilde{\mathbf{h}} + W_\mathrm{rec}\,\phi(\tilde{\mathbf{h}})
  + a\,W_\mathrm{in}\Bigl(x + \tau\frac{dx}{dt}\Bigr),
\]

Thus the discrete-time RNN used here can be mapped to a continuous-time dynamical system with timescale controlled by $\alpha$.

\begin{figure}[H]
  \centering
  \includegraphics[width=.5\linewidth]{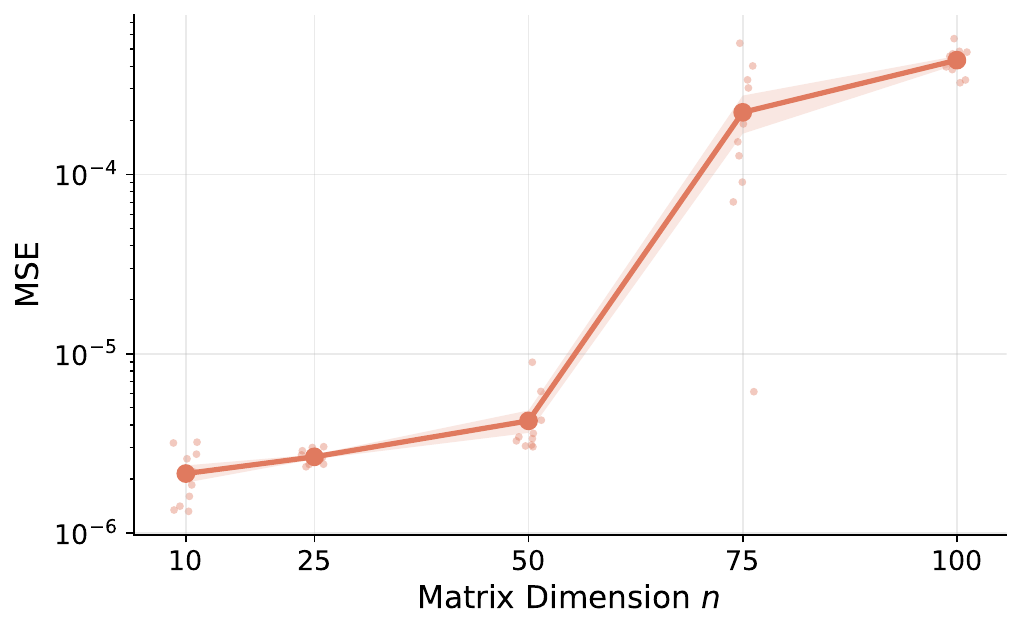}
  \label{fig:rnn-supps}
  \caption{Mean squared error versus tanh network size $n$ (Mean $\pm$ SEM).}
\end{figure}

\textbf{Task.} The network was trained to reproduce a sequence of pulses from a single Gaussian input pulse. To produce sequential outputs the input pulse must be relayed through $n$
output units, one time step per unit,
\[
  y_{t,k} = x_{t-k+1}, \qquad k = 1,\dots,n
\]\\
Every output unit thus receives an exact, equally large copy of the input pulse. 
To obtain input-output pairs for training the network, we generated as Gaussian pulse inputs $x(t) =  a\exp\left(-\frac{(t-c)^2}{2w^2}\right)$, with amplitude $A\sim\mathcal{U}(0.1,0.5)$, width $w\sim\mathcal{U}(0.1,0.3)$ and onset $c\sim\mathcal{U}(-L/3,-L/5)$ relative to the centre of the window, where $L$ is the sequence length and the shortest window in which the last unit still peaks. Since $w<0.5$, the input is effectively a single-time-step impulse, so successive output pulses do not overlap and the task stays $n$-dimensional.\\\\
\textbf{Rotated readout.} To obscure the functionally "natural" basis, we fix the readout layer $W_{out}$ to a random orthogonal matrix drawn from the QR decomposition of an i.i.d. Gaussian matrix and the input weights to $W_\mathrm{in}=Q\mathbf{e}_1$, so that an input drives the first output unit. Only $W_\mathrm{rec}$, $\alpha$ and $a$ were trained. A solution of the task therefore has the form $W_\mathrm{rec}\approx QTQ^\top$, a chain that cannot be read off the weights directly.\\\\
\textbf{Loss.} We minimised the mean-squared error over all time steps and output units,
\[
  \mathcal{L} = \frac{1}{Ln}\sum_{t,k} (y_{t,k}-\hat y_{t,k})^2
  .
\]\\\\
\textbf{Training and evaluation.} $W_\mathrm{rec}$ was initialised as $(W_\mathrm{rec})_{ij}\sim\mathcal{N}(0,\,0.1^2/n)$, with $\alpha_0=0.9$ and $a_0=1$. We trained with Adam (batch size 16, learning rate $10^{-2}$ annealed to $10^{-4}$ with a cosine scheduler) for 2000 epochs on a fixed set of 500 training sequences generated as mentioned above. We trained [N] networks per $n\in\{10,25,50,75,100\}$ (Table~\ref{tab:rnn_hyp1}).
Fit quality is reported as the MSE on test samples relative to the MSE of predicting zero (Figure~\ref{fig:rnn-supps}).
After training, we recovered a Schur form $T^*$ of $W_\mathrm{rec}$ with chain SchurMO, using the parameters of Table~\ref{tab:chain_hyp}, and compared it to the naive real Schur form and to the greedy reordering baseline. Recovery was measured as the motif score between each Schur form and the reference chain.

\begin{table}[h]
    \centering
    \small
    \begin{tabular}{ll}
    \toprule
    \textbf{Parameter} & \textbf{Value} \\
    \midrule
    \multicolumn{2}{l}{\textit{All experiments}} \\
    Epochs & 2000\\
    Batch size & 16 \\
    Optimizer & Adam \\
    Learning scheduler & Cosine\\
    Starting learning rate & 0.01 \\
    Final learning rate $\eta_\mathrm{min}$ & $10^{-4}$ \\
    Training samples & 500 \\
    Loss & MSE \\
    \midrule
    \multicolumn{2}{l}{\textit{Model}} \\
    Activation $\phi$ & $\tanh$ \\
    Initialisation of $W_\mathrm{rec}$ & $\mathcal{N}(0,\,0.01/n)$ \\
    Initial leak rate $\alpha_0$ & 0.9 \\
    Initial input gain $a_0$ & 1 \\
    \midrule
    \multicolumn{2}{l}{\textit{Task}} \\
    Input pulse width $w$ & $\mathcal{U}(0.1,\,0.3)$ \\
    Input pulse amplitude $A$ & $\mathcal{U}(0.1,\,0.5)$ \\
    Input pulse onset $c$ & $\mathcal{U}(-L/3,\,-L/5)$ \\
    Sequence length $L$ & $\{51, 51, 71, 105, 141\}$ \\
    \midrule
    \multicolumn{2}{l}{\textit{Scaling experiments}} \\
    Network size $n$ & $\{10, 25, 50, 75, 100\}$ \\
    Networks per size & 10 \\
    \bottomrule
    \end{tabular}
    \caption{Hyperparameters for all RNN experiments. Sequence lengths are listed in the same order as the network sizes.}
    \label{tab:rnn_hyp1}
\end{table}

\newpage

%% file: sections/A7-connectomics.tex
\section{Connectomics Application: Experimental Details}
\label{sec:connectomics-appendix}

This appendix provides experimental details for the Drosophila EPG connectomics result reported in Section~\ref{sec:connectomics} of the main text.

\paragraph{Data.}
The EPG neuron connectivity matrix is constructed from the FlyEM Hemibrain dataset \cite{scheffer2020connectome}.
We extract the $46 \times 46$ submatrix of synaptic weights among EPG neurons, which we refer to as $B_\mathrm{true}$.\footnote{Dataset from Zenodo: \url{https://doi.org/10.5281/zenodo.16618353} (CC BY 4.0).}
The ground-truth ordering of neuron indices is taken from \cite{beiran2025prediction}, where neurons were sorted by their anatomical angular position in the ellipsoid body ring.

\paragraph{Input.}
We permute the entries of $B_\mathrm{true}$ via a randomly generated permutation matrix $P$
$$
  A = P\, B_\mathrm{true}\, P^\top.
$$
The goal is to recover $B_\mathrm{true}$ from $A$ without knowledge of $P$.
We optimize the following objective over $Q \in SO(46)$ using Riemannian conjugate gradient descent.

\paragraph{Optimization.}
We minimize
$$
  \mathcal{L}(Q)
  = \|M_{\mathrm{band}} \odot (Q^\top A Q)\|_F^2
  + \lambda_{\mathrm{neg}} \|\min(Q^\top A Q,\; 0)\|_F^2
  + \lambda_{\mathrm{sparse}} \|Q\|_1
$$
over $Q \in SO(n)$ via Riemannian conjugate gradient descent.
The motif mask is
$$
  (M_{\mathrm{band}})_{ij} = \begin{cases} 1 & \text{if } \min(|i - j|,\; n - |i - j|) > \beta, \\ 0 & \text{otherwise,} \end{cases}
$$
with $\beta = 4$.
The circular distance accounts for the ring topology of the EPG circuit.
We use $\beta = 4$ since the ground-truth bandwidth is known; without this, $\beta$ could be estimated from the average degree of the graph or searched via \texttt{BandSearch} (Appendix~\ref{sec:band_search}).
The negativity penalty reflects the fact that EPG-to-EPG synapses are excitatory.
The sparsity term on $Q$ encourages convergence toward a near-permutation matrix.
\paragraph{Permutation reconstruction.}
Given $Q^*$, we extract $P_Q \approx Q^*$ greedily.
Initialize $\mathcal{I} = \mathcal{J} = \{1, \ldots, n\}$ and $P_Q = \mathbf{0}^{n \times n}$.
Repeat until $\mathcal{I} = \emptyset$:
\begin{enumerate}
  \item $(i^*, j^*) \in \operatorname*{arg\,max}_{(i,j)\,\in\,\mathcal{I} \times \mathcal{J}} |Q^*_{ij}|$
  \item $(P_Q)_{i^*,j^*} \gets 1$;\quad $\mathcal{I} \gets \mathcal{I} \setminus \{i^*\}$;\quad $\mathcal{J} \gets \mathcal{J} \setminus \{j^*\}$
\end{enumerate}
This terminates in $n$ steps with $P_Q \in \Pi_n$. The recovered matrix is $\hat{B} = P_Q^\top A P_Q$.

\paragraph{Experimental protocol.}
We run 50 independent restarts, each initialized at a random $Q \in SO(n)$ drawn from the Haar measure, and retain the restart with the lowest off-band loss on the recovered $\hat{B}$.
Full hyperparameters are given in Table~\ref{tab:connectomics-hyp}.

\begin{table}[h]
  \centering
  \small
  \begin{tabular}{ll}
  \toprule
  \textbf{Parameter} & \textbf{Value} \\
  \midrule
  Matrix size $n$ & $46$ \\
  Bandwidth $\beta$ & $4$ \\
  Negativity weight $\lambda_{\mathrm{neg}}$ & $0.25$ \\
  Sparsity weight $\lambda_{\mathrm{sparse}}$ & $0.75$ \\
  Optimizer & Riemannian conjugate gradient \\
  Max iterations per restart & $25{,}000$ \\
  Gradient norm stopping threshold & $10^{-8}$ \\
  Number of restarts & $50$ \\
  \bottomrule
  \end{tabular}
  \caption{Hyperparameters for the Drosophila EPG connectomics experiment.}
  \label{tab:connectomics-hyp}
\end{table}

\paragraph{Connection to QAP.}
Restricting to $P \in \Pi_n$ gives
$$\min_{P \in \Pi_n} \|M_{\mathrm{band}} \odot (P^\top A P)\|_F^2,$$
which is an instance of the Quadratic Assignment Problem.
The optimization over $SO(n)$ is therefore a Riemannian relaxation of QAP, with greedy rounding recovering an exact combinatorial solution.

%% file: sections/A5-Complexity_of_Schur_Ordering.tex
\section{On the Complexity of the Schur Ordering Problem}
\label{sec:appendix-NPhard} 

\emph{Convention:} 
As in Appendix~\ref{sec:appendix-invariances}, here we follow the upper-triangular convention for $T$ to improve the readability of the proof. 

For $M \in \R^{n \times n}_{\geq 0}$, we consider the cost function $\mathcal{L}_M: \R^{n \times n} \rightarrow \R^+_0$ defined by 
$$
\mathcal{L}_M(B) = \| M \odot B \|_F^2 = \sum_{i,j} (M_{i,j} B_{i,j})^2. 
$$
We formulate the Schur ordering problem as follows. 

\paragraph{The Schur Ordering Problem (SOP).} 
Suppose $A \in \R^{n \times n}$ has $n$ distinct and real eigenvalues. 
Let $\mathcal{T}_A$ denote the set of \textit{real Schur forms} of $A$, meaning the set of upper-triangular matrices orthogonally similar to $A$.
The goal is to find 
$$
T^* \in \am_{T \in \mathcal{T}_A} \mathcal{L}_M(T).
$$

Note that we restrict SOP to distinct real eigenvalues: both repeated and complex eigenvalues introduce a continuous degree of freedom in $\mathcal{T}(A)$ (Appendix~\ref{sec:appendix-invariances}), so optimization over $\mathcal{T}(A)$ is no longer purely combinatorial. 
\vspace{1em}
\begin{conjecture}
\label{con:sop_in_NP}
    The Schur ordering problem is NP-hard. 
\end{conjecture}

In the remainder of this appendix, we provide evidence for Conjecture~\ref{con:sop_in_NP} by reducing the Minimum Bisection Problem (MBP) to SOP at the level of the leading-order term of a perturbative expansion of the SOP objective. 
A full reduction requires an explicit $\eps=\mathrm{poly}(n)^{-1}$
under which higher-order terms cannot reverse the leading-order ordering. 
Establishing such a bound is open.

\paragraph{SOP as Optimization over the Permutation Group.}

For $A \in \R^{n \times n}$ with real and distinct eigenvalues, 
recall that: 
\begin{enumerate}
    \item[(1)]
    The eigenvalues of $A$ appear down the diagonal of all of its Schur forms.
    \item[(2)]
    There exists a Schur form for every possible ordering of the eigenvalues of $A$.
    \item[(3)]
    If $T$ and $T'$ are two Schur forms of $A$ with the same diagonal ordering, then 
    $$T = QT'Q^\top,$$
    where $Q$ is diagonal with $Q_{i,i} \in \{ \pm 1\}$ (Theorem~\ref{thm:schur_invar}).
\end{enumerate}
Note that from (3) it follows that $\mathcal{L}_M(T) = \mathcal{L}_M(T')$ whenever $T$ and $T'$ are Schur forms of $A$ with the same diagonal ordering. 
Label the eigenvalues of $A$ as $\lambda_1, \dots \lambda_n$.
For each permutation $\pi \in S_n$, where $S_n$ denotes the permutation group on $n$ elements, let $T_\pi$ denote any Schur form of $A$ with diagonal $(\lambda_{\pi(1)}, \dots, \lambda_{\pi(n)})$. 
We call $T_\pi$ a \textit{$\pi$-representative Schur form} and the corresponding orthogonal factor $Q_\pi$ in $A = Q_\pi T_\pi {Q_\pi}^\top$ a \textit{$\pi$-representative Schur basis}.
Together, (1)--(3) reduce the SOP objective to 
$$
\min_{\pi \in S_n} \mathcal{L}_M (T_\pi) = \min_{\pi \in S_n} \sum_{i,j} M_{i,j}^2 
(Q_\pi^\top A Q_\pi)_{i,j}^2.$$

\paragraph{The Minimum Bisection Problem (MBP).}
The minimum bisection problem is as follows. 
Let $G = (V,E)$ be a graph with vertex set 
$V = \{1, 2, \dots, n=2m\}$
for some $m \geq 1$.
The goal is to find a partition of $V = V_1 \sqcup V_2$
\footnote{We use $\sqcup$ to denote a disjoint union.}
satisfying $|V_1| = |V_2| = m$ such that the number of edges between $V_1$ and $V_2$ is minimized. 
The problem is NP-hard \cite{garey1974some}.

\paragraph{The Perturbative Schur Expansion}

\begin{definition}
    Let $G = (V, E)$ be a graph with vertex set $V = \{1, \dots, n\}$.
    We define the \textit{skew-Symmetric Adjacency Matrix} of $G$ to be the matrix $S_G \in \R^{n \times n}$ with  
    $$
    (S_G)_{ij} = 
    \begin{cases}
        1 & \text{if } i<j \text{ and } ij \in E \\ 
        -1 & \text{if } j<i \text{ and } ij \in E \\ 
        0 & \text{otherwise}.
    \end{cases}
    $$
    We write $S_G$ if $G$ is clear from context.
\end{definition}

\begin{definition}
    Let $G = (V, E)$ be a graph with vertex set $V = \{1, \dots, n\}$, and let $\Delta:=\diag(1,\dots,n)$. 
    For $\eps \in \R$, define
    $$
    A_G(\eps) := \Delta + \eps S_G.
    $$
    We write $A(\eps)$ if $G$ is clear from context.
\end{definition}

A function 
$A: \R \rightarrow \R^{n \times n}$
is \textit{real-analytic} at $0$
if and only if there exists some $r > 0$  and matrices $A^{(k)} \in \R^{n \times n}$
such that $|\eps| < r$ implies that,
$A(\eps) = \sum_{k=0}^\infty A^{(k)}\eps^k$ 
with convergence in any matrix norm (equivalently, entrywise), and unique coefficients $A^{(k)}$.
Clearly, $A_G(\eps)$ is real-analytic for any graph $G$.

The following is a standard result in perturbation theory; see Kato~\cite[Ch.~II]{Kato} and Baumgärtel~\cite{baumgartel1984analytic} for general treatments.
For a self-contained proof of the simple real-parameter case via the implicit function theorem, see notes by Kazdan~\cite{kazdan_eigen}.

\begin{proposition}
    \label{thm:pert_eigs}
    Suppose $A(\eps)$ is a real-analytic matrix function at $0$ and that $A(0)$ has real, simple eigenvalues. 
    Fix any eigenvalue $\lambda$ of $A(0)$ with 
    corresponding unit eigenvector $v$. 
    Then there exists some $r>0$ and real-analytic functions 
    $\lambda: (-r, r) \rightarrow \R$ and $v: (-r, r) \rightarrow \R^n$ such that for all $|\eps| < r$
    $$
    \lambda(0)= \lambda, \qquad v(0) = v, \qquad v(0)^\top v(\eps) = 1, \qquad A(\eps)v(\eps) = \lambda(\eps)v(\eps).
    $$
\end{proposition}

Proposition \ref{thm:pert_eigs} roughly states that, for a real-analytic matrix function with real, simple spectrum, the associated eigenvalues and (normalized) eigenvectors admit are also real analytic function in the perturbation parameter.  
We show that this analyticity extends to the real Schur decomposition. 

\begin{lemma}
    \label{lem:analytic_schur}
    Suppose $A(\eps)$ is a real-analytic matrix function at $0$ and that $A(0)$ has real, simple eigenvalues $\lambda_1, \dots, \lambda_n$. 
    There then exists $r> 0$ such that for every permutation $\pi \in S_n$, there exists real-analytic matrix-valued functions
    $$
    Q_\pi: (-r,r) \rightarrow O(n), 
    \quad\quad
    T_\pi: (-r,r) \rightarrow \R^{n \times n}
    $$
    such that for all $|\eps| < r$,
    $T_\pi(\eps)$ is a $\pi$-representative Schur form of $A(\eps)$ and 
    $$
    A(\epsilon) = Q_\pi(\eps) T_\pi(\eps)Q_\pi(\eps)^\top.
    $$
\end{lemma}
\begin{proof}
    We proceed by induction. 
    The $n=1$ base case is trivial, so assume the lemma holds for all matrices up to size 
    $(n-1)\times (n-1)$. 
    Fix $\pi \in S_n$ and let $\lambda(\eps) = \lambda_{\pi(1)}(\eps)$ for $A(\eps)$. 
    By Proposition \ref{thm:pert_eigs}, $\lambda(\eps)$, and its corresponding unit eigenvector $v(\eps)$, are real-analytic for sufficiently small $|\eps|$.
    We extend this to a real-analytic orthonormal basis for $\R^n$ via the gram-Schmidt algorithm. 
    Let $b_2, \dots, b_n$ be any $n-1$ vectors such that $(v(0), b_2, \dots, b_n)$ form an orthonormal basis for $\R^n$.
    We define $u_1(\eps), \dots, u_n(\eps)$ according to 
    \begin{align*}
        u_1(\eps)  &= \frac{v(\eps)}{\| v(\eps)\|_2},  \\ 
        u_k(\eps) &= 
        \frac
        {b_k - \sum_{i=1}^{k-1}( b_k^\top u_i (\eps))u_i(\eps)}
        {\| b_k - \sum_{i=1}^{k-1}( b_k^\top u_i (\eps))u_i(\eps)\|_2}
        && \text{(for $k\geq 2$)},
    \end{align*}
    which are real-analytic for sufficiently small $|\eps|$.
    From this it follows that $U(\eps) = \begin{bmatrix}
    u_1(\eps) \:  \dots \: u_n(\eps)\end{bmatrix} \in O(n)$ 
    for sufficiently small $|\eps|.$
    Since,
    \begin{align*}
        U(\eps)^\top A(\eps) u_1(\eps) &= U(\eps)^\top \lambda(\eps) u_1(\eps) \\ 
                                       &= \lambda(\eps) e_1,
    \end{align*}
    we have that 
    $$
        U(\eps)^\top A(\eps) U(\eps) 
        = 
        \begin{bmatrix}
            \lambda(\eps) & a(\eps) \\ 
            0 & A'(\eps) 
        \end{bmatrix}
    $$
    where $a(\eps):  \R \rightarrow \R^{1 \times n}$ and $A'(\eps): \R \rightarrow \R^{n \times n}$ are real-analytic functions for $|\eps|$ sufficiently small. 
    Moreover, the eigenvalues of $A'(\eps)$ are precisely $\lambda_{\pi(2)}, \dots, \lambda_{\pi(n)}$.
    By the induction hypothesis, there must exist a real-analytic matrix function $Q'(\eps)$ such that $T'(\eps) = Q'(\eps)^\top A'(\eps) Q' (\eps)$ is real-analytic and upper-triangular with diagonal 
    $\mathrm{diag}(T'(\eps)) = (\lambda_{\pi(2)}(\eps),\dots, \lambda_{\pi(n)}(\eps))$. 
    We now set 
    $$
    Q_\pi(\eps) = U(\eps) 
    \begin{bmatrix}
        1 & 0 \\
        0 & Q'(\eps)
    \end{bmatrix},
    $$
    which is the product of real-analytic and orthogonal matrix functions, and therefore itself a real-analytic and orthogonal matrix function.
    Furthermore, setting 
    $$
    T_{\pi}(\eps) = 
    Q_\pi(\eps)^\top A(\eps) Q_\pi(\eps) = 
    \begin{bmatrix}
        \lambda_{\pi(1)}(\eps) & a(\eps) Q'(\eps) \\ 
        0 & T'(\eps)
    \end{bmatrix}
    $$
    concludes the proof by induction.
\end{proof}

\begin{lemma}
    \label{lem:pert_t_entries}
    Let $G=(V,E)$ be a graph with $V=\{1, \dots, n\}$. 
    For $|\eps|$ sufficiently small and every $\pi \in S_n$, there exists a $\pi$-representative Schur form $T_\pi(\eps)$ of $A(\eps)$ satisfying 
    $$
    (T_\pi(\eps))_{i,j} = 
    \begin{cases}
        \pi(i) + \mathcal{O}(\eps^2) 
        & \text{ if } i = j \\ 
        2 \eps S_{\pi(i), \pi(j)} + \mathcal{O}(\eps^2) 
        & \text{ if } i < j
    \end{cases}.
    $$
\end{lemma}
\begin{proof}
    Let $\pi \in S_n$. 
    Label the eigenvalues of $A(0) = \Delta$ according to $\lambda_1 = 1, \dots, \lambda_n=n.$
    We first consider the diagonal entries. 
    
    From Lemma~\ref{lem:analytic_schur}, for sufficiently small $|\eps|$ we can construct real-analytic $T_\pi(\eps)$ satisfying $\left(T_\pi (\eps) \right)_{i,i} = \lambda_{\pi(i)}(\eps)$.
    By Proposition \ref{thm:pert_eigs}, $\lambda_{\pi(i)}(\eps)$ admits a perturbative series expansion 
    $\lambda_{\pi(i)} = \sum_{k=0}^\infty \lambda_{\pi(i)}^{(k)}\eps^k$.
    Furthermore, since every matrix has the same eigenvalues as its transpose, and because 
     $A(\eps)^\top = \Delta - \eps S = A(-\eps)$, 
     we have that $\lambda_{\pi(i)}(-\eps) = \lambda_{\pi(i)}(\eps)$. 
     That is, $\lambda_{\pi(i)}(\eps)$ is an even function, and therefore $\lambda_{\pi(i)}^{(1)}=0$.
     Since $A(0) = \Delta$, we have $\lambda_{\pi(i)}^{(0)}=\pi(i)$, giving $(T_{\pi}(\eps))_{i,i}=\pi(i) + \mathcal{O}(\eps^2)$ as claimed.

     We now consider the off-diagonal entries. 
     By Lemma~\ref{lem:analytic_schur}, $Q_\pi(\eps)$ is real-analytic and therefore admits an expansion $Q_\pi(\eps) = Q_0 + \eps Q_1 + \mathcal{O}(\eps^2)$.
     Without loss of generality (by the sign freedom in Theorem~\ref{thm:schur_invar}), we may take 
     $Q_\pi(0) = Q_0 = P_\pi$, where $P_\pi$ is the permutation matrix corresponding to $\pi$. 
     From the orthogonality constraint, $Q_\pi(\eps)^\top Q_\pi(\eps) = I$ and matching the $\eps^1$ coefficient gives 
     $P_\pi^\top Q_1 + Q_1^\top P_\pi=0$; that is, $P_\pi^\top Q_1 \in \mathrm{Skew}(n)$.
     We then express the expansion of $Q_\pi (\eps)$ as 
     $$
     Q_\pi (\eps) = P_\pi (I + \eps R) + \mathcal{O}(\eps^2), 
     $$
     where $R = P_\pi^\top Q_1 \in \mathrm{Skew(n)}$.
     The following then holds
    \begin{align*}
        T_\pi(\eps) 
        &= Q_\pi(\eps)^\top A(\eps) Q_\pi(\eps)\\
        &= \left[P_\pi(I + \eps R)\right]^\top\aep  \left[ P_\pi(I + \eps R)\right] + \mathcal{O}(\eps^2)\\
        &= (I - \eps R) P_\pi^\top (\Delta + \eps S) P_\pi(I + \eps R) + \mathcal{O}(\eps^2)\\ 
        &= (I - \eps R) (\Delta_\pi + \eps P_\pi^\top S P_\pi)(I + \eps R) + \mathcal{O}(\eps^2) 
        && \text{\textit{($\Delta_\pi := P_\pi^\top \Delta P_\pi$)}}\\ 
        &= \Delta_\pi + \eps  \underbrace{(P_\pi^\top S P_\pi + \Delta_\pi R - R\Delta_\pi)}_{T^{(1)}_\pi} + \mathcal{O}(\eps^2).
    \end{align*}
    Since $T_\pi(\eps)$ is upper-triangular, so too is $T_\pi^{(1)}$.
    Thus for $i < j$, we have 
    \begin{align*}
        0 = (T_\pi^{(1)})_{j,i} 
        &= S_{\pi(j), \pi(i)} + \pi(j)R_{j,i} - \pi(i)R_{j,i} \\
        &= S_{\pi(j), \pi(i)} + (\pi(j) - \pi(i))R_{j,i} \\
        &\Rightarrow  
        R_{j,i} = \frac{S_{\pi(j), \pi(i)}}{\pi(i)-\pi(j)}. 
    \end{align*}
    Since $S, R \in \mathrm{Skew}(n)$, we also have 
    \begin{align*}
        (T_\pi^{(1)})_{i,j} 
        &= 
        S_{\pi(i), \pi(j)}  + 
        (\pi(i) - \pi(j))R_{i,j} \\ 
        &= S_{\pi(i), \pi(j)} + (\pi(i) - \pi(j))(-R_{j,i}) \\
        &= S_{\pi(i), \pi(j)} + (\pi(i) - \pi(j))\left(\frac{-S_{\pi(j), \pi(i)}}{\pi(i)-\pi(j)}\right) \\ 
        &= S_{\pi(i), \pi(j)} + S_{\pi(i), \pi(j)}
    \end{align*}
    and so $(\tpe)_{i,j} = 2\eps S_{\pi(i), \pi(j)} + \mathcal{O}(\eps^2)$ as claimed.
\end{proof}

\paragraph{Leading-order reduction to Minimum Bisection.}

\begin{proposition}
    \label{prop:leading-order-reduction}
    For any instance of MBP, the MBP objective can be encoded exactly as the leading nonzero term in the perturbative expansion of the objective of a corresponding SOP instance.
\end{proposition}

\begin{proof}
    Let $G=(V,E)$ be a graph with vertex set $V=\{1,2,\dots,n=2m\}$ for some $m\geq 1$. 
    Let $S=S_G$ denote the skew-symmetric adjacency matrix of $G$ and let $A(\eps)=\Delta+\eps S$, where $\Delta=\diag(1,\dots,n)$.

    Let $M\in\R_{\geq 0}^{n\times n}$ be given by
    $$
    M=
    \begin{bmatrix}
        \mathbf{0}_m & \mathbf{J}_m \\
        \mathbf{0}_m & \mathbf{0}_m
    \end{bmatrix},
    $$
    where $\mathbf{0}_m\in\R^{m\times m}$ is the zero matrix and $\mathbf{J}_m\in\R^{m\times m}$ is the all-ones matrix.

    By Lemma~\ref{lem:pert_t_entries}, for any $\pi\in S_n$ and sufficiently small $\eps>0$,
    $$
    \mathcal{L}_M(T_\pi(\eps))
    =
    4\eps^2
    \sum_{i<j} M_{i,j} S_{\pi(i),\pi(j)}^2
    +
    \mathcal{O}(\eps^3).
    $$

    Consider now the partition
    $$
    V=V_1\sqcup V_2
    =
    \{\pi(1),\dots,\pi(m)\}
    \sqcup
    \{\pi(m+1),\dots,\pi(2m)\}.
    $$
    The quantity
    $$
    \Phi(\pi)
    =
    \sum_{i<j} M_{i,j}S_{\pi(i),\pi(j)}^2
    $$
    counts the number of edges between $V_1$ and $V_2$. 
    This follows because $S_{\pi(i),\pi(j)}^2$ is simply the indicator function for the edge $\pi(i)\pi(j)\in E$, and $M$ restricts the sum to pairs with one index in the first block and one index in the second block.

    Therefore, the leading nonzero term of $\mathcal{L}_M(T_\pi(\eps))$ is precisely $4\eps^2$ times the minimum-bisection objective associated with the partition induced by $\pi$.
\end{proof}

\paragraph{Open problem.} 
Together with Proposition~\ref{prop:leading-order-reduction}, the following would imply Conjecture~\ref{con:sop_in_NP}.

\begin{conjecture}
\label{conj:eps-bound}
There exists $\eps_0(n) = 1/\mathrm{poly}(n)$ such that for every graph $G$ on $n$ vertices and every $\pi_1, \pi_2 \in S_n$ with $\Phi(\pi_1) \neq \Phi(\pi_2)$,
$$
\mathrm{sign}\!\left(\mathcal{L}_M(T_{\pi_1}(\eps)) - \mathcal{L}_M(T_{\pi_2}(\eps))\right)
= \mathrm{sign}\!\left(\Phi(\pi_1) - \Phi(\pi_2)\right)
$$
whenever $0 < \eps < \eps_0(n)$.
\end{conjecture}
This remains open.

%% file: sections/A9-connection_to_low_rank.tex
\section{Non-Generic Motifs and the Connection to Rank $k$ Approximations.}
\label{sec:generic-motifs}

Matrix decompositions provide structured representations of arbitrary matrices.
For example, every matrix admits a singular value decomposition (SVD), just as every square matrix admits a real Schur decomposition or Jordan canonical form.
\footnote{
Here we leave aside matrix factorizations over $\C^{n \times n}$, where the theory in the following sections becomes much cleaner, owing to the simple fact that $\C$, unlike $\R$, is an algebraically closed field.
For an example, see \cite{anZeroPatternsUnitary2010}, which treats the related question of what zero patterns are attainable over unitary similarity transformations.
}
However, imposing additional sparsity conditions beyond those of the canonical representations may introduce constraints that not every matrix satisfies. 
A familiar example is low-rank approximation: while every matrix admits an SVD with diagonal $\Sigma$, matrices generically cannot be represented exactly by a rank $k<n$ matrix, where we would have $\Sigma_{i,i}=0$ for $i > k$.

In this appendix, we show that the loss function used by SchurMO provides a general formulation for sparse matrix approximation, and that rank-$k$ approximation can be shown to be one of its particular instances.
In Section ~\ref{sec:non_gen}, we make precise the sense in which a motif is a hypothesis that almost every matrix fails: chain, banded, and modular motifs are exemplified only by a set of matrices of measure zero.
In section ~\ref{sec:eckart-young}, we demonstrate that the optimal rank-$k$ approximation error of Eckart \& Young \cite{eckartApproximationOneMatrix1936} is recovered by optimizing the same loss function over a different matrix manifold and motif mask.

\subsection{Non-Generic Motifs Under Orthogonal Similarity}
\label{sec:non_gen}

We first introduce some definitions.

\begin{definition}[Class, motif class]
    A \emph{class} is any subset $\mathcal{C} \subseteq \R^{n \times n}$.
    For a motif mask $M$, with $\mathrm{supp}(M)$ the set of entries prescribed to be zero, the \emph{motif class} of $M$ is
    $\mathcal{C}_M = \{ B \in \R^{n \times n} \mid M \odot B = 0 \}$.
\end{definition}

\begin{definition}[Exemplification]
    We say that $W$ \emph{exemplifies} a class $\mathcal{C}$ under orthogonal similarity if
    $Q^\top W Q \in \mathcal{C}$ for some $Q \in SO(n)$,
    and under orthogonal equivalence if $Q^\top W O \in \mathcal{C}$ for some $(Q,O) \in SO(n)^2$.
    We write $\mathcal{E}_\mathcal{C}$ for the set of matrices exemplifying $\mathcal{C}$.
\end{definition}

\begin{definition}[Genericity]
    Let $\mu$ be the Lebesgue measure on $\R^{n \times n}$.
    We say a class $\mathcal{C}$ is non-generic under orthogonal similarity (resp.\ equivalence) if $\mu(\mathcal{E}_\mathcal{C}) = 0$ for the corresponding $\mathcal{E}_\mathcal{C}$, otherwise we say it is generic.
    Similarly, we say a motif is non-generic if its motif class is non-generic.
\end{definition}

Throughout this section, exemplification and genericity are under orthogonal similarity; Section~\ref{sec:eckart-young} treats orthogonal equivalence.

\begin{example}
    Let $\mathcal{C}_{QLT}$ be the set of quasi-lower-triangular matrices. 
    By the existence of the real Schur decomposition, $\mathcal{E}_{\mathcal{C}_{QLT}}=\R^{n \times n}$, so 
    $\mathcal{C}_{QLT}$ is generic.
\end{example}

\begin{example}
    Let $\mathcal{C}_{LT}$ be the set of lower-triangular matrices. 
    Again, by the existence of the real Schur decomposition, $\mathcal{E}_{\mathcal{C}_{LT}}$ contains the set of all matrices with real spectra, which has positive Lebesgue measure \cite{edelmanProbabilityThatRandom1997}.
    Thus $\mathcal{C}_{LT}$ is generic.
\end{example}

\begin{example}
    Let $\mathcal{C}_k$ denote the set of rank $k$ matrices for some $k<n$. 
    Rank is invariant under similarity, so $\mathcal{E}_{\mathcal{C}_k} = \mathcal{C}_k$.
    Since $\mu(\mathcal{C}_k)=0$, it follows that $\mathcal{C}_k$ is non-generic.
\end{example}

\begin{theorem}
    \label{thm:dimension_count}
    Suppose $M$ is a motif mask.
    If $|\mathrm{supp}(M)| > n(n-1)/2$, then $\mathcal{C}_M$ is non-generic.
\end{theorem}

\begin{proof}
    Suppose $M$ is a motif mask with $\mid \mathrm{supp}(M)\mid = m > n(n-1)/2$.
    It is straightforward to see that 
    $\mathcal{C}_M = \{ A \in \R^{n \times n}  \mid \mathrm{supp}(A) \subseteq \mathrm{supp}(M)^c  \}$, which is an $n^2-m$ dimensional linear subspace of $\R^{n \times n}$, and hence a smooth manifold.
    Let $\Phi: SO(n) \times \mathcal{C}_M \to \R^{n \times n}$, $\Phi(Q,B) = QBQ^\top$, which is smooth with image $\mathcal{E}_{\mathcal{C}_M}$.
    Since its domain is a product of smooth manifolds, the domain is a smooth manifold of dimension 
    $$\dim SO(n) + \dim \mathcal{C}_M  = \frac{n(n-1)}{2} + n^2 - m < n^2$$
    By \cite[Corollary 6.11]{leeIntroductionSmoothManifolds2012},
    it follows that
    $\mu (\Phi(SO(n) \times \mathcal{C}_M)) = \mu(\mathcal{E}_{\mathcal{C}_M})=0$.
\end{proof}

\begin{corollary}
    \label{cor:schurmo_non_generic}
    Chain ($n \geq 3$), banded ($\beta < n-1$), and modular $(K\geq2)$ motifs without $2 \times 2$ blocks are non-generic.
\end{corollary}

\begin{proof}
    Immediate from counting the prescribed zeros. 
\end{proof}

\textbf{Remark (complex eigenvalues).}
In practice we allow a $2 \times 2$ diagonal block for each complex-conjugate pair, which frees one entry above the diagonal per block.
A motif with $p$ blocks is a finite union of motif classes, one per placement, each with $p$ fewer prescribed zeros, so Theorem~\ref{thm:dimension_count} applies with $|\mathrm{supp}(M)| - p$. 
Taking $p = \lfloor n/2 \rfloor$, Corollary~\ref{cor:schurmo_non_generic} holds with $n \geq 4$ for chains, $(n-\beta)(n-\beta-1) > 2\lfloor n/2 \rfloor$ for banded motifs, and $n \geq 3$ for modular motifs.

\begin{corollary}
    Suppose the entries of $W$ are i.i.d. $\mathcal{N}(0,1)$, and that $M$ is a motif mask with $\mid \mathrm{supp}(M)\mid>n(n-1)/2$.
    Then
    $\mathbb{P} [W \in \mathcal{E}_{\mathcal{C}_M}] = 0$.
\end{corollary}

\begin{proof}
    Let $p$ be the density of $W$ with respect to $\mu$.
    Since $\mu (\mathcal{E}_{\mathcal{C}_M})=0, \:
    \mathbb{P} [W \in \mathcal{E}_{\mathcal{C}_M}] = \int_{\mathcal{E}_{\mathcal{C}_M}}p d\mu = 0$.
\end{proof}

\begin{corollary}
    Block-diagonal motifs are non-generic. 
\end{corollary}

\begin{proof}
    Follows from Corollary \ref{cor:schurmo_non_generic}, since
    $W$ exemplifies a given block-diagonal motif if and only if it exemplifies some corresponding block-diagonal real Schur form.
    \footnote{Note that this is non-trivial since a block-diagonal motif does not necessarily satisfy $\mid \mathrm{supp}(M)\mid>n(n-1)/2$.}
\end{proof}

\subsection{Connection to rank-$k$ Approximation}
\label{sec:eckart-young}

In this section, exemplification and genericity are under orthogonal equivalence.

\begin{example}
    The diagonal motif is generic by the existence of the SVD.
    Since the chain mask prescribes a subset of the diagonal mask's zeros, chains are also generic.
\end{example}

\begin{theorem}
    Suppose $M$ is a motif mask. 
    If $\mid \mathrm{supp}(M)\mid>n(n-1)$, then $\mathcal{C}_M$ is non-generic with respect to $\mathcal{M}=SO(n)^2$ with $\Phi((Q,O),B) = QBO^\top$.
\end{theorem}

\begin{proof}
    As in Theorem~\ref{thm:dimension_count}, now with $\Phi((Q,O),B) = QBO^\top$ on $SO(n)^2 \times \mathcal{C}_M$, of dimension $n(n-1) + n^2 - m < n^2$.
\end{proof}

\begin{theorem}
    Let $M_k$ be the motif mask whose prescribed zeros are all entries except the first $k$ diagonal entries, and consider the loss
    $$
    \mathcal{L}_{M_k}(Q,O,A) = \| M_k \odot Q^\top A O\|_F^2.
    $$
    For any $A \in \R^{n \times n}$ with singular values $\sigma_1 \geq \dots \geq \sigma_n$,
    $$
    \min_{(Q,O) \in SO(n)^2} \mathcal{L}_{M_k}(Q,O,A) = \sum_{i>k} \sigma_i^2.
    $$
\end{theorem}

\begin{proof}
    Let $S_k$ be given by $\mathrm{supp}(S_k)= \mathrm{supp}(M_k)^c$, and let $B = S_k \odot Q^\top A O $.
    We have 
    \begin{align*}
        \|M_k \odot Q^\top A O \|_F^2 
        &= 
        \|Q^\top A O - B \|_F^2 \\ 
        &=
        \|Q^\top (A - Q B O^\top)O\|_F^2 \\
        &= \| A - QBO^\top\|_F^2,
    \end{align*}
    where the last line follows by the preservation of the Frobenius norm under left- and right-multiplication by orthogonal matrices. 
    Since $|\mathrm{supp}(B)| \leq k$, the rank of $B$ is at most $k$. 
    Thus 
    $$
    \| A - QBO^\top\|_F^2 \geq \min_{\mathrm{rank} \tilde B \leq k} \| A - \tilde B\|_F^2 =  \sum_{i>k} \sigma_i^2.
    $$
    The last line is Eckart--Young, and the bound is attained at the SVD, flipping the sign of one singular vector if needed so that $(Q,O) \in SO(n)^2$; for $k<n$ this leaves the loss unchanged.
\end{proof}

\begin{figure}[H]
  \centering
  \includegraphics[width=.85\textwidth]{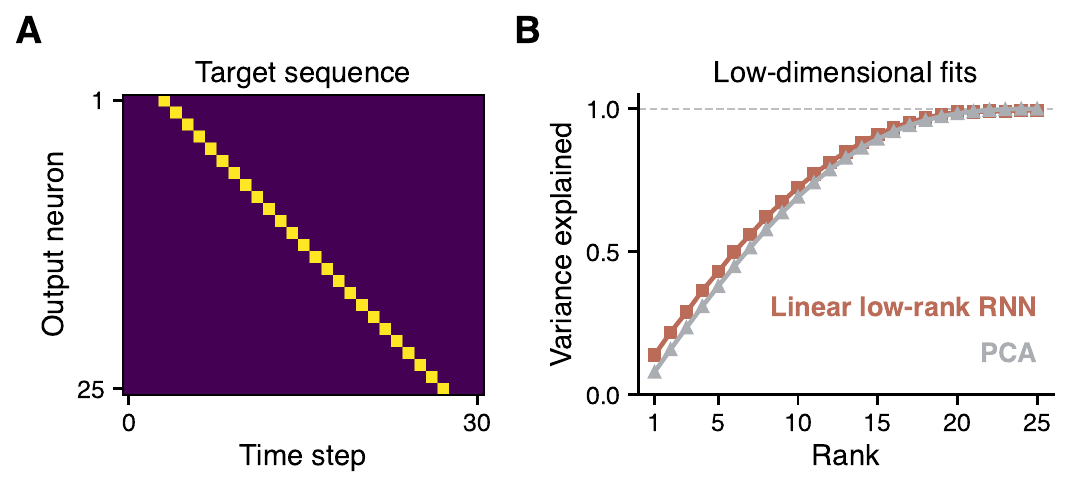}
  \caption{\textbf{Sequential activity is high-dimensional.} \textbf{A.} Example target sequence for $n=25$.
  A single Gaussian input is relayed through the output units one time step per unit, $y_{t,k}=x_{t-k+1}$.
  \textbf{B.} Fraction of target variance explained as a function of rank: by the leading principal components
  of the targets (PCA, grey) and by trained linear low-rank RNNs with rank-$r$ recurrent weights (red).}
  \label{fig:lowrank}
\end{figure}

%% file: sections/A10_why_so_n.tex
\section{Why orthogonal similarity transformations?}
\label{sec:gln}

The goal of SchurMO is to find alternative, interpretable representations of recurrent connectivity.
To this end, we optimize a motif objective over orthogonal similarity transformations $Q^\top W Q$ of the input weight matrix $W$.  
A natural question is why restrict search to $SO(n)$, rather than allowing arbitrary similarity transformations $P^{-1}WP$, with $P \in GL(n)$, the general linear group. 
Although both preserve the underlying dynamics up to a change of coordinates, 
general similarity transformations generically do not preserve the geometry of state space. 
We illustrate this with an example.

Consider $\dot x = W x$ where $W$ has $n$ distinct real eigenvalues.
In this case, the Jordan normal form corresponds to the eigenvalue decomposition $W = V \Lambda V^{-1}$, with diagonal $\Lambda = \mathrm{diag}(\lambda_1, \dots,\lambda_n)$. 
The representation of the network this produces is of $n$ non-interacting modes corresponding to the eigenvectors, with self connections given by the respective eigenvalues. 
Since by the distinctness assumption the eigenvectors are linearly independent, we can express the activity at time $t$ according to 
$x(t) = \sum_{i=1}^n c_i(0) e^{\lambda_i t} v_i$ for some $c_1(0), \dots,c_n(0)$ determined by the initial condition $x(0)$. 
Then, assuming normalized eigenvectors, the projection of the activity onto mode $j$ is: 
$$
v_j^\top x(t) = c_j(0)e^{\lambda_j t} + \sum_{i \neq j} c_i(0) e^{\lambda_i t}v_j^\top v_i.
$$
If the eigenvectors are orthogonal, that is to say if $W$ is \textit{normal}, then the activity in the modes evolves as the eigenvalue decomposition representation suggests. 
However, in the case of a \textit{non-normal} matrix, the coupling terms $v_j^\top v_i \neq 0$ can cause activity in the modes to transiently amplify.

Put another way, $\Lambda$ by itself fails to be an interpretable representation of the underlying dynamics because interactions between the modes are hidden in the geometry of the non-orthogonal $V$. 
The Schur decomposition solves this issue by constructing an orthogonal basis out of the eigenvectors and adding terms corresponding to these interactions in the lower triangular portion of $\Lambda$ (the feedforward interactions). 
More generally, this problem persists for any similarity transformation $P^{-1} W P$ whenever $P$ is non-orthogonal.

%% file: sections/A8-sparsity.tex
\raggedbottom \newcommand{\Strue}{S_{\mathrm{true}}}
\section{Hypothesis-Free Search}
\label{sec:sparse}

SchurMO is \textit{hypothesis-driven} in that it asks whether a candidate matrix can be made, under an orthogonal change of basis, so that its support lies within a \textit{prescribed} motif (the ``hypothesis'').
A natural question is whether a hypothesis-free alternative, where the objective function discovers structure not prescribed by the user, is feasible. 
For example, we could simply optimize for sparse structure by minimizing 
$\min_{Q \in SO(n)} \| Q^\top W Q \|_1$, and we report the results from such an experiment below.

\textbf{Ground Truth Generation.}
For $d \in [0,1]$, we generate a sparse ground truth matrix $S_{\text{true}}$ 
with $dn^2$ nonzero entries (rounded to the nearest integer).
The nonzero entries are selected uniformly at random, with 
magnitudes drawn from $\mathcal{U}(0.5,1.5)$ and random signs. 
Note that in these experiments, $S_{\textbf{true}}$ is not enforced to be a Schur form. 
The observed matrix is $W = Q_0^T S_{\text{true}}Q_0$, with $Q_0$ a random orthogonal matrix and no noise. 

\textbf{Optimization.}
Because the $\ell_1$ norm is not differentiable at zero, we minimize the smoothed objective
$$
\mathcal{L}_\varepsilon(Q) = \sum_{i,j}\sqrt{(Q^\top W Q)_{ij}^2+\varepsilon^2},
$$
which approaches $\|Q^\top W Q\|_1$ as $\varepsilon \to 0$.
We decrease
$\varepsilon$ from $10^{-1}$ to $10^{-5}$ in five stages, each initialized at the previous stage's solution. 
We report the best $\ell_1$ norm from 20 random initializations, and, as a control, 
one started at the planted bases $Q_0$ i.e. at $S_{\text{true}}$. 
Table ~\ref{tab:sparse_hyp} lists the hyperparameters used. 

\textbf{Evaluation.}
Without a prescribed motif, the motif score does not apply. 
We instead compare the recovered representation $\hat S$ 
with $\Strue$ by the ratios $\|\hat 
S\|_1/\|S_{\mathrm{true}}\|_1$ and $\|\hat S\|_0/\|S_{\mathrm{true}}\|_0$, counting entries of magnitude above 0.05 as nonzero. 
A ratio of 1 in both means $\hat S$ is as sparse as $\Strue$.

\begin{table}[H]
  \centering
  \small
  \begin{tabular}{ll}
    \toprule
    \textbf{Parameter} & \textbf{Value} \\
    \midrule
    Matrix size $n$ & $\{15, 25, 50, 75, 100, 150\}$ \\
    Density $d$ & $\{0.02, 0.05, 0.1, 0.15, 0.2, 0.3\}$ \\
    Nonzero entries & $\pm\,\mathcal{U}(0.5, 1.5)$ \\
    Matrices per $(n, d)$ & 20 \\
    Optimizer & Riemannian gradient descent, backtracking line search \\
    Smoothing $\varepsilon$ & $10^{-1}, \dots, 10^{-5}$ (each stage initialized at the previous solution) \\
    Iterations & $40n$ per $\varepsilon$ \\
    Initializations & 20 random (lowest $\ell_1$ kept) $+$ 1 at $\Strue$ \\
    Nonzero threshold & $0.05$ \\
    \bottomrule
  \end{tabular}
  \caption{Hyperparameters for the hypothesis-free (sparsity) experiments.}
  \label{tab:sparse_hyp}
\end{table}

\begin{figure}[H]
  \centering
\includegraphics{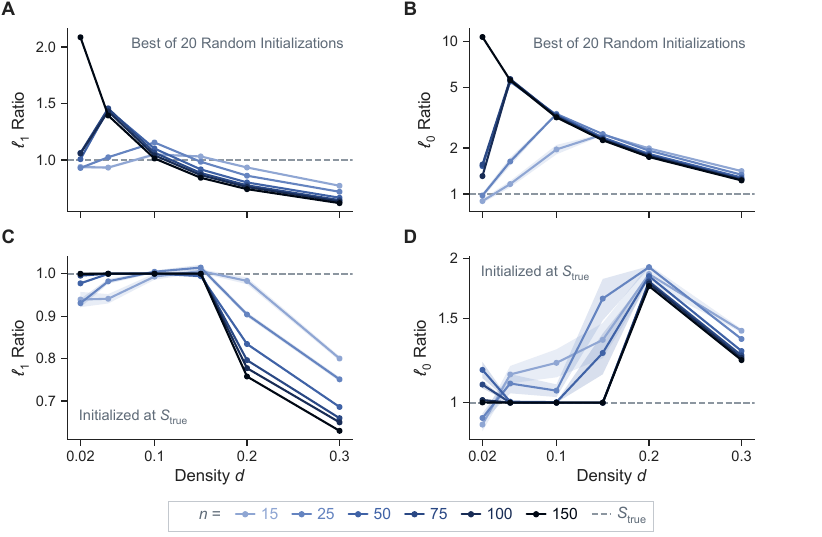}
  \caption{\textbf{Hypothesis-free search.} Ratio of the discovered $\hat S$ to the planted $\Strue$ in $\ell_1$ (A, C) and
  $\ell_0$ (B, D) vs.\ density $d$, for $n = 15$--$150$ (shade). \textbf{A, B}. Best of 20 random initializations. \textbf{C, D}.
  Control: initialized at $\Strue$. Mean $\pm$ SEM over 20 matrices; dashed line: ratio 1.}
  \label{fig:sparse}
\end{figure}

\begin{figure}[H]
  \centering
  \includegraphics{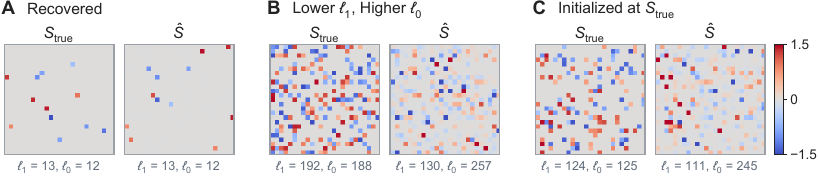} 
  \caption{\textbf{Examples} ($n = 25$): planted $\Strue$ and discovered $\hat S$, shown in the basis found (not aligned to
  $Q_0$), with $\ell_1$ and $\ell_0$ below each. \textbf{A}. $d = 0.02$, best of 20 random initializations:
  $\hat S$ matches $\Strue$ in both norms. \textbf{B}. $d = 0.3$, best of 20 random initializations: lower $\ell_1$ than $\Strue$
  (130 vs.\ 192) but denser (257 vs.\ 188 nonzeros). \textbf{C}. $d = 0.2$, initialized at $\Strue$: the optimizer leaves
  $\Strue$ for a lower $\ell_1$ (111 vs.\ 124) and twice as many nonzeros (245 vs.\ 125).}
  \label{fig:sparse_examples}
\end{figure}

\textbf{Results.}
Random initializations recover the sparsity of $S_{\text{true}}$ only for small, very sparse matrices 
($n \leq 25, d=0.02$; Fig \ref{fig:sparse}A, B; e.g., Fig \ref{fig:sparse_examples} A). 
For larger $n$ at low density, the best of $20$ restarts is markedly less sparse than $\Strue$ 
(e.g., at $d=0.05$ and $n \geq 50$: $\ell_1$ ratio $1.4$, $\ell_0$ ratio 5.5), although the control suggests $\Strue$ is a local minimum 
(Fig \ref{fig:sparse}C, D; both ratios $1.00$ for $n \geq 50$ and $0.05 \leq d \leq 0.1$).
However, for $d \geq 0.2$ both the random initializations and the control end at lower $\ell_1$ than $\Strue$ (ratio $0.62$--$0.98$) but higher $\ell_0$ 
(ratio $1.2$--$2.0$; e.g., Fig \ref{fig:sparse_examples}B, C), suggesting $\Strue$ is no longer a local minimum of the $\ell_1$ objective. 

\textbf{Discussion.}
We found that the sparsity objective alone is a difficult target for two reasons: 
(1) at low density, the planted matrix is typically not recoverable using the $\ell_1$ objective alone, and (2) at sufficiently high densities the planted matrix is not even a local minimum in the loss landscape. 
Thus, while we believe hypothesis-free search is a promising direction for future work, it is difficult to benchmark. 
With a motif loss, any matrix lying within the motif attains a loss of zero, so it is straightforward to produce a ground truth matrix at a global minimizer, and the Schur forms are especially well-suited to this kind of analysis because the solutions are characterized up to a known set of invariances (Appendix ~\ref{sec:appendix-invariances}. 
For the $\ell_1$ objective, we know neither the global minimum \textit{a priori} nor the full set of invariances, so a gap between $\hat S$ and $\Strue$ may reflect a failure of the optimizer, a failure of the objective to single out $\Strue$, or an equivalent representation of it, and the ratios above cannot distinguish these.

\newpage 

%% file: sections/A11_Stability.tex
\section{Optimization Budget and Stability}
\label{sec:stab}
\begin{figure}[H]
    \centering
    \includegraphics{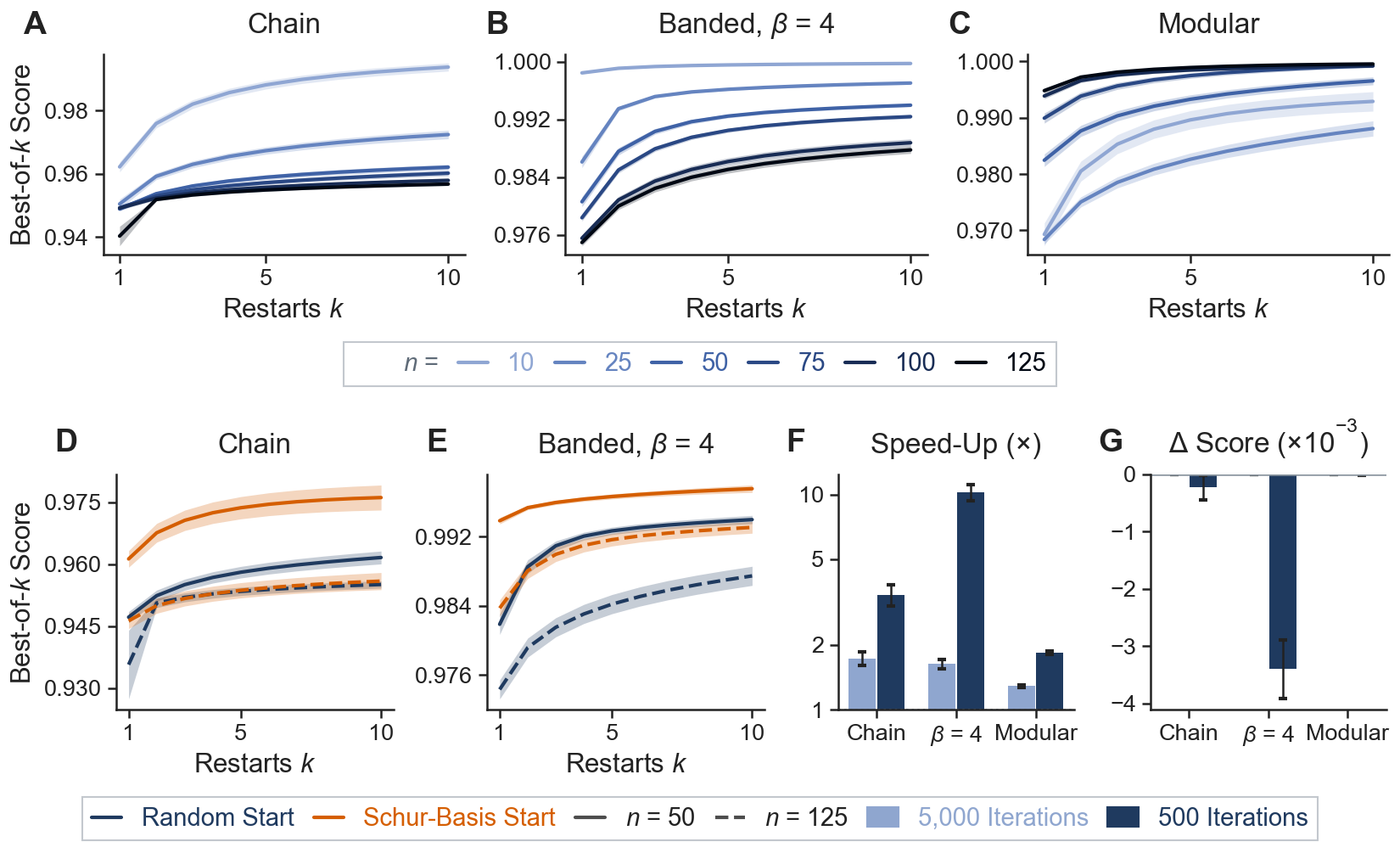}
    \caption{\textbf{Optimization budget}; noise-free, mean $\pm$ SEM over matrices.
    \textbf{A--C}. Motif score of the lowest-loss of $k$ restarts, averaged over all $k$-subsets of the 10 restarts of
    the main experiments (50 matrices per $n$). At $n=125$, restarts 4--10 add $0.003$ (chain) and $0.005$ ($\beta=4$),
    against remaining gaps of $0.04$ and $0.01$; at $n\geq75$, modular motifs end within $0.002$ of 1.
    \textbf{D--G}. $n=50, 125$, 10 matrices each, 10 restarts per matrix with the same seeds in every setting.
    \textbf{D, E}. Random vs.\ naive-Schur-basis initialization (chain: $0.962\to0.976$ at $n=50$, no gain at $n=125$).
    \textbf{F}. Speed-up of the 10 restarts under looser stopping (legend: maximum iterations; tolerances $10^{-5}/10^{-6}$
    and $10^{-3}/10^{-4}$ for gradient norm/step size) relative to the default.
    \textbf{G}. Resulting change in the best-of-10 score: none at $5{,}000$ iterations; at $500$, $-0.003$ on average for
    $\beta=4$ (worst $-0.011$). The $50{,}000$ cap binds only for $\beta=10$ at $n=125$ (not shown), where a $200{,}000$
    cap leaves the score unchanged.}
    \label{fig:stability}
\end{figure}

We did not tune the optimization settings (10 random restarts, at most $50{,}000$ iterations, stopping at gradient norm $10^{-8}$ or step size
$10^{-10}$), and Figure~\ref{fig:stability} suggests that they leave room for improvement in both speed and accuracy.
Beyond the first few restarts, additional restarts add little ($\leq 0.005$ in motif score at $n = 125$; \textbf{A--C}), so fewer restarts would
suffice.
Initializing from the naive Schur basis instead of a random rotation improves the chain score at $n = 50$ ($0.962 \to 0.976$; \textbf{D, E}),
indicating that better initializations could help.
Looser stopping criteria give large speed-ups at almost no cost in score (\textbf{F, G}).
We leave a systematic tuning of these settings to future work.

